\documentclass{article} 
\usepackage{iclr2027_conference,times}

\usepackage{hyperref}
\usepackage{url}

\definecolor{darkblue}{rgb}{0,0,0.5}
\hypersetup{
    colorlinks=true,
    citecolor=darkblue,
    linkcolor=darkblue,
    urlcolor=darkblue
}

\usepackage[utf8]{inputenc} 
\usepackage[T1]{fontenc}    
\usepackage{booktabs}       
\usepackage{amsfonts}       
\usepackage{nicefrac}       
\usepackage{microtype}      
\usepackage[table]{xcolor}  
\usepackage{longtable}
\usepackage{array}
\usepackage{multirow}
\usepackage{amsmath,amssymb}
\usepackage{colortbl}
\usepackage{makecell}
\usepackage{tabularx}
\usepackage[normalem]{ulem} 
\useunder{\uline}{\ul}{}   
\usepackage{comment}    
\usepackage{ragged2e}   
\usepackage{caption}    
\usepackage{graphicx}   
\usepackage{wrapfig}
\usepackage{placeins}
\usepackage{algorithm}
\usepackage{algpseudocode}
\usepackage{amsthm}
\usepackage{xspace}

\usepackage{tikz}
\usepackage{pgfplots}
\usepackage{subcaption}
\pgfplotsset{compat=1.18}

\definecolor{TableGray}{HTML}{F4F5F7}
\definecolor{SectionGray}{HTML}{E3E6EA}

\newcommand{\sref}[1]{\S\ref{#1}}

\usepackage[most]{tcolorbox}

\definecolor{KeyBoxBack}{HTML}{FAF5EC}   
\definecolor{KeyBoxFrame}{HTML}{C7AE83}  

\newtcolorbox{keybox}[1][]{
  enhanced,
  sharp corners,
  boxsep=0pt,
  left=4pt, right=4pt, top=3pt, bottom=3pt,
  before skip=2pt, after skip=2pt,
  colback=KeyBoxBack,
  colframe=KeyBoxFrame,
  boxrule=.30pt,
  drop shadow={black!4},
  #1
}

\definecolor{rowgray}{RGB}{247,249,252}
\definecolor{headergray}{RGB}{235,239,244}
\definecolor{tableheader}{RGB}{250,250,250}

\usepackage{inconsolata}

\newcommand{\webIcon}{\raisebox{-2pt}{\includegraphics[height=1.15em]{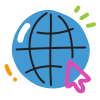}}\xspace}

\newcommand{\github}{\raisebox{-1.5pt}{\includegraphics[height=1.05em]{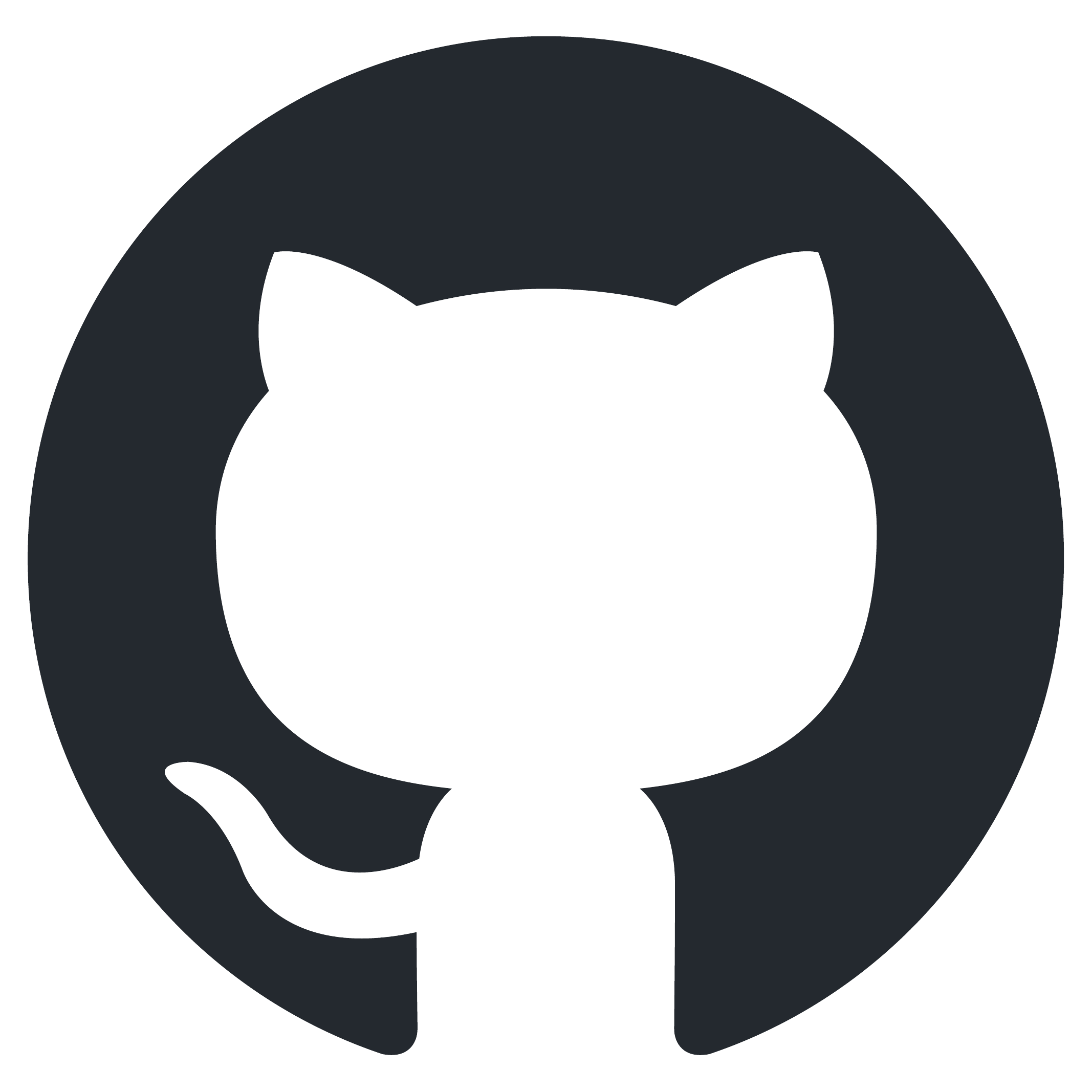}}\xspace}

\newcommand{\code}[1]{\texttt{#1}}

\newcommand{\ThickVLine}{\rule{1pt}{2.35ex}} 

\newcommand{\lift}{\mbox{\raisebox{-0.05ex}{\includegraphics[height=0.32cm]{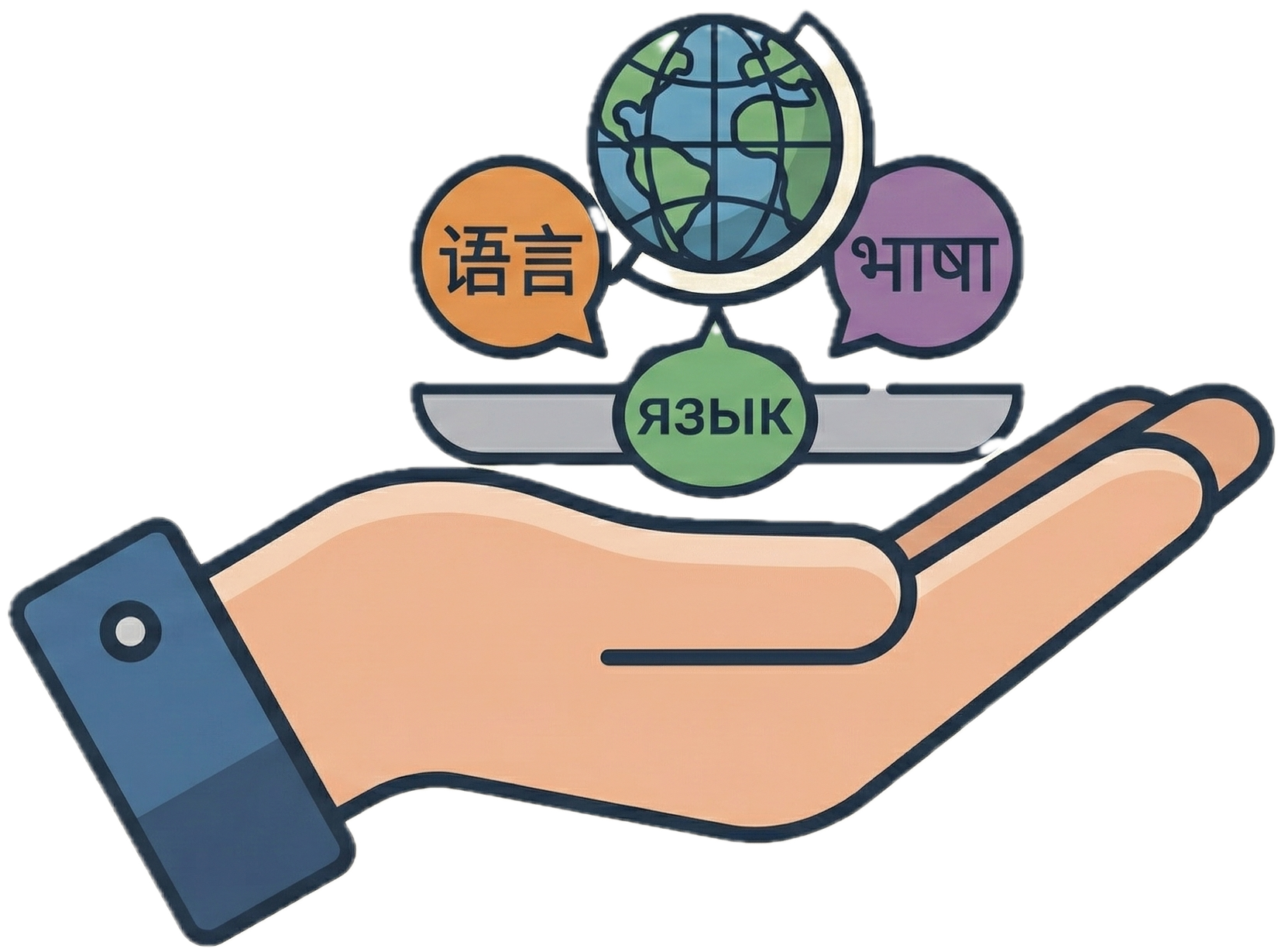}}\hspace{0.14em}\textsc{LIFT~}}}

\definecolor{hm1}{HTML}{F2F9F6}
\definecolor{hm2}{HTML}{EDF7F4}
\definecolor{hm3}{HTML}{E8F5F1}
\definecolor{hm4}{HTML}{E3F3EF}
\definecolor{hm5}{HTML}{DEF1EC}
\definecolor{hm6}{HTML}{D9EFE9}
\definecolor{hm7}{HTML}{D4ECE6}
\definecolor{hm8}{HTML}{CFEAE3}
\definecolor{hm9}{HTML}{CAE7DF}
\definecolor{hm10}{HTML}{C5E4DB}
\definecolor{hm11}{HTML}{C0E1D7}
\definecolor{hm12}{HTML}{BBDDD2}
\definecolor{hm13}{HTML}{B6D9CD}
\definecolor{hm14}{HTML}{B1D5C8}
\definecolor{hm15}{HTML}{ACD1C2}
\definecolor{hm16}{HTML}{A7CCBC}
\definecolor{hm17}{HTML}{A2C7B6}
\definecolor{hm18}{HTML}{9CC2B0}
\definecolor{hm19}{HTML}{97BCAA}
\definecolor{hm20}{HTML}{92B6A4}
\definecolor{hm21}{HTML}{8DAF9D}
\definecolor{hm22}{HTML}{88A996}
\definecolor{hm23}{HTML}{83A28F}
\definecolor{hm24}{HTML}{7E9B88} 

\newcommand{\hm}[1]{%
  \begingroup
  \def\v{#1}%
  \color{black}%
  \ifdim \v pt < 2.75pt    \cellcolor{hm1}\v \else
  \ifdim \v pt < 5.5pt     \cellcolor{hm2}\v \else
  \ifdim \v pt < 8.25pt    \cellcolor{hm3}\v \else
  \ifdim \v pt < 11.0pt    \cellcolor{hm4}\v \else
  \ifdim \v pt < 13.75pt   \cellcolor{hm5}\v \else
  \ifdim \v pt < 16.5pt    \cellcolor{hm6}\v \else
  \ifdim \v pt < 19.25pt   \cellcolor{hm7}\v \else
  \ifdim \v pt < 22.0pt    \cellcolor{hm8}\v \else
  \ifdim \v pt < 24.75pt   \cellcolor{hm9}\v \else
  \ifdim \v pt < 27.5pt    \cellcolor{hm10}\v \else
  \ifdim \v pt < 30.25pt   \cellcolor{hm11}\v \else
  \ifdim \v pt < 33.0pt    \cellcolor{hm12}\v \else
  \ifdim \v pt < 35.75pt   \cellcolor{hm13}\v \else
  \ifdim \v pt < 38.5pt    \cellcolor{hm14}\v \else
  \ifdim \v pt < 41.25pt   \cellcolor{hm15}\v \else
  \ifdim \v pt < 44.0pt    \cellcolor{hm16}\v \else
  \ifdim \v pt < 46.75pt   \cellcolor{hm17}\v \else
  \ifdim \v pt < 49.5pt    \cellcolor{hm18}\v \else
  \ifdim \v pt < 52.25pt   \cellcolor{hm19}\v \else
  \ifdim \v pt < 55.0pt    \cellcolor{hm20}\v \else
  \ifdim \v pt < 57.75pt   \cellcolor{hm21}\v \else
  \ifdim \v pt < 60.5pt    \cellcolor{hm22}\v \else
  \ifdim \v pt < 63.25pt   \cellcolor{hm23}\v \else
                            \cellcolor{hm24}\v
  \fi\fi\fi\fi\fi\fi\fi\fi\fi\fi\fi\fi\fi\fi\fi\fi\fi\fi\fi\fi\fi\fi\fi
  \endgroup
}

\newcommand{\HeatIntensityPct}{60}

\newcommand{\HeatBins}{24} 

\newcommand{\HeatPalette}{0} 

\definecolor{hn1baseWarm}{HTML}{FFFDF7}
\definecolor{hn2baseWarm}{HTML}{FFF7E6}
\definecolor{hn3baseWarm}{HTML}{FFF0D2}
\definecolor{hn4baseWarm}{HTML}{FEE7BC}
\definecolor{hn5baseWarm}{HTML}{FEDDA2}
\definecolor{hn6baseWarm}{HTML}{FED18A}
\definecolor{hn7baseWarm}{HTML}{FEC573}
\definecolor{hn8baseWarm}{HTML}{FEB95E}
\definecolor{hn9baseWarm}{HTML}{FEAC4B}
\definecolor{hn10baseWarm}{HTML}{FD9F3C}
\definecolor{hn11baseWarm}{HTML}{F99030}
\definecolor{hn12baseWarm}{HTML}{F07F27}
\definecolor{hn13baseWarm}{HTML}{E66F22}
\definecolor{hn14baseWarm}{HTML}{DA6020}
\definecolor{hn15baseWarm}{HTML}{CC521E}
\definecolor{hn16baseWarm}{HTML}{BD461C}
\definecolor{hn17baseWarm}{HTML}{AD3B1A}
\definecolor{hn18baseWarm}{HTML}{9D3217}
\definecolor{hn19baseWarm}{HTML}{8D2A14}
\definecolor{hn20baseWarm}{HTML}{7D2312}
\definecolor{hn21baseWarm}{HTML}{6D1D10}
\definecolor{hn22baseWarm}{HTML}{5E170E}
\definecolor{hn23baseWarm}{HTML}{50120C}
\definecolor{hn24baseWarm}{HTML}{430E0A}

\definecolor{hn1baseBlue}{HTML}{F7FBFF}
\definecolor{hn2baseBlue}{HTML}{EEF5FF}
\definecolor{hn3baseBlue}{HTML}{E3F0FF}
\definecolor{hn4baseBlue}{HTML}{D6E8FF}
\definecolor{hn5baseBlue}{HTML}{C6DEFF}
\definecolor{hn6baseBlue}{HTML}{B4D3FF}
\definecolor{hn7baseBlue}{HTML}{A0C6FF}
\definecolor{hn8baseBlue}{HTML}{8AB7FF}
\definecolor{hn9baseBlue}{HTML}{74A7FF}
\definecolor{hn10baseBlue}{HTML}{5E96FF}
\definecolor{hn11baseBlue}{HTML}{4A85F2}
\definecolor{hn12baseBlue}{HTML}{3B74E2}
\definecolor{hn13baseBlue}{HTML}{2F64CF}
\definecolor{hn14baseBlue}{HTML}{2654BA}
\definecolor{hn15baseBlue}{HTML}{1F45A3}
\definecolor{hn16baseBlue}{HTML}{19398B}
\definecolor{hn17baseBlue}{HTML}{142F76}
\definecolor{hn18baseBlue}{HTML}{102762}
\definecolor{hn19baseBlue}{HTML}{0D214F}
\definecolor{hn20baseBlue}{HTML}{0A1B3E}
\definecolor{hn21baseBlue}{HTML}{08162F}
\definecolor{hn22baseBlue}{HTML}{061123}
\definecolor{hn23baseBlue}{HTML}{050C19}
\definecolor{hn24baseBlue}{HTML}{03070F}

\ifnum\HeatPalette=1\relax
  \colorlet{hn1base}{hn1baseBlue}
  \colorlet{hn2base}{hn2baseBlue}
  \colorlet{hn3base}{hn3baseBlue}
  \colorlet{hn4base}{hn4baseBlue}
  \colorlet{hn5base}{hn5baseBlue}
  \colorlet{hn6base}{hn6baseBlue}
  \colorlet{hn7base}{hn7baseBlue}
  \colorlet{hn8base}{hn8baseBlue}
  \colorlet{hn9base}{hn9baseBlue}
  \colorlet{hn10base}{hn10baseBlue}
  \colorlet{hn11base}{hn11baseBlue}
  \colorlet{hn12base}{hn12baseBlue}
  \colorlet{hn13base}{hn13baseBlue}
  \colorlet{hn14base}{hn14baseBlue}
  \colorlet{hn15base}{hn15baseBlue}
  \colorlet{hn16base}{hn16baseBlue}
  \colorlet{hn17base}{hn17baseBlue}
  \colorlet{hn18base}{hn18baseBlue}
  \colorlet{hn19base}{hn19baseBlue}
  \colorlet{hn20base}{hn20baseBlue}
  \colorlet{hn21base}{hn21baseBlue}
  \colorlet{hn22base}{hn22baseBlue}
  \colorlet{hn23base}{hn23baseBlue}
  \colorlet{hn24base}{hn24baseBlue}
\else
  \colorlet{hn1base}{hn1baseWarm}
  \colorlet{hn2base}{hn2baseWarm}
  \colorlet{hn3base}{hn3baseWarm}
  \colorlet{hn4base}{hn4baseWarm}
  \colorlet{hn5base}{hn5baseWarm}
  \colorlet{hn6base}{hn6baseWarm}
  \colorlet{hn7base}{hn7baseWarm}
  \colorlet{hn8base}{hn8baseWarm}
  \colorlet{hn9base}{hn9baseWarm}
  \colorlet{hn10base}{hn10baseWarm}
  \colorlet{hn11base}{hn11baseWarm}
  \colorlet{hn12base}{hn12baseWarm}
  \colorlet{hn13base}{hn13baseWarm}
  \colorlet{hn14base}{hn14baseWarm}
  \colorlet{hn15base}{hn15baseWarm}
  \colorlet{hn16base}{hn16baseWarm}
  \colorlet{hn17base}{hn17baseWarm}
  \colorlet{hn18base}{hn18baseWarm}
  \colorlet{hn19base}{hn19baseWarm}
  \colorlet{hn20base}{hn20baseWarm}
  \colorlet{hn21base}{hn21baseWarm}
  \colorlet{hn22base}{hn22baseWarm}
  \colorlet{hn23base}{hn23baseWarm}
  \colorlet{hn24base}{hn24baseWarm}
\fi

\colorlet{hn1}{hn1base!\HeatIntensityPct!white}
\colorlet{hn2}{hn2base!\HeatIntensityPct!white}
\colorlet{hn3}{hn3base!\HeatIntensityPct!white}
\colorlet{hn4}{hn4base!\HeatIntensityPct!white}
\colorlet{hn5}{hn5base!\HeatIntensityPct!white}
\colorlet{hn6}{hn6base!\HeatIntensityPct!white}
\colorlet{hn7}{hn7base!\HeatIntensityPct!white}
\colorlet{hn8}{hn8base!\HeatIntensityPct!white}
\colorlet{hn9}{hn9base!\HeatIntensityPct!white}
\colorlet{hn10}{hn10base!\HeatIntensityPct!white}
\colorlet{hn11}{hn11base!\HeatIntensityPct!white}
\colorlet{hn12}{hn12base!\HeatIntensityPct!white}
\colorlet{hn13}{hn13base!\HeatIntensityPct!white}
\colorlet{hn14}{hn14base!\HeatIntensityPct!white}
\colorlet{hn15}{hn15base!\HeatIntensityPct!white}
\colorlet{hn16}{hn16base!\HeatIntensityPct!white}
\colorlet{hn17}{hn17base!\HeatIntensityPct!white}
\colorlet{hn18}{hn18base!\HeatIntensityPct!white}
\colorlet{hn19}{hn19base!\HeatIntensityPct!white}
\colorlet{hn20}{hn20base!\HeatIntensityPct!white}
\colorlet{hn21}{hn21base!\HeatIntensityPct!white}
\colorlet{hn22}{hn22base!\HeatIntensityPct!white}
\colorlet{hn23}{hn23base!\HeatIntensityPct!white}
\colorlet{hn24}{hn24base!\HeatIntensityPct!white}

\newcommand{\hncellstrut}{\rule{0pt}{1.05ex}\rule[-0.35ex]{0pt}{0pt}}

\newcommand{\hnTwentyFour}[1]{%
  \begingroup
  \edef\v{#1}%
  \color{black}%
  \ifdim \v pt < 4.1667pt    \cellcolor{hn1}\else
  \ifdim \v pt < 8.3334pt    \cellcolor{hn2}\else
  \ifdim \v pt < 12.5001pt   \cellcolor{hn3}\else
  \ifdim \v pt < 16.6668pt   \cellcolor{hn4}\else
  \ifdim \v pt < 20.8335pt   \cellcolor{hn5}\else
  \ifdim \v pt < 25.0002pt   \cellcolor{hn6}\else
  \ifdim \v pt < 29.1669pt   \cellcolor{hn7}\else
  \ifdim \v pt < 33.3336pt   \cellcolor{hn8}\else
  \ifdim \v pt < 37.5003pt   \cellcolor{hn9}\else
  \ifdim \v pt < 41.6670pt   \cellcolor{hn10}\else
  \ifdim \v pt < 45.8337pt   \cellcolor{hn11}\else
  \ifdim \v pt < 50.0004pt   \cellcolor{hn12}\else
  \ifdim \v pt < 54.1671pt   \cellcolor{hn13}\else
  \ifdim \v pt < 58.3338pt   \cellcolor{hn14}\else
  \ifdim \v pt < 62.5005pt   \cellcolor{hn15}\else
  \ifdim \v pt < 66.6672pt   \cellcolor{hn16}\else
  \color{white}%
  \ifdim \v pt < 70.8339pt   \cellcolor{hn17}\else
  \ifdim \v pt < 75.0006pt   \cellcolor{hn18}\else
  \ifdim \v pt < 79.1673pt   \cellcolor{hn19}\else
  \ifdim \v pt < 83.3340pt   \cellcolor{hn20}\else
  \ifdim \v pt < 87.5007pt   \cellcolor{hn21}\else
  \ifdim \v pt < 91.6674pt   \cellcolor{hn22}\else
  \ifdim \v pt < 95.8341pt   \cellcolor{hn23}\else
                             \cellcolor{hn24}%
  \fi\fi\fi\fi\fi\fi\fi\fi\fi\fi\fi\fi\fi\fi\fi\fi\fi\fi\fi\fi\fi\fi\fi
  {\normalfont\hncellstrut\v}%
  \endgroup
}

\newcommand{\hnSixteen}[1]{%
  \begingroup
  \edef\v{#1}%
  \color{black}%
  \ifdim \v pt < 6.25pt      \cellcolor{hn1}\else
  \ifdim \v pt < 12.50pt     \cellcolor{hn2}\else
  \ifdim \v pt < 18.75pt     \cellcolor{hn4}\else
  \ifdim \v pt < 25.00pt     \cellcolor{hn5}\else
  \ifdim \v pt < 31.25pt     \cellcolor{hn7}\else
  \ifdim \v pt < 37.50pt     \cellcolor{hn8}\else
  \ifdim \v pt < 43.75pt     \cellcolor{hn10}\else
  \ifdim \v pt < 50.00pt     \cellcolor{hn11}\else
  \ifdim \v pt < 56.25pt     \cellcolor{hn13}\else
  \ifdim \v pt < 62.50pt     \cellcolor{hn14}\else
  \color{white}%
  \ifdim \v pt < 68.75pt     \cellcolor{hn16}\else
  \ifdim \v pt < 75.00pt     \cellcolor{hn18}\else
  \ifdim \v pt < 81.25pt     \cellcolor{hn20}\else
  \ifdim \v pt < 87.50pt     \cellcolor{hn21}\else
  \ifdim \v pt < 93.75pt     \cellcolor{hn23}\else
                             \cellcolor{hn24}%
  \fi\fi\fi\fi\fi\fi\fi\fi\fi\fi\fi\fi\fi\fi\fi
  {\normalfont\hncellstrut\v}%
  \endgroup
}

\newcommand{\hn}[1]{%
  \ifnum\HeatBins=16\relax
    \hnSixteen{#1}%
  \else
    \hnTwentyFour{#1}%
  \fi
}

\providecommand{\HOIIHeatIntensityPct}{75} 
\providecommand{\HOIIHeatBins}{24}         
\providecommand{\HOIIHeatPalette}{1}       

\makeatletter
\newcommand{\HOIIDefColor}[3]{%
  \@ifundefined{color@#1}{\definecolor{#1}{#2}{#3}}{}%
}
\makeatother

\HOIIDefColor{HOIIW1}{HTML}{FFFDF7}
\HOIIDefColor{HOIIW2}{HTML}{FFF7E6}
\HOIIDefColor{HOIIW3}{HTML}{FFF0D2}
\HOIIDefColor{HOIIW4}{HTML}{FEE7BC}
\HOIIDefColor{HOIIW5}{HTML}{FEDDA2}
\HOIIDefColor{HOIIW6}{HTML}{FED18A}
\HOIIDefColor{HOIIW7}{HTML}{FEC573}
\HOIIDefColor{HOIIW8}{HTML}{FEB95E}
\HOIIDefColor{HOIIW9}{HTML}{FEAC4B}
\HOIIDefColor{HOIIW10}{HTML}{FD9F3C}
\HOIIDefColor{HOIIW11}{HTML}{F99030}
\HOIIDefColor{HOIIW12}{HTML}{F07F27}
\HOIIDefColor{HOIIW13}{HTML}{E66F22}
\HOIIDefColor{HOIIW14}{HTML}{DA6020}
\HOIIDefColor{HOIIW15}{HTML}{CC521E}
\HOIIDefColor{HOIIW16}{HTML}{BD461C}
\HOIIDefColor{HOIIW17}{HTML}{AD3B1A}
\HOIIDefColor{HOIIW18}{HTML}{9D3217}
\HOIIDefColor{HOIIW19}{HTML}{8D2A14}
\HOIIDefColor{HOIIW20}{HTML}{7D2312}
\HOIIDefColor{HOIIW21}{HTML}{6D1D10}
\HOIIDefColor{HOIIW22}{HTML}{5E170E}
\HOIIDefColor{HOIIW23}{HTML}{50120C}
\HOIIDefColor{HOIIW24}{HTML}{430E0A}

\HOIIDefColor{HOIIB1}{HTML}{F8FAFC}
\HOIIDefColor{HOIIB2}{HTML}{F1F5F9}
\HOIIDefColor{HOIIB3}{HTML}{E2E8F0}
\HOIIDefColor{HOIIB4}{HTML}{CBD5E1}
\HOIIDefColor{HOIIB5}{HTML}{B6C2D2}
\HOIIDefColor{HOIIB6}{HTML}{9FB0C6}
\HOIIDefColor{HOIIB7}{HTML}{889FBA}
\HOIIDefColor{HOIIB8}{HTML}{7390AF}
\HOIIDefColor{HOIIB9}{HTML}{5F829F}
\HOIIDefColor{HOIIB10}{HTML}{4D738F}
\HOIIDefColor{HOIIB11}{HTML}{3E667F}
\HOIIDefColor{HOIIB12}{HTML}{335A72}
\HOIIDefColor{HOIIB13}{HTML}{2A4F66}
\HOIIDefColor{HOIIB14}{HTML}{24465C}
\HOIIDefColor{HOIIB15}{HTML}{1F3E52}
\HOIIDefColor{HOIIB16}{HTML}{1B374A}
\HOIIDefColor{HOIIB17}{HTML}{173043}
\HOIIDefColor{HOIIB18}{HTML}{142A3C}
\HOIIDefColor{HOIIB19}{HTML}{112536}
\HOIIDefColor{HOIIB20}{HTML}{0F2131}
\HOIIDefColor{HOIIB21}{HTML}{0D1D2C}
\HOIIDefColor{HOIIB22}{HTML}{0B1927}
\HOIIDefColor{HOIIB23}{HTML}{091623}
\HOIIDefColor{HOIIB24}{HTML}{07131F}

\ifnum\HOIIHeatPalette=1\relax
  \colorlet{HOII1base}{HOIIB1}\colorlet{HOII2base}{HOIIB2}\colorlet{HOII3base}{HOIIB3}\colorlet{HOII4base}{HOIIB4}
  \colorlet{HOII5base}{HOIIB5}\colorlet{HOII6base}{HOIIB6}\colorlet{HOII7base}{HOIIB7}\colorlet{HOII8base}{HOIIB8}
  \colorlet{HOII9base}{HOIIB9}\colorlet{HOII10base}{HOIIB10}\colorlet{HOII11base}{HOIIB11}\colorlet{HOII12base}{HOIIB12}
  \colorlet{HOII13base}{HOIIB13}\colorlet{HOII14base}{HOIIB14}\colorlet{HOII15base}{HOIIB15}\colorlet{HOII16base}{HOIIB16}
  \colorlet{HOII17base}{HOIIB17}\colorlet{HOII18base}{HOIIB18}\colorlet{HOII19base}{HOIIB19}\colorlet{HOII20base}{HOIIB20}
  \colorlet{HOII21base}{HOIIB21}\colorlet{HOII22base}{HOIIB22}\colorlet{HOII23base}{HOIIB23}\colorlet{HOII24base}{HOIIB24}
\else
  \colorlet{HOII1base}{HOIIW1}\colorlet{HOII2base}{HOIIW2}\colorlet{HOII3base}{HOIIW3}\colorlet{HOII4base}{HOIIW4}
  \colorlet{HOII5base}{HOIIW5}\colorlet{HOII6base}{HOIIW6}\colorlet{HOII7base}{HOIIW7}\colorlet{HOII8base}{HOIIW8}
  \colorlet{HOII9base}{HOIIW9}\colorlet{HOII10base}{HOIIW10}\colorlet{HOII11base}{HOIIW11}\colorlet{HOII12base}{HOIIW12}
  \colorlet{HOII13base}{HOIIW13}\colorlet{HOII14base}{HOIIW14}\colorlet{HOII15base}{HOIIW15}\colorlet{HOII16base}{HOIIW16}
  \colorlet{HOII17base}{HOIIW17}\colorlet{HOII18base}{HOIIW18}\colorlet{HOII19base}{HOIIW19}\colorlet{HOII20base}{HOIIW20}
  \colorlet{HOII21base}{HOIIW21}\colorlet{HOII22base}{HOIIW22}\colorlet{HOII23base}{HOIIW23}\colorlet{HOII24base}{HOIIW24}
\fi

\colorlet{HOII1}{HOII1base!\HOIIHeatIntensityPct!white}
\colorlet{HOII2}{HOII2base!\HOIIHeatIntensityPct!white}
\colorlet{HOII3}{HOII3base!\HOIIHeatIntensityPct!white}
\colorlet{HOII4}{HOII4base!\HOIIHeatIntensityPct!white}
\colorlet{HOII5}{HOII5base!\HOIIHeatIntensityPct!white}
\colorlet{HOII6}{HOII6base!\HOIIHeatIntensityPct!white}
\colorlet{HOII7}{HOII7base!\HOIIHeatIntensityPct!white}
\colorlet{HOII8}{HOII8base!\HOIIHeatIntensityPct!white}
\colorlet{HOII9}{HOII9base!\HOIIHeatIntensityPct!white}
\colorlet{HOII10}{HOII10base!\HOIIHeatIntensityPct!white}
\colorlet{HOII11}{HOII11base!\HOIIHeatIntensityPct!white}
\colorlet{HOII12}{HOII12base!\HOIIHeatIntensityPct!white}
\colorlet{HOII13}{HOII13base!\HOIIHeatIntensityPct!white}
\colorlet{HOII14}{HOII14base!\HOIIHeatIntensityPct!white}
\colorlet{HOII15}{HOII15base!\HOIIHeatIntensityPct!white}
\colorlet{HOII16}{HOII16base!\HOIIHeatIntensityPct!white}
\colorlet{HOII17}{HOII17base!\HOIIHeatIntensityPct!white}
\colorlet{HOII18}{HOII18base!\HOIIHeatIntensityPct!white}
\colorlet{HOII19}{HOII19base!\HOIIHeatIntensityPct!white}
\colorlet{HOII20}{HOII20base!\HOIIHeatIntensityPct!white}
\colorlet{HOII21}{HOII21base!\HOIIHeatIntensityPct!white}
\colorlet{HOII22}{HOII22base!\HOIIHeatIntensityPct!white}
\colorlet{HOII23}{HOII23base!\HOIIHeatIntensityPct!white}
\colorlet{HOII24}{HOII24base!\HOIIHeatIntensityPct!white}

\newcommand{\hocellstrut}{\rule{0pt}{1.05ex}\rule[-0.35ex]{0pt}{0pt}}

\newcommand{\ho}[1]{%
  \begingroup
  \edef\v{#1}%
  \ifnum\HOIIHeatBins=16\relax
    \color{black}%
    \ifdim \v pt < 6.25pt      \cellcolor{HOII1}\else
    \ifdim \v pt < 12.50pt     \cellcolor{HOII2}\else
    \ifdim \v pt < 18.75pt     \cellcolor{HOII4}\else
    \ifdim \v pt < 25.00pt     \cellcolor{HOII5}\else
    \ifdim \v pt < 31.25pt     \cellcolor{HOII7}\else
    \ifdim \v pt < 37.50pt     \cellcolor{HOII8}\else
    \ifdim \v pt < 43.75pt     \cellcolor{HOII10}\else
    \ifdim \v pt < 50.00pt     \cellcolor{HOII11}\else
    \ifdim \v pt < 56.25pt     \cellcolor{HOII13}\else
    \ifdim \v pt < 62.50pt     \cellcolor{HOII14}\else
    \color{white}%
    \ifdim \v pt < 68.75pt     \cellcolor{HOII16}\else
    \ifdim \v pt < 75.00pt     \cellcolor{HOII18}\else
    \ifdim \v pt < 81.25pt     \cellcolor{HOII20}\else
    \ifdim \v pt < 87.50pt     \cellcolor{HOII21}\else
    \ifdim \v pt < 93.75pt     \cellcolor{HOII23}\else
                               \cellcolor{HOII24}%
    \fi\fi\fi\fi\fi\fi\fi\fi\fi\fi\fi\fi\fi\fi\fi
  \else
    \color{black}%
    \ifdim \v pt < 4.1667pt    \cellcolor{HOII1}\else
    \ifdim \v pt < 8.3334pt    \cellcolor{HOII2}\else
    \ifdim \v pt < 12.5001pt   \cellcolor{HOII3}\else
    \ifdim \v pt < 16.6668pt   \cellcolor{HOII4}\else
    \ifdim \v pt < 20.8335pt   \cellcolor{HOII5}\else
    \ifdim \v pt < 25.0002pt   \cellcolor{HOII6}\else
    \ifdim \v pt < 29.1669pt   \cellcolor{HOII7}\else
    \ifdim \v pt < 33.3336pt   \cellcolor{HOII8}\else
    \ifdim \v pt < 37.5003pt   \cellcolor{HOII9}\else
    \ifdim \v pt < 41.6670pt   \cellcolor{HOII10}\else
    \ifdim \v pt < 45.8337pt   \cellcolor{HOII11}\else
    \ifdim \v pt < 50.0004pt   \cellcolor{HOII12}\else
    \ifdim \v pt < 54.1671pt   \cellcolor{HOII13}\else
    \ifdim \v pt < 58.3338pt   \cellcolor{HOII14}\else
    \ifdim \v pt < 62.5005pt   \cellcolor{HOII15}\else
    \ifdim \v pt < 66.6672pt   \cellcolor{HOII16}\else
    \color{white}%
    \ifdim \v pt < 70.8339pt   \cellcolor{HOII17}\else
    \ifdim \v pt < 75.0006pt   \cellcolor{HOII18}\else
    \ifdim \v pt < 79.1673pt   \cellcolor{HOII19}\else
    \ifdim \v pt < 83.3340pt   \cellcolor{HOII20}\else
    \ifdim \v pt < 87.5007pt   \cellcolor{HOII21}\else
    \ifdim \v pt < 91.6674pt   \cellcolor{HOII22}\else
    \ifdim \v pt < 95.8341pt   \cellcolor{HOII23}\else
                               \cellcolor{HOII24}%
    \fi\fi\fi\fi\fi\fi\fi\fi\fi\fi\fi\fi\fi\fi\fi\fi\fi\fi\fi\fi\fi\fi\fi
  \fi
  {\normalfont\hocellstrut\v}%
  \endgroup
}

\title{Back to the Roots?\\ Rethinking Multilingual LLMs through\\ Foundational Learner Vocabulary}

\author{Mir Tafseer Nayeem \quad Davood Rafiei\\
Department of Computing Science\\
University of Alberta\\
\texttt{\{mnayeem, drafiei\}@ualberta.ca}\\
}

\iclrfinalcopy

\begin{document}

\maketitle

\begin{abstract}
Multilingual large language models increasingly serve users across languages, yet their tokenizers fragment the lexical core: the words learners encounter first and rely on most. We introduce a new, human-centered and pedagogically grounded perspective that explicitly connects LLM vocabulary to language learner vocabulary, operationalized through \textsc{LexCore}, a 105-language foundational learner-vocabulary lexicon covering approximately 86.2\% of the world's non-English-speaking population. Using \textsc{LexCore}, we study multilingual LLMs from diagnosis to intervention. Across 53 languages and 10 tokenizers, we show that contemporary tokenizers fragment most foundational learner vocabulary, with systematic disparities across resource levels, scripts, and language families. We further show a representation-level association: in bilingual retrieval, lexical grounding degrades as target words require more subword pieces, especially for lower-resource languages, motivating additive embedding composition. Building on these findings, we introduce \textsc{LIFT}, a learner-grounded, tokenizer-native vocabulary-injection method that reuses existing tokenizers, selects fragmented learner words under a fairness-aware maximin budget, and provides a worst-language relative-burden guarantee. \textsc{LIFT} improves several fairness-sensitive tokenization, fragmentation, and adoption metrics on FLORES+ and FineWeb2 without retraining tokenizers from scratch. Finally, in a controlled Gemma-3 4B continued-pretraining study, sum-initialized \textsc{LIFT}-3K achieves the strongest observed quality--parity--efficiency tradeoff under a fixed 2B-token budget, while extending \textsc{LIFT}-5K to 3B tokens yields the highest downstream quality and parity scores across multilingual QA, bidirectional translation, and Information Parity. These results show that foundational learner vocabulary is both a compact diagnostic lens for multilingual tokenizer inequity and a practical basis for targeted, budget-controlled adaptation of existing multilingual LLMs without retraining tokenizers or models from scratch.\footnote{\webIcon{} \github{} \textbf{Project website:} \href{https://tafseer-nayeem.github.io/LexCore}{\texttt{\path{https://tafseer-nayeem.github.io/LexCore}}}}
\end{abstract}

\section{Introduction}
\label{sec:intro}

Multilingual large language models (LLMs) now support an impressive range of languages and tasks, yet their multilingual competence remains uneven: performance, reliability, and language coverage are typically strongest for high-resource languages, especially English, and weaker for many others~\citep{grattafiori2024llama3,ustun-etal-2024-aya,QIN2025101118}. Existing remedies often address this imbalance through multilingual continued pretraining~\citep{penedo2025fineweb} or instruction tuning~\citep{singh-etal-2024-aya}, after the tokenizer has already fixed the basic units of representation. We instead argue for rethinking multilingual LLMs from an earlier point in the pipeline: the lexical units they are asked to represent. Our human-centered lens is \emph{foundational learner vocabulary}: the words learners encounter early, rely on heavily, and use to build communicative competence. Language pedagogy treats such vocabulary as central to early comprehension and broader lexical development~\citep{Nation2001LearningVocabulary,webb2017vocabulary,Schmitt2019VocabularyAgenda}. For multilingual LLMs, this vocabulary provides a compact but revealing lexical core: if the words learners need first are fragmented or weakly supported, multilingual competence is fragile at one of its most basic levels.

This perspective connects human language learning to multilingual language modeling. In second-language acquisition, learners relate a new language (\textit{L2}) to a stronger first language (\textit{L1}), especially when mapping early word forms to meaning~\citep{Odlin1989,KROLL1994149}. We use this as an analogy, not as a claim that LLMs learn like humans: English functions as the 
lexical reference point in multilingual modeling~\citep{zhao2024how}, while target-language words must be represented through the model's shared tokenizer vocabulary. Unlike human learners, LLMs do not operate over words directly; their basic units are tokenizer entries~\citep{mielke2021between}. When a foundational target-language word is split into multiple subword pieces while its English counterpart remains compact, the model must compose a fragmented lexical item before it can ground the word lexically or use it fluently. This motivates our central question: \emph{Do multilingual LLMs support the words learners need first, and can this lexical core guide diagnosis, intervention, and downstream adaptation?}

\begin{figure*}[t]
    \centering
    \includegraphics[scale=0.54]{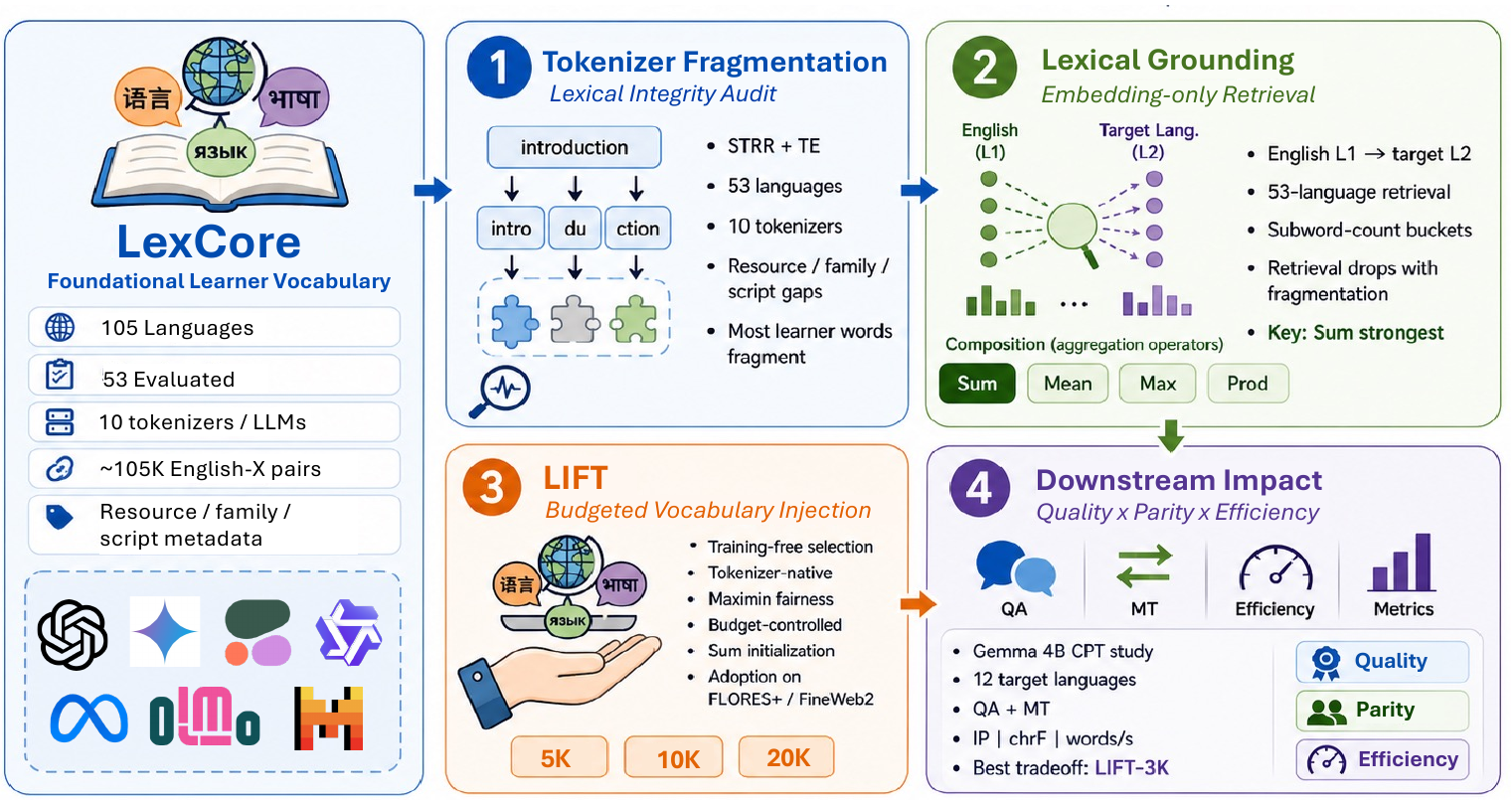}
    \vspace{-3.5mm}
    \caption{\small Overview of the paper. \textsc{LexCore} provides a 105-language foundational learner-vocabulary lexicon, with 53 languages evaluated in the main study. The four numbered panels summarize our proposed pipeline: \textbf{(1)} tokenizer fragmentation analysis, \textbf{(2)} lexical grounding via embedding-only retrieval, \textbf{(3)} \lift as a budgeted learner-grounded vocabulary intervention, and \textbf{(4)} downstream evaluation of quality, parity, and efficiency.
    \vspace{-4mm}
    }
    \label{fig:teaser-figure}
\end{figure*}

Tokenization is the natural starting point for this question because it is not a neutral preprocessing step, but a core modeling decision that determines the discrete units over which LLMs operate~\citep{mielke2021between,alqahtani-etal-2026-stop}. Modern subword tokenizers, including BPE and SentencePiece-style methods, are typically induced from corpus statistics~\citep{10.5555/177910.177914,sennrich-etal-2016-neural,kudo-richardson-2018-sentencepiece}; as a result, their vocabulary capacity tends to favor languages, scripts, and domains that dominate the training data. This can create systematic cross-lingual inequities: some languages require many more tokens to encode the same content~\citep{ahia-etal-2023-languages,petrov2023language}, increasing fragmentation, latency, inference cost, and context-window pressure, with downstream consequences for multilingual quality and scalability~\citep{lotz2025beyond,arnett2025explaining}. Yet practical remedies remain difficult. Training a new multilingual tokenizer can require model retraining or costly adaptation~\citep{foroutan-etal-2026-parity}, while unconstrained vocabulary expansion scales poorly as the number of languages grows. This tension motivates a more targeted question: can we use a compact learner-vocabulary core to diagnose where existing tokenizers fail, expand them under a controlled budget, and improve multilingual behavior without rebuilding tokenizers from scratch?

We answer this question through the four-stage pipeline as shown in Figure~\ref{fig:teaser-figure}. We introduce a human-centered perspective that connects LLM vocabulary to language learner vocabulary, operationalized through \textsc{LexCore}: a 105-language foundational learner-vocabulary lexicon covering approximately 86.2\% of the world's non-English-speaking population. Using a 53-language evaluation subset of \textsc{LexCore},
\tikz[baseline=(X.base)]\node (X) [draw, circle, inner sep=1pt, fill=black!7] {\textbf{1}};
we audit type-level lexical integrity across 10 tokenizers using \textsc{STRR} and \textsc{TE}, showing that even the strongest tokenizer preserves only about one-fifth of foundational learner vocabulary as atomic units, with disparities across resource levels, scripts, and language families.
\tikz[baseline=(X.base)]\node (X) [draw, circle, inner sep=1pt, fill=black!7] {\textbf{2}};
We show a representation-level association between fragmentation and lexical grounding: in bilingual retrieval, performance degrades as target words require more subword pieces, especially for lower-resource languages, motivating additive embedding composition.
\tikz[baseline=(X.base)]\node (X) [draw, circle, inner sep=1pt, fill=black!7] {\textbf{3}};
We propose \lift, a learner-grounded, tokenizer-native vocabulary-injection method that reuses existing tokenizers rather than training new ones from scratch. \textsc{LIFT} selects fragmented surface forms under a global budget using a fairness-aware maximin objective, provides a worst-language relative-burden guarantee, and improves fairness-sensitive tokenization, fragmentation, and injected-token adoption metrics on FLORES+ and FineWeb2.
\tikz[baseline=(X.base)]\node (X) [draw, circle, inner sep=1pt, fill=black!7] {\textbf{4}};
We validate downstream impact through controlled Gemma-3 4B continued pretraining: injected tokens are initialized from summed subword embeddings to receive learning signal from the adaptation corpora. Under the fixed 2B-token budget, \textsc{LIFT}-3K achieves the strongest observed quality--parity--efficiency tradeoff across QA, bidirectional translation, Information Parity, and decoding efficiency, while extending \textsc{LIFT}-5K to 3B tokens yields the highest downstream quality and parity scores. Collectively, these findings show that foundational learner vocabulary is both a diagnostic lens for multilingual tokenizer inequity and a budget-controlled basis for improving existing multilingual LLMs through targeted vocabulary expansion.

\section{Evaluation Setup}
\label{sec:resource-eval}

\paragraph{\textsc{LexCore}: A human-centered foundation.} We operationalize our pedagogically motivated learner-vocabulary lens through \textsc{LexCore}, a multilingual lexicon covering 105 languages and approximately 105{,}000 English--target-language bilingual word pairs. The lexicon covers approximately 86.2\% of the world's non-English-speaking population.\footnote{Population coverage is estimated using \href{https://www.ethnologue.com/}{Ethnologue} data, accessed March 2026.} 
Its primary source is \texttt{1000MostCommonWords},\footnote{\url{https://1000mostcommonwords.com}; see also the platform description on the \href{https://1000mostcommonwords.com/about/}{About page}.}
a language-learning platform that curates lists of 1{,}000 common words per language for learners, with language-specific entries and translations, contributed by language experts worldwide and broad learner use. We use \textsc{LexCore} not as a complete model of lexical competence, but as a compact, standardized, and pedagogically meaningful approximation of the lexical core that many learners encounter first, rely on frequently, and use to build communicative competence. Appendix~\ref{app:lexcore-validation} validates its coverage using independent vocabulary resources and corpus evidence.

Throughout the paper, we use the 53 \textsc{LexCore} languages that overlap with the Aya Dataset~\citep{singh-etal-2024-aya}, a widely used multilingual instruction-tuning resource with broad language coverage, making it a practical basis for selecting a diverse and experimentally tractable set of languages spanning resource levels, language families, and scripts. We evaluate 10 contemporary tokenizer/model families over this 53-language subset. The only exception is the downstream continued-pretraining study, where we restrict evaluation to the 12-language intersection of Global-MMLU-Lite~\citep{singh-etal-2025-global} and FLORES+~\citep{nllb-24}. This follows best practices for multilingual evaluation by prioritizing human-annotated QA data over machine-translated test items~\citep{arnett2025multilingualBestPractices}, while ensuring a shared language set for QA and bidirectional machine translation. Appendix Table~\ref{tab:full-languages} provides full language metadata, and Table~\ref{tab:model-details} provides model/tokenizer details.

\section{Lexical Integrity in Multilingual Tokenizers}
\label{sec:tokenizer-fragmentation}

We first ask how well contemporary tokenizers preserve foundational learner vocabulary as atomic lexical units. This question is tokenizer-native: before studying downstream behavior, we need a diagnostic that measures what the tokenizer itself does to words learners encounter early and use frequently. We therefore evaluate lexical integrity at the \emph{type level}, asking whether each learner word remains a single token or is fragmented into multiple pieces. This complements corpus-level metrics such as fertility or tokens-per-byte, which summarize behavior over running text but can compress allocation differences into a narrow numeric band~\citep{rust-etal-2021-good,ali-etal-2024-tokenizer}. In contrast, a type-level diagnostic exposes how much direct lexical coverage is missing and where it occurs, making it interpretable and actionable for fairness-oriented multilingual tokenizer design~(\sref{sec:lift}).

\paragraph{Single-Token Retention Rate (STRR).}
Let $T$ denote a tokenizer and $W_\ell$ a \emph{type-based} learner wordlist for language $\ell$, consisting of distinct word forms, each counted once regardless of corpus frequency. For a word type $w \in W_\ell$, let $|T(w)|$ denote the number of tokens produced by applying tokenizer $T$ to $w$. We define the \emph{Single-Token Retention Rate} (STRR) as
\begin{equation}
\mathrm{STRR}(T; W_\ell)
= \frac{1}{|W_\ell|}
\sum_{i=1}^{|W_\ell|}
\mathbf{1}\!\left(|T(w_i)| = 1\right)
\times 100 .
\end{equation}
where $\mathbf{1}(\cdot)$ is the indicator function. STRR measures the percentage of learner word \emph{types} preserved as atomic units under tokenization. Higher STRR indicates stronger lexical integrity, reflecting a tokenizer's ability to represent complete word forms without unnecessary fragmentation. Because STRR is computed over types rather than token frequencies, it isolates tokenizer behavior from corpus usage statistics and provides a controlled cross-lingual diagnostic of lexical coverage. We also report Tokenizer Efficiency (TE), a vocabulary-size-normalized STRR summary; its formal definition and interpretation are provided in Appendix Section~\ref{sec:te}.

\vspace{-1.25mm}
\subsection{Results and Analysis}
\label{sec:rq1-results}

\paragraph{Foundational learner vocabulary remains heavily fragmented.}
Table~\ref{tab:STRR-groups} summarizes tokenizer-level STRR across 53 languages, with full per-language STRR~(Table~\ref{tab:strr_53lang_matrix_split}) and token-length distributions~(Table~\ref{tab:tokenlen_3metric_matrix_split}) of Appendix. Even the strongest tokenizer preserves only a small fraction of foundational learner vocabulary as atomic units: Gemma-3 achieves the highest average STRR ($19.62\%$), followed by Aya-Expanse ($16.94\%$) and GPT-5/GPT-OSS ($15.71\%$). Thus, most learner words are still fragmented, including words central to early language use and comprehension. Vocabulary size alone does not explain this pattern: Aya-Expanse is comparable in size to Gemma-3 but lower in STRR, while GPT-5/GPT-OSS use about 200K entries and still fall behind. Lexical integrity therefore depends less on raw vocabulary scale than on how capacity is allocated across languages.

\vspace{-2.25mm}
\paragraph{Coverage is uneven across resources, families, and scripts.}
The grouped results reveal persistent allocation asymmetries. High-resource languages receive much stronger single-token coverage than low-resource languages: Gemma-3 reaches $27.88\%$ STRR for high-resource languages but only $13.43\%$ for low-resource languages, while Aya-Expanse drops from $26.83\%$ to $11.42\%$. Script and family effects are sharper: many non-Latin scripts remain heavily fragmented, and Dravidian languages form the clearest failure case. GPT-4, Llama-3.1, and OLMo-3 are near $0.15\%$ STRR for Dravidian languages, Aya-Expanse reaches only $0.18\%$, and even Gemma-3 rises only to $4.75\%$.

\vspace{2.50mm}
\begin{keybox}
\small \textbf{Main finding and implication.} Modern tokenizers fragment most foundational learner vocabulary unevenly: resource-rich, Latin-script, and some family groups receive stronger lexical integrity, while low-resource, non-Latin, and especially Dravidian languages remain under-covered. STRR exposes this pre-inference allocation bias and motivates our next question: whether fragmentation weakens multilingual lexical grounding~(\sref{sec:lexical-grounding}).
\end{keybox}

\begin{table*}[t]
\vspace{-2.0mm}
\centering
\scriptsize
\setlength{\tabcolsep}{0.7pt}
\renewcommand{\arraystretch}{1.15}

\newcolumntype{V}{!{\vrule width 0.35pt}}

\newcommand{\TokW}{3.05cm}
\newcommand{\VocabW}{1.10cm}
\newcommand{\NumW}{0.86cm} 

\newcolumntype{L}{>{\raggedright\arraybackslash}p{\TokW}}
\newcolumntype{N}{>{\centering\arraybackslash}p{\VocabW}}
\newcolumntype{S}{>{\centering\arraybackslash}p{\NumW}}

\providecolor{STRRHeadBG}{RGB}{250,250,250}
\providecolor{STRRHeadFG}{HTML}{111827}
\newcommand{\Hdr}[1]{\textcolor{STRRHeadFG}{\bfseries #1}}
\newcommand{\SubHdr}[1]{\textcolor{STRRHeadFG}{\scriptsize #1}}

\newcommand{\CountHead}[2]{\shortstack{\SubHdr{#1}\\[-0.15em]{\scriptsize[#2]}}}

\newcommand{\HCell}[1]{\makebox[\NumW][c]{\ho{#1}}}

\caption{
\small Tokenizer-level STRR summaries across 53 languages. Columns report vocabulary size, average STRR, TE, and mean STRR by resource class, language family, and script. Gemma-3 achieves the highest STRR ($19.62\%$) and TE ($3.62$), but all tokenizers still fragment most learner vocabulary, with weaker retention for low-resource and non-Latin languages. The near-identical GPT-4 and OLMo-3 profiles reflect shared tokenizer provenance rather than independent tokenizer behavior: OLMo-3 uses a \texttt{cl100k}-compatible vocabulary with 100\% ID/rank agreement over shared GPT-4 token surfaces. Group definitions, abbreviations, and counts are provided in Appendix Table~\ref{tab:catalog-composition-appendix} and full per-language STRR is presented in Appendix Table~\ref{tab:strr_53lang_matrix_split}.
}
\vspace{-1.0mm}
\resizebox{\linewidth}{!}{%
\begin{tabular}{@{} L N S S V S S S V S S S S S V S S S S @{}}
\toprule

\rowcolor{STRRHeadBG}
\multicolumn{1}{c}{\Hdr{Tokenizers}}
& \shortstack{\Hdr{Vocab}\\[-0.15em]\Hdr{Size}}
& \shortstack{\Hdr{Avg.}\\[-0.15em]\Hdr{STRR}}
& \Hdr{TE}
& \multicolumn{3}{cV}{\Hdr{Resource Class}}
& \multicolumn{5}{cV}{\Hdr{Language Family}}
& \multicolumn{4}{c}{\Hdr{Language Scripts}}
\\

\rowcolor{STRRHeadBG}
& & &
& \CountHead{High}{17} 
& \CountHead{Mid}{13} 
& \CountHead{Low}{23}
& \CountHead{IndoE}{24} 
& \CountHead{NigerC}{6} 
& \CountHead{AustN}{5} 
& \CountHead{Drav}{4} 
& \CountHead{Others}{14}
& \CountHead{Latn}{28} 
& \CountHead{Arab}{5} 
& \CountHead{Cyrl}{4} 
& \CountHead{Others}{16}
\\
\midrule

\href{https://platform.openai.com/docs/models/gpt-4}{openai/GPT-4} 
& 100,277 & 8.59 & 1.72
& \HCell{12.42} & \HCell{5.87} & \HCell{7.30}
& \HCell{8.27} & \HCell{10.67} & \HCell{11.76} & \HCell{0.15} & \HCell{9.52}
& \HCell{13.45} & \HCell{6.42} & \HCell{2.59} & \HCell{2.26}
\\

\href{https://platform.openai.com/docs/models/gpt-5}{openai/GPT-5}
& 200,019 & 15.71 & 2.96
& \HCell{21.37} & \HCell{14.18} & \HCell{12.39}
& \HCell{16.28} & \HCell{16.80} & \HCell{17.23} & \HCell{1.70} & \HCell{17.73}
& \HCell{19.65} & \HCell{19.87} & \HCell{10.94} & \HCell{8.71}
\\

\href{https://huggingface.co/openai/gpt-oss-120b}{openai/gpt-oss-120b}
& 200,019 & 15.71 & 2.96
& \HCell{21.37} & \HCell{14.18} & \HCell{12.39}
& \HCell{16.28} & \HCell{16.80} & \HCell{17.23} & \HCell{1.70} & \HCell{17.73}
& \HCell{19.65} & \HCell{19.87} & \HCell{10.94} & \HCell{8.71}
\\

\href{https://huggingface.co/CohereLabs/aya-expanse-32b}{CohereLabs/aya-expanse-32b}
& 255,029 & {\ul 16.94} & {\ul 3.13}
& \HCell{26.83} & \HCell{13.77} & \HCell{11.42}
& \HCell{17.74} & \HCell{14.56} & \HCell{20.28} & \HCell{0.18} & \HCell{20.19}
& \HCell{21.65} & \HCell{20.70} & \HCell{13.19} & \HCell{8.47}
\\

\href{https://huggingface.co/mistralai/Ministral-3-14B-Base-2512}{mistralai/Ministral-3-14B}
& 131,072 & 12.58 & 2.46
& \HCell{18.57} & \HCell{10.72} & \HCell{9.21}
& \HCell{12.74} & \HCell{11.68} & \HCell{14.00} & \HCell{0.75} & \HCell{15.58}
& \HCell{15.78} & \HCell{18.52} & \HCell{9.12} & \HCell{5.99}
\\

\href{https://huggingface.co/meta-llama/Llama-3.1-70B}{meta-llama/Llama-3.1-70B}
& 128,256 & 11.22 & 2.20
& \HCell{15.85} & \HCell{10.01} & \HCell{8.47}
& \HCell{10.81} & \HCell{11.50} & \HCell{13.17} & \HCell{0.15} & \HCell{14.26}
& \HCell{14.25} & \HCell{14.57} & \HCell{7.77} & \HCell{5.71}
\\

\href{https://huggingface.co/Qwen/Qwen3-32B}{Qwen/Qwen3-32B}
& 151,669 & 11.90 & 2.30
& \HCell{17.84} & \HCell{10.17} & \HCell{8.50}
& \HCell{10.87} & \HCell{10.75} & \HCell{13.09} & \HCell{0.50} & \HCell{17.01}
& \HCell{14.10} & \HCell{19.10} & \HCell{8.03} & \HCell{6.78}
\\

\href{https://huggingface.co/google/gemma-3-27b-pt}{google/gemma-3-27b}
& 262,145 & \textbf{19.62} & \textbf{3.62}
& \HCell{27.88} & \HCell{19.77} & \HCell{13.43}
& \HCell{20.77} & \HCell{14.58} & \HCell{20.75} & \HCell{4.75} & \HCell{23.67}
& \HCell{21.35} & \HCell{20.40} & \HCell{12.31} & \HCell{18.17}
\\

\href{https://huggingface.co/allenai/Olmo-3-1125-32B}{allenai/Olmo-3-1125-32B}
& 100,278 & 8.59 & 1.72
& \HCell{12.41} & \HCell{5.87} & \HCell{7.30}
& \HCell{8.27} & \HCell{10.67} & \HCell{11.76} & \HCell{0.15} & \HCell{9.52}
& \HCell{13.45} & \HCell{6.42} & \HCell{2.59} & \HCell{2.26}
\\

\href{https://huggingface.co/deepseek-ai/DeepSeek-V3.2}{deepseek-ai/DeepSeek-V3.2}
& 128,815 & 11.45 & 2.24
& \HCell{15.94} & \HCell{10.94} & \HCell{8.42}
& \HCell{10.58} & \HCell{11.17} & \HCell{13.45} & \HCell{0.33} & \HCell{15.53}
& \HCell{14.23} & \HCell{13.42} & \HCell{7.43} & \HCell{6.98}
\\

\bottomrule
\end{tabular}%
}
\vspace{-1.20mm}
\label{tab:STRR-groups}
\end{table*}

\section{Compositional Lexical Grounding in Multilingual Embeddings}
\label{sec:lexical-grounding}

Our goal is to evaluate whether tokenizer fragmentation weakens lexical grounding in the model's native embedding space. Foundational learner vocabulary is often fragmented by multilingual tokenizers, as shown in Section~\ref{sec:tokenizer-fragmentation}; we therefore ask whether word-level cross-lingual structure can be recovered from token embeddings alone, without contextual layers, attention, or learned cross-lingual mappings. This design isolates the effect of tokenizer-induced segmentation and subword composition on bilingual lexical alignment, while building on evidence that token embeddings encode substantial lexical and cross-lingual structure~\citep{lee2025shared,kulkarni2026disentangling}. In language-learning terms, English provides the \textit{L1} anchor, while each target language is treated as the \textit{L2} whose lexical grounding is evaluated (e.g., using English \emph{house} as the anchor to retrieve French \emph{maison}).

Let $\mathcal{L}$ denote the set of 53 target languages (discussed in Section~\ref{sec:resource-eval}). For each language $x \in \mathcal{L}$, let $\mathcal{P}_x$ denote the bilingual learner lexicon between English and $x$, defined as
\[
\mathcal{P}_x = \{(w_i^{\mathrm{en}}, w_i^x)\}_{i=1}^{N_x},
\]
where $w_i^{\mathrm{en}}$ is an English learner word, $w_i^x$ is its aligned form in language $x$, and $N_x = |\mathcal{P}_x|$. For a model with vocabulary $V$ and input embedding matrix $E \in \mathbb{R}^{|V|\times d}$, let $e(t)\in\mathbb{R}^d$ denote the embedding of token $t\in V$. Each surface form is tokenized as
\[
T(w) = (t_1,\ldots,t_k), \qquad k = |T(w)|.
\]
\paragraph{Filtering and subword composition.}
To avoid trivial retrieval shortcuts, we retain only non-empty single-word forms on both sides and remove pairs in which the target-language form exactly matches an English candidate in the same language-specific lexicon. For each retained word $w$, we construct a word-level vector from its token embeddings:
\[
v_C(w) = C(e(t_1),\ldots,e(t_k)) \in \mathbb{R}^d,
\]
where $C$ is a fixed composition operator. We evaluate \textsc{Sum}, \textsc{Mean}, \textsc{Max}, and \textsc{Prod} (elaborated in Appendix Table~\ref{tab:composition-ops}). All operators reduce to the original token embedding when $k=1$, so their differences arise only when words require subword composition.

\paragraph{Embedding-only bilingual retrieval.}
For each language $x$ and composition operator $C$, we perform bilingual retrieval over the aligned lexicon $\mathcal{P}_x$. Given an English query word $w_i^{\mathrm{en}}$, we use its composed vector $v_C(w_i^{\mathrm{en}})$ to search over all composed target-language candidates $\{v_C(w_j^x)\}_{j=1}^{N_x}$, including the aligned target form $w_i^x$. Retrieval is based on cosine similarity:
\[
s_{ij} =
\cos\!\left(v_C(w_i^{\mathrm{en}}), v_C(w_j^x)\right).
\]
The correct target is the aligned item $j=i$. We report Precision@1 and Mean Reciprocal Rank (MRR). To connect retrieval behavior to tokenizer fragmentation, we stratify target-language words by token-length buckets:
\[
|T(w^x)| \in \{1,2,3\text{--}4,5+\}.
\]
Thus, STRR measures how often a tokenizer preserves whole word types, whereas these target-token buckets measure how retrieval changes as target-side compositional burden increases.

\begin{wrapfigure}{r}{0.55\textwidth}
\vspace{-4mm}
\centering
\includegraphics[width=0.55\textwidth]{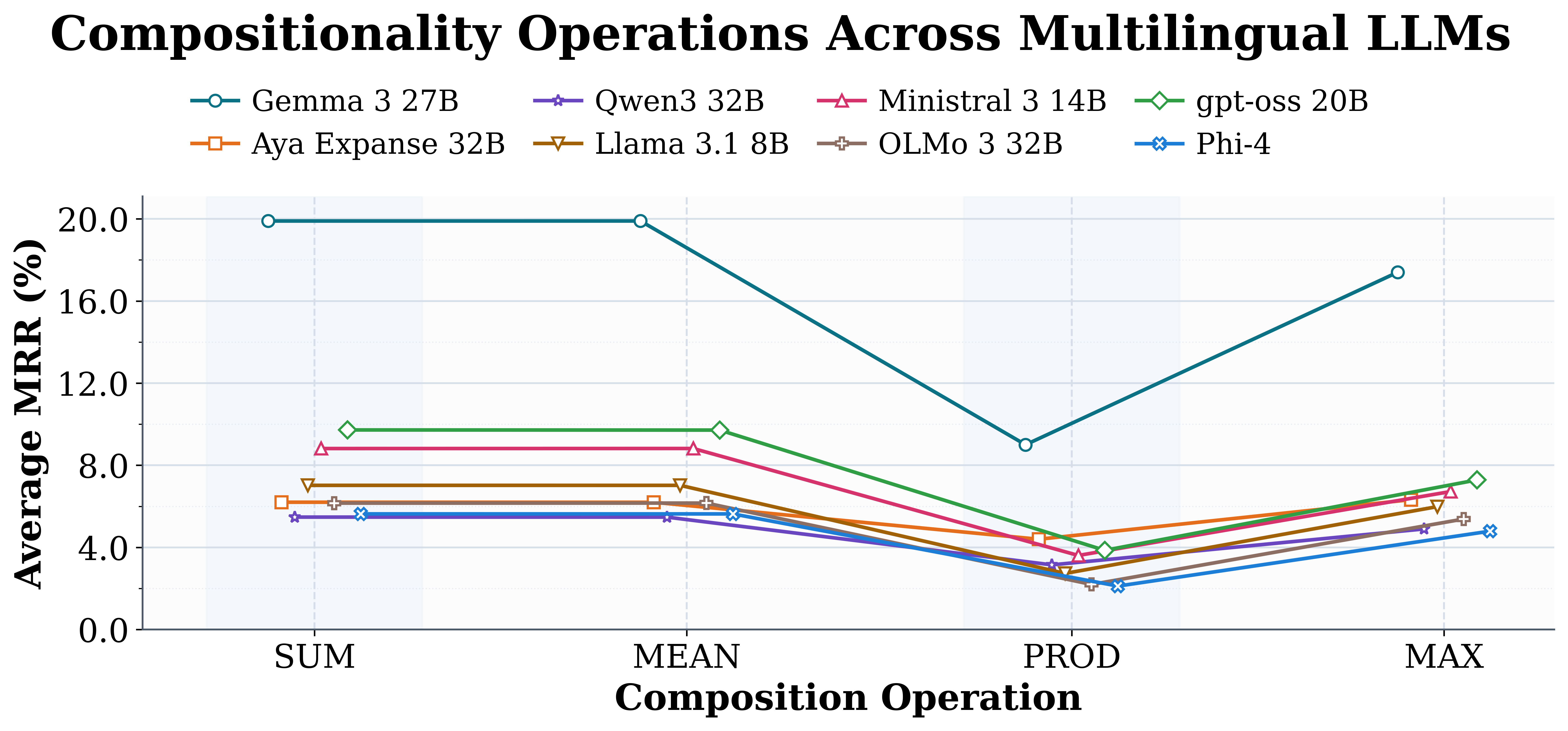}
\vspace{-3mm}
\caption{\small Composition-operation sensitivity across multilingual LLM embeddings, measured by average MRR.}
\label{fig:compositionality-ops-main}
\vspace{-4mm}
\end{wrapfigure}

\paragraph{Results and analysis.}
Figure~\ref{fig:compositionality-ops-main} shows that \textsc{Sum} is the strongest and most stable embedding-only composition operator across models. \textsc{Mean} remains competitive, but \textsc{Sum} provides the most reliable way to aggregate existing subword embeddings into word-level representations, whereas \textsc{Prod} consistently underperforms. This result is important for the next stage of the paper: if a fragmented word is later injected as a new vocabulary item, the sum of its existing subword embeddings provides a natural, model-native initialization~(\sref{sec:downstream-impact}).

\begin{figure*}[t]
    \centering
    \includegraphics[width=\linewidth,height=7cm,keepaspectratio]{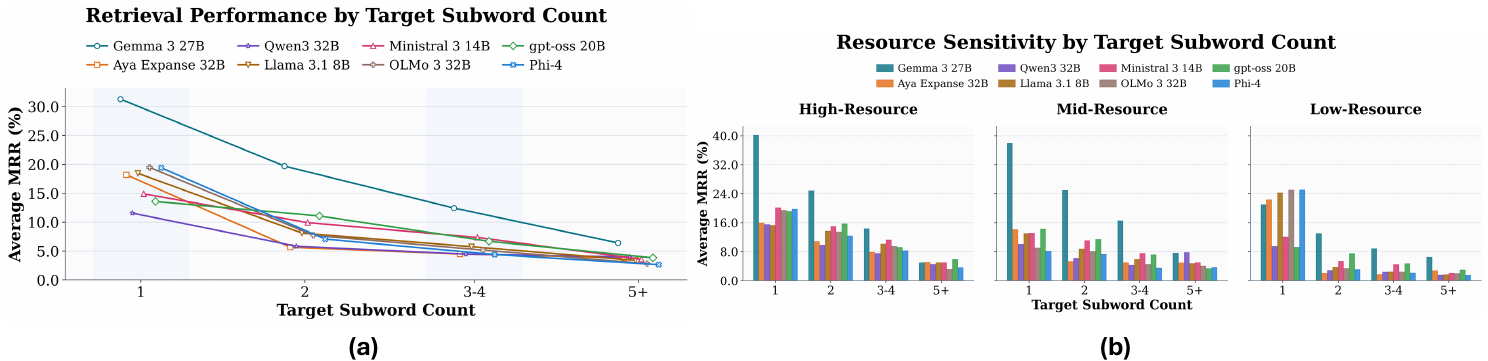}
    \vspace{-4mm}
    \caption{\textbf{Retrieval under target-side subword burden.} Average MRR decreases as target words require more subword pieces, both overall and by resource class, with sharper degradation in lower-resource languages. Corresponding P@1 results are shown in Figure~\ref{fig:operations-regimes-appendix} of Appendix.}
    \vspace{-2.0mm}
    \label{fig:operations-regimes-main}
\end{figure*}

Figure~\ref{fig:operations-regimes-main} links this compositional behavior to tokenizer fragmentation. Panel~(a) shows that retrieval performance declines as the target lexical item requires more subword pieces: single-token targets are easiest to retrieve, while words split into three or more pieces show weaker grounding. Panel~(b) shows that this degradation is resource-sensitive. High-resource languages retain stronger retrieval under mild fragmentation, whereas mid- and low-resource languages deteriorate more quickly as target-side token count increases. Together with the STRR analysis in Section~\ref{sec:tokenizer-fragmentation}, this establishes a representation-level link: tokenizer-level lexical preservation is associated with stronger performance on harder cross-lingual retrieval buckets. The P@1 results are shown in Appendix Figures~\ref{fig:operations-regimes-appendix} and~\ref{fig:compositionality-ops-appendix}.

\vspace{1.50mm}
\begin{keybox}
\small \textbf{Main finding and implication.} \textsc{Sum} is the most stable composition operator, and retrieval degrades as target-side token length increases, especially under lower-resource conditions. Fragmented learner vocabulary is therefore harder to ground cross-lingually, motivating sum-based initialization for newly injected tokens.
\end{keybox}

\section{\textsc{LIFT}: Budgeted Learner-Grounded Vocabulary Injection}
\label{sec:lift}

Our objective is to turn the tokenizer diagnostic from the previous sections into a controlled intervention for reducing learner-vocabulary fragmentation. Given a global injection budget $B$, we ask which learner words should be added to an existing tokenizer so that fragmentation is reduced while benefits are distributed fairly across languages. We propose \lift, a learner-grounded, tokenizer-native injection-selection method that is training-free at the selection stage. Rather than retraining a tokenizer from scratch, \lift augments an existing tokenizer with selected learner-word tokens using only tokenizer-observable quantities: whether a word is fragmented, how severely it is fragmented, and which languages share the same surface form.

\paragraph{Design rationale.}
\lift is designed around three constraints. First, it is diagnostic-grounded: only words identified as fragmented by STRR are eligible for injection. Second, it is budget-controlled: the global budget $B$ explicitly limits vocabulary growth. Third, it is fairness-aware: because languages begin with different fragmentation burdens, \lift equalizes relative burden reduction rather than raw token savings.

\paragraph{Candidate set and fragmentation burden.}
Since STRR identifies which learner words are not preserved as atomic units, it defines the injectable candidates for each language $\ell$ with learner vocabulary word list $W_\ell$ and tokenizer $T$:
\begin{equation}
\mathcal{C}_\ell = \{\, w \in W_\ell : |T(w)| > 1 \,\},
\qquad
b_\ell(w) = |T(w)| - 1 .
\label{eq:candidate-burden}
\end{equation}
Here, $\mathcal{C}_\ell$ contains learner words that are not single-token under $T$, and $b_\ell(w)$ measures their excess segmentation beyond a single-token representation. The total unmet burden for language $\ell$ is
\begin{equation}
U_\ell = \sum_{w \in \mathcal{C}_\ell} b_\ell(w).
\label{eq:burden-lang}
\end{equation}
Thus, $U_\ell$ summarizes type-level excess segmentation over language $\ell$'s learner vocabulary.

\paragraph{Shared vocabulary and global budget.}
Because tokenizer vocabularies are shared across languages, \lift injects unique surface forms rather than language-specific copies. Let $\mathcal{G}$ be the global set of candidate strings, and let $x_u \in \{0,1\}$ indicate whether candidate $u \in \mathcal{G}$ is injected:
\begin{equation}
\mathcal{G} = \bigcup_{\ell \in \mathcal{L}} \mathcal{C}_\ell,
\qquad
\sum_{u \in \mathcal{G}} x_u \le B .
\label{eq:global-budget}
\end{equation}
For each language $\ell$, the burden associated with a global candidate $u$ and the burden removed under a selection $\mathbf{x}$ are
\begin{equation}
b_\ell(u) =
\begin{cases}
|T(u)| - 1, & u \in \mathcal{C}_\ell, \\
0, & \text{otherwise},
\end{cases}
\qquad
I_\ell(\mathbf{x}) = \sum_{u \in \mathcal{G}} x_u\, b_\ell(u).
\label{eq:global-burden-removed}
\end{equation}
Thus, \lift is globally shared but language-aware: one injected string can benefit multiple languages when the same surface form appears across their candidate sets, while gains are tracked separately for each language.

\paragraph{Relative burden reduction.}
Raw burden reduction is not comparable across languages because languages begin with different fragmentation levels. We therefore normalize by each language's initial unmet burden:
\begin{equation}
R_\ell(\mathbf{x}) = \frac{I_\ell(\mathbf{x})}{U_\ell},
\qquad
\mathcal{L}^+ = \{\, \ell \in \mathcal{L} : U_\ell > 0 \,\}.
\label{eq:relative-gain}
\end{equation}
Without this normalization, languages with larger absolute fragmentation could dominate the budget simply because they offer larger raw gains.

\begin{table*}[t]
\centering
\small
\setlength{\tabcolsep}{4.35pt}
\renewcommand{\arraystretch}{0.65}
\caption{\textbf{Tokenizer-level comparison on FLORES+ and FineWeb2.} Lower is better for all metrics. \lift improves several compression, fairness, and fragmentation metrics under controlled budgets; Greedy is an unconstrained large-vocabulary reference and excluded from best-value highlighting.
\vspace{-1.25mm}
}
\label{tab:vocab_injection_main}
\resizebox{13.75cm}{!} 
{
\begin{tabular}{>{\raggedright\arraybackslash}p{4.58cm}cccccccc}
\toprule
& \multicolumn{4}{c}{\includegraphics[height=0.32cm]{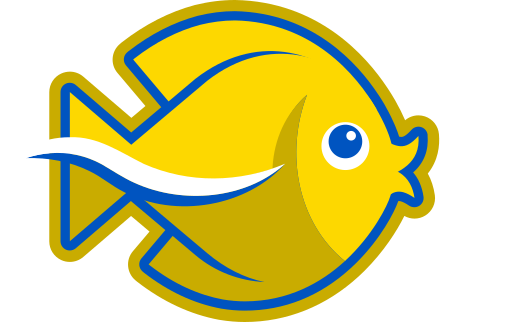}\,\hspace{0.18em}\textbf{FLORES+}} & \multicolumn{4}{c}{\includegraphics[height=0.32cm]{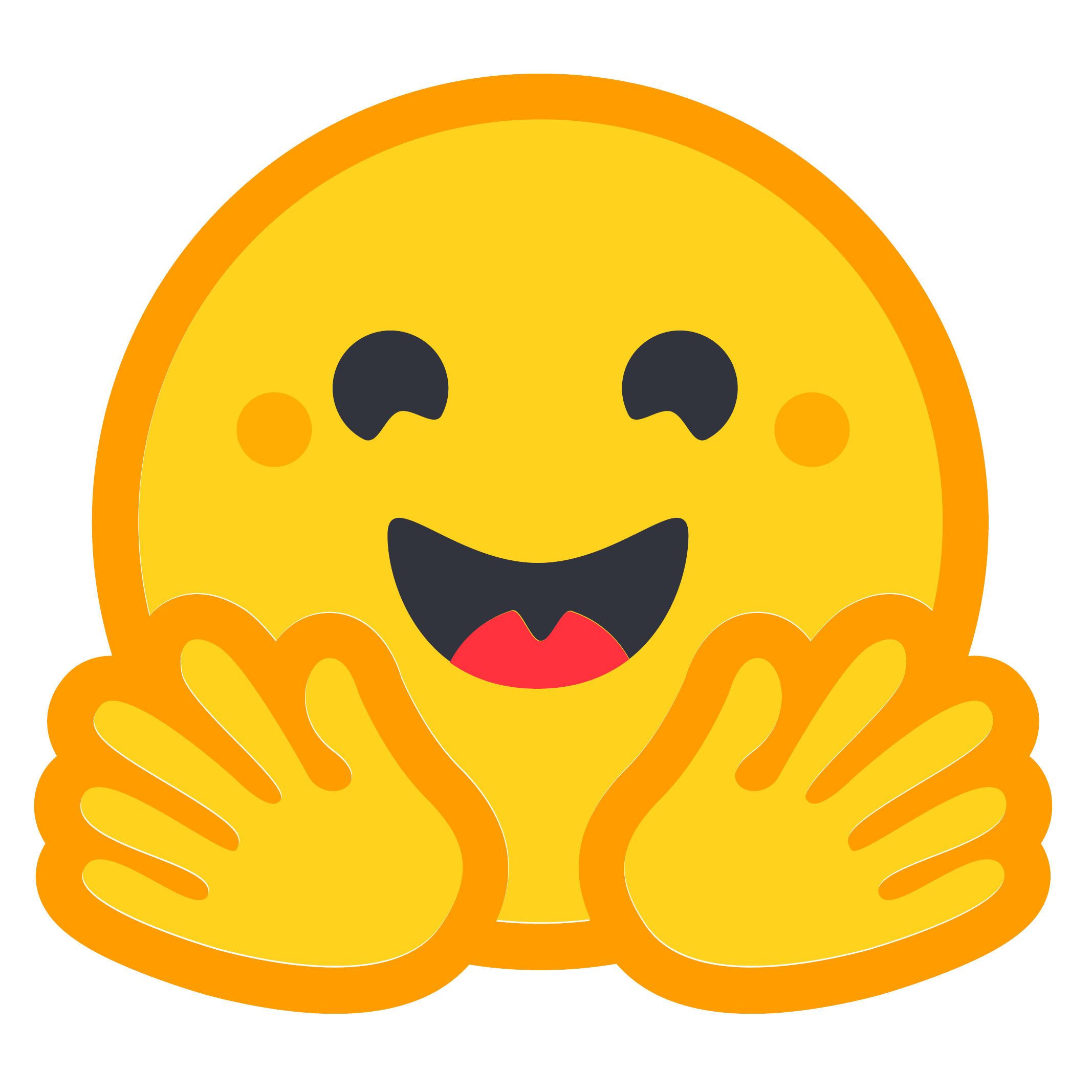}\,\hspace{0.18em}\textbf{FineWeb2}} \\
\cmidrule(lr){2-5}\cmidrule(lr){6-9}
\textbf{Tokenizer} & \textbf{CTC (K)}$\downarrow$ & \textbf{TP}$\downarrow$ & \textbf{TFG}$\downarrow$ & \textbf{MTP}$\downarrow$ & \textbf{TPB}$\downarrow$ & \textbf{SF}$\downarrow$ & \textbf{TFG}$\downarrow$ & \textbf{PCW}$\downarrow$ \\
\midrule
\rowcolor{SectionGray}\multicolumn{9}{l}{\textit{\textbf{Base tokenizers}}} \\
\includegraphics[height=0.32cm]{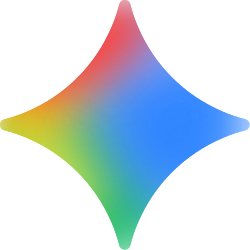}\,\hspace{0.18em}Gemma-3 & \textbf{87.1} & 0.656 & 0.112 & 1.402 & 0.229 & 2.283 & 0.170 & 0.661 \\
\includegraphics[height=0.32cm]{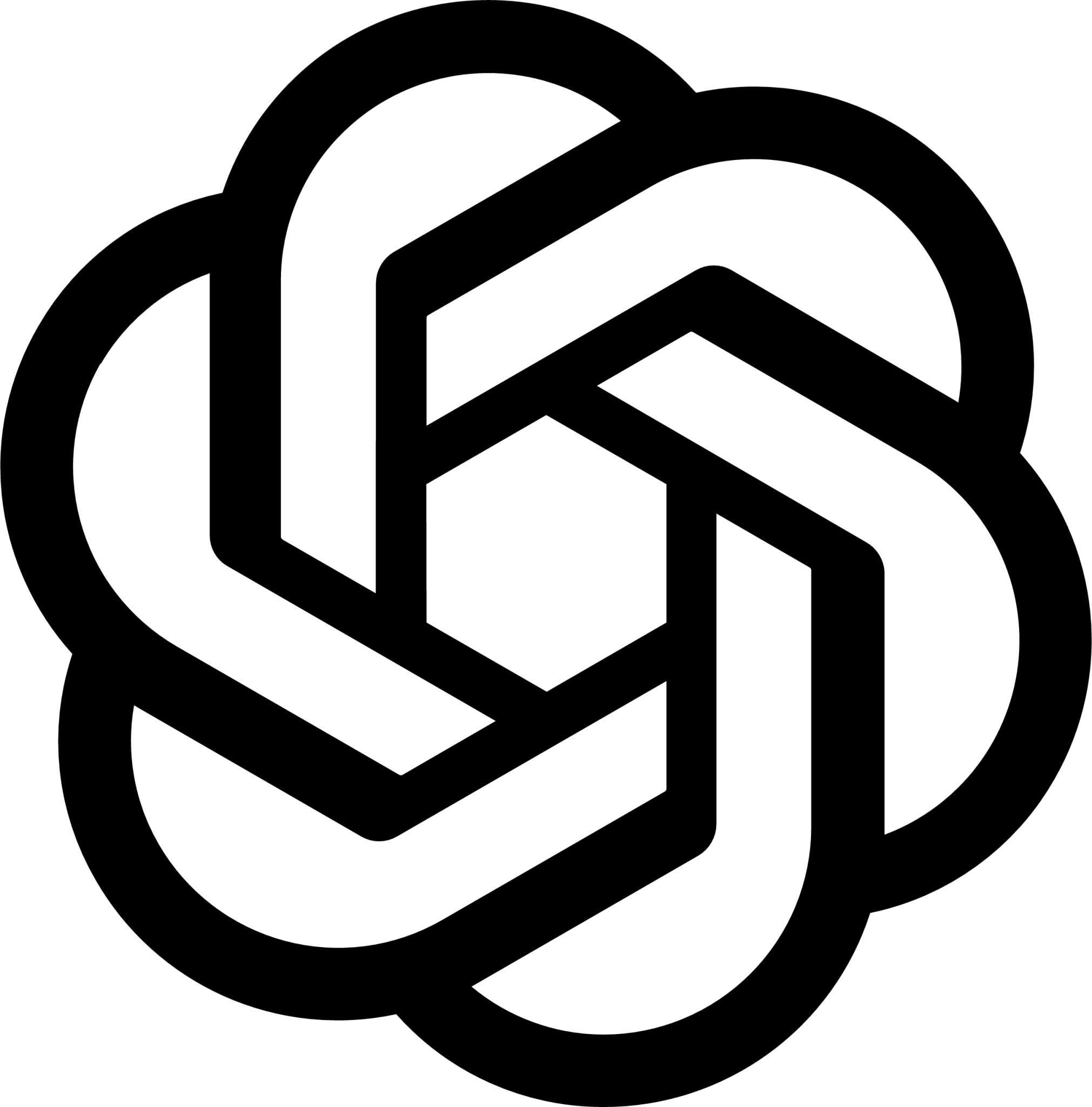}\,\hspace{0.18em}GPT-OSS & 87.5 & 0.683 & 0.107 & 2.170 & \textbf{0.222} & 2.310 & 0.135 & 0.688 \\
\includegraphics[height=0.32cm]{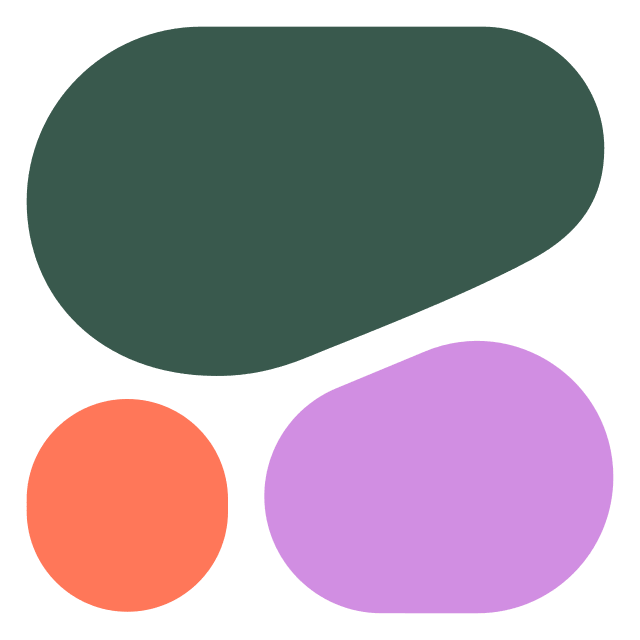}\,\hspace{0.18em}Aya-Expanse & 148.8 & 1.861 & 0.379 & 8.113 & 0.334 & 3.098 & 0.189 & 0.720 \\
\includegraphics[height=0.32cm]{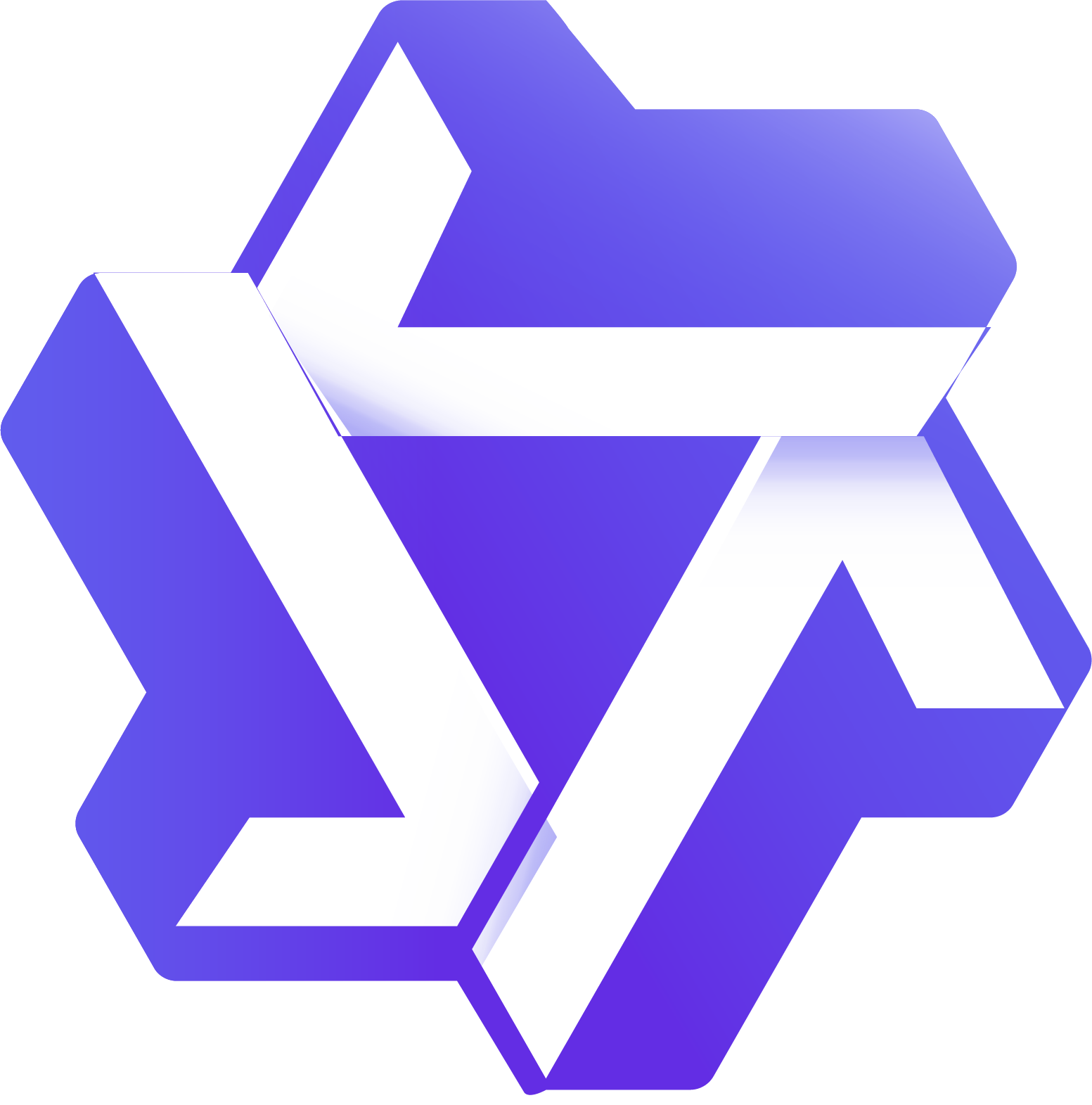}\,\hspace{0.18em}Qwen3 & 155.9 & 1.933 & 0.320 & 7.931 & 0.358 & 3.182 & 0.136 & 0.762 \\
\includegraphics[height=0.32cm]{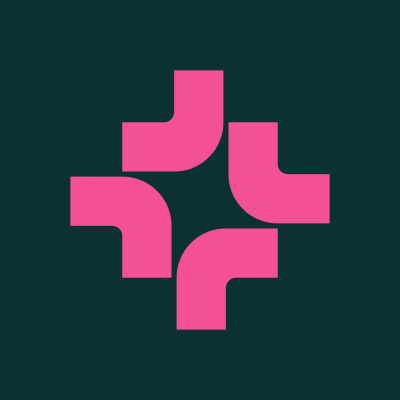}\,\hspace{0.18em}OLMo-3 & 180.7 & 2.460 & 0.350 & 10.637 & 0.414 & 3.734 & 0.134 & 0.805 \\
\includegraphics[height=0.32cm]{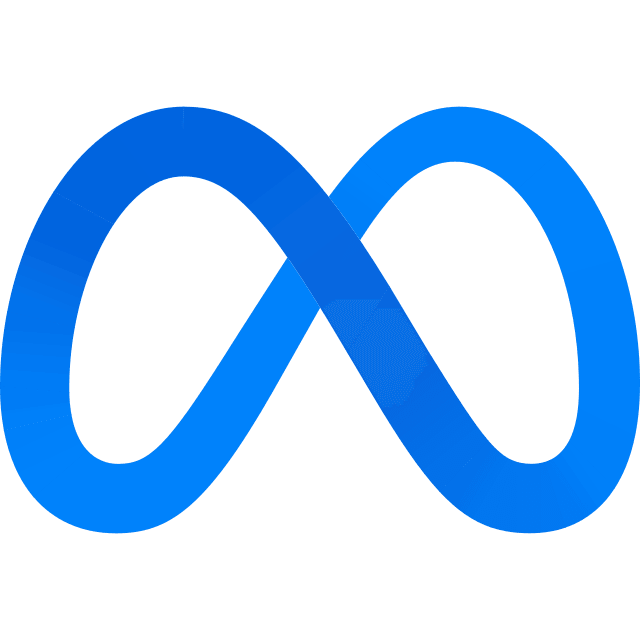}\,\hspace{0.18em}Llama-3.1 & 158.5 & 2.033 & 0.358 & 10.641 & 0.351 & 3.266 & 0.190 & 0.759 \\
\includegraphics[height=0.32cm]{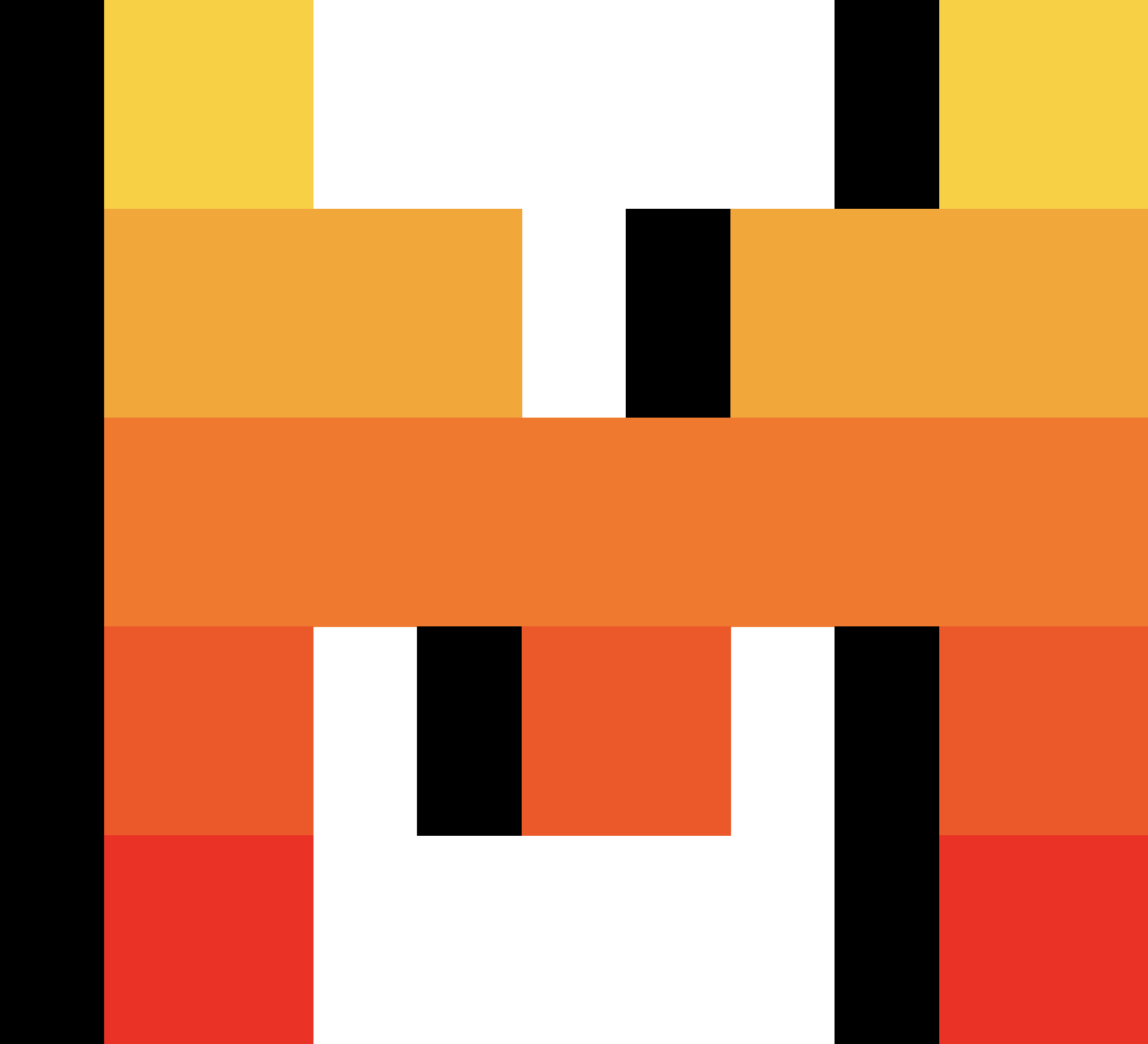}\,\hspace{0.18em}Ministral-3 & 111.3 & 1.071 & 0.221 & 11.433 & 0.282 & 2.766 & 0.186 & 0.735 \\
\midrule
\rowcolor{SectionGray}\multicolumn{9}{l}{\textit{\textbf{Our injected tokenizers}}} \\
\rowcolor{TableGray} \includegraphics[height=0.32cm]{figures/icons/gemini.png}\,\hspace{0.18em}Gemma-3 + Greedy (34,809) & 92.3 & 0.603 & 0.086 & 1.170 & 0.243 & 2.085 & 0.154 & 0.553 \\
\includegraphics[height=0.32cm]{figures/icons/gemini.png}\,\hspace{0.18em}Gemma-3 + \includegraphics[height=0.32cm]{figures/icons/LIFT.png} \textsc{LIFT}-5,000 & 87.4 & 0.645 & 0.107 & 1.374 & 0.230 & 2.256 & 0.167 & 0.651 \\
\hspace{2.9em} \ThickVLine \textbf{------}  + \includegraphics[height=0.32cm]{figures/icons/LIFT.png} \textsc{LIFT}-10,000 & 87.4 & 0.639 & 0.103 & 1.353 & 0.230 & 2.231 & 0.165 & 0.641 \\
\hspace{2.9em} \ThickVLine \textbf{------}  + \includegraphics[height=0.32cm]{figures/icons/LIFT.png} \textsc{LIFT}-20,000 & 88.9 & \textbf{0.626} & \textbf{0.094} & \textbf{1.289} & 0.234 & \textbf{2.176} & 0.160 & \textbf{0.611} \\
\cmidrule(lr){1-9}
\rowcolor{TableGray} \includegraphics[height=0.32cm]{figures/icons/cohere.png}\,\hspace{0.18em}Aya-Expanse + Greedy (37,647) & 138.6 & 1.351 & 0.269 & 5.941 & 0.339 & 2.725 & 0.091 & 0.591 \\
\includegraphics[height=0.32cm]{figures/icons/cohere.png}\,\hspace{0.18em}Aya-Expanse + \includegraphics[height=0.32cm]{figures/icons/LIFT.png} \textsc{LIFT}-5,000 & 147.0 & 1.804 & 0.372 & 7.966 & 0.332 & 3.051 & 0.184 & 0.709 \\
\hspace{2.9em} \ThickVLine \textbf{----------}  + \includegraphics[height=0.32cm]{figures/icons/LIFT.png} \textsc{LIFT}-10,000 & 144.6 & 1.742 & 0.364 & 7.789 & 0.329 & 3.002 & 0.179 & 0.699 \\
\hspace{2.9em} \ThickVLine \textbf{----------}  + \includegraphics[height=0.32cm]{figures/icons/LIFT.png} \textsc{LIFT}-20,000 & 140.2 & 1.604 & 0.342 & 7.271 & 0.324 & 2.897 & 0.166 & 0.670 \\
\cmidrule(lr){1-9}
\rowcolor{TableGray} \includegraphics[height=0.32cm]{figures/icons/qwen.png}\,\hspace{0.18em}Qwen3 + Greedy (38,846) & 142.6 & 1.165 & 0.231 & 4.025 & 0.350 & 2.747 & 0.072 & 0.603 \\
\includegraphics[height=0.32cm]{figures/icons/qwen.png}\,\hspace{0.18em}Qwen3 + \includegraphics[height=0.32cm]{figures/icons/LIFT.png} \textsc{LIFT}-5,000 & 154.1 & 1.839 & 0.314 & 7.669 & 0.356 & 3.131 & 0.132 & 0.751 \\
\hspace{2.8em} \ThickVLine \textbf{---}  + \includegraphics[height=0.32cm]{figures/icons/LIFT.png} \textsc{LIFT}-10,000 & 152.2 & 1.788 & 0.308 & 7.427 & 0.353 & 3.080 & 0.128 & 0.737 \\
\hspace{2.8em} \ThickVLine \textbf{---}  + \includegraphics[height=0.32cm]{figures/icons/LIFT.png} \textsc{LIFT}-20,000 & 147.8 & 1.603 & 0.292 & 6.693 & 0.347 & 2.974 & \textbf{0.120} & 0.708 \\
\bottomrule
\end{tabular}
}
\vspace{-2.25mm}
\end{table*}

\paragraph{Fairness-aware maximin injection.}
A utility-only objective would select candidates that remove the most total burden, but this can concentrate the budget on a small set of heavily fragmented languages and reinforce existing tokenizer inequities. \lift instead maximizes the minimum relative burden reduction across languages using a maximin objective~\citep{chen2023guidefairness}:
\begin{equation}
\begin{aligned}
\max_{\mathbf{x},\, t} \quad & t \\
\text{s.t.} \quad
& \sum_{u \in \mathcal{G}} x_u\, b_\ell(u) \ge t\, U_\ell,
&& \forall \ell \in \mathcal{L}^+, \\
& \sum_{u \in \mathcal{G}} x_u \le B, \\
& x_u \in \{0,1\},
&& \forall u \in \mathcal{G}, \\
& t \ge 0 .
\end{aligned}
\label{eq:maximin-lift}
\end{equation}
Here, $t$ is the minimum fraction of each language's initial burden guaranteed to be removed. Since $b_\ell(u)$ and $U_\ell$ are fixed for a given tokenizer, Eq.~\eqref{eq:maximin-lift} is a mixed-integer linear program. The resulting injected vocabulary is budget-feasible, globally shared, learner-grounded, tokenizer-native, training-free in selection, and explicitly fairness-aware.

\paragraph{Guarantee and implementation.}
The maximin formulation gives an immediate worst-language guarantee. Let $t^\star$ denote the optimum of Eq.~\eqref{eq:maximin-lift}. Any optimal solution $\mathbf{x}^\star$ satisfies
\begin{equation}
R_\ell(\mathbf{x}^\star) \ge t^\star
\qquad \forall \ell \in \mathcal{L}^+.
\label{eq:lift-guarantee}
\end{equation}
The proof follows directly from the fairness constraints in Eq.~\eqref{eq:maximin-lift} and is provided in Appendix~\ref{app:rq2-proof}. In practice, we compute STRR, construct each fragmented candidate set $\mathcal{C}_\ell$, form the global candidate set $\mathcal{G}$, solve Eq.~\eqref{eq:maximin-lift}, and inject the selected words up to budget $B$. Following the lexical-grounding result in Section~\ref{sec:lexical-grounding}, each injected token can be initialized as the sum of its existing subword embeddings. The full procedure is summarized in Appendix Algorithm~\ref{alg:lift}.

\paragraph{Generality of \lift.}
While we use foundational learner vocabulary for its human-centered and pedagogically grounded candidate inventory, LIFT operates on any set of language-specific candidate vocabularies. For languages beyond \textsc{LexCore}, corpus-derived high-frequency words offer a practical alternative, extending LIFT to additional languages without retraining tokenizers.

\subsection{Intrinsic Tokenization and Adoption Evaluation}
\label{sec:lift-intrinsic-results}

\begin{wraptable}{r}{0.51\textwidth}
\vspace{-3mm}
\centering
\small
\setlength{\tabcolsep}{1.0pt}
\renewcommand{\arraystretch}{0.72}
\resizebox{\linewidth}{!}{%
\begin{tabular}{>{\raggedright\arraybackslash}p{4.85cm}cccc}
\toprule
& \multicolumn{2}{c}{\includegraphics[height=0.32cm]{figures/icons/oldi.png}\,\hspace{0.18em}\textbf{FLORES+}} 
& \multicolumn{2}{c}{\includegraphics[height=0.32cm]{figures/icons/hf.pdf}\,\hspace{0.18em}\textbf{FineWeb2}} \\
\cmidrule(lr){2-3}\cmidrule(lr){4-5}
\textbf{Tokenizer} 
& \textbf{ITS (\%)}$\uparrow$ 
& \textbf{ITU (\%)}$\uparrow$ 
& \textbf{ITS (\%)}$\uparrow$ 
& \textbf{ITU (\%)}$\uparrow$ \\
\midrule
\rowcolor{SectionGray}\multicolumn{5}{l}{\textit{\textbf{Our injected tokenizers}}} \\
\rowcolor{TableGray} 
\includegraphics[height=0.32cm]{figures/icons/gemini.png}\,\hspace{0.18em}Gemma-3 + Greedy (34,809) 
& 13.7 & 74.8 & 12.6 & 92.9 \\

\includegraphics[height=0.32cm]{figures/icons/gemini.png}\,\hspace{0.18em}Gemma-3 + \includegraphics[height=0.32cm]{figures/icons/LIFT.png} \textsc{LIFT}-5,000 
& 1.3 & 61.3 & 1.2 & 91.4 \\

\hspace{2.9em}\ThickVLine\ \textbf{------} + \includegraphics[height=0.32cm]{figures/icons/LIFT.png} \textsc{LIFT}-10,000 
& 2.3 & 64.4 & 2.1 & 91.8 \\

\hspace{2.9em}\ThickVLine\ \textbf{------} + \includegraphics[height=0.32cm]{figures/icons/LIFT.png} \textsc{LIFT}-20,000 
& \textbf{6.0} & 70.0 & \textbf{5.5} & \textbf{92.4} \\
\cmidrule(lr){1-5}

\rowcolor{TableGray} 
\includegraphics[height=0.32cm]{figures/icons/cohere.png}\,\hspace{0.18em}Aya-Expanse + Greedy (37,647) 
& 21.3 & 76.3 & 22.9 & 93.4 \\

\includegraphics[height=0.32cm]{figures/icons/cohere.png}\,\hspace{0.18em}Aya-Expanse + \includegraphics[height=0.32cm]{figures/icons/LIFT.png} \textsc{LIFT}-5,000 
& 0.7 & 62.6 & 0.8 & 90.9 \\

\hspace{2.9em}\ThickVLine\ \textbf{----------} + \includegraphics[height=0.32cm]{figures/icons/LIFT.png} \textsc{LIFT}-10,000 
& 1.5 & 65.6 & 1.5 & 91.5 \\

\hspace{2.9em}\ThickVLine\ \textbf{----------} + \includegraphics[height=0.32cm]{figures/icons/LIFT.png} \textsc{LIFT}-20,000 
& 3.9 & \textbf{70.3} & 4.0 & 92.2 \\
\cmidrule(lr){1-5}

\rowcolor{TableGray} 
\includegraphics[height=0.32cm]{figures/icons/qwen.png}\,\hspace{0.18em}Qwen3 + Greedy (38,846) 
& 22.8 & 76.9 & 24.2 & 93.6 \\

\includegraphics[height=0.32cm]{figures/icons/qwen.png}\,\hspace{0.18em}Qwen3 + \includegraphics[height=0.32cm]{figures/icons/LIFT.png} \textsc{LIFT}-5,000 
& 0.9 & 64.7 & 0.9 & 91.2 \\

\hspace{2.8em}\ThickVLine\ \textbf{---} + \includegraphics[height=0.32cm]{figures/icons/LIFT.png} \textsc{LIFT}-10,000 
& 1.8 & 66.5 & 1.9 & 91.8 \\

\hspace{2.8em}\ThickVLine\ \textbf{---} + \includegraphics[height=0.32cm]{figures/icons/LIFT.png} \textsc{LIFT}-20,000 
& 4.0 & 70.2 & 4.0 & \textbf{92.4} \\
\bottomrule
\end{tabular}%
}
\vspace{-1.25mm}
\caption{\small \textbf{Injected-vocabulary adoption on FLORES+ and FineWeb2.} Higher is better for all metrics. \lift maintains high ITU under smaller budgets, Greedy is shown as an unconstrained large-vocabulary reference and excluded from best-value highlighting.}
\label{tab:vocab_injection_adoption}
\vspace{-2mm}
\end{wraptable}

\paragraph{Evaluation setup.}
We evaluate intrinsic tokenization efficiency in two complementary settings. On parallel crosslingual FLORES+~\citep{nllb-24}, we report corpus token count (CTC), mean non-English token premium relative to English (TP), tokenizer fairness Gini (TFG), and maximum token premium (MTP). Following~\citet{arnett2025explaining}, we treat CTC on parallel text as the primary crosslingual compression metric and reserve byte-normalized measures for the non-parallel, natural-distribution FineWeb2 setting~\citep{penedo2025fineweb}. On FineWeb2, we report pooled tokens per byte (TPB), subword fertility (SF), tokenizer fairness Gini over per-language TPB, and proportion of continued words (PCW). As adoption evidence, we report injected token share (ITS) and injected type utilization (ITU), which measure whether injected tokens are actually used. Greedy variants add all fragmented candidates in this evaluation and are treated as an unconstrained large-vocabulary reference, while \lift-$k$ denotes our maximin MILP-based injection with budget $k$. Full definitions and implementation details are provided in Appendix~\ref{app:intrinsic_tokenization_metrics}.

\paragraph{\lift improves fragmentation under controlled budgets.}
Table~\ref{tab:vocab_injection_main} shows that LIFT improves intrinsic tokenization behavior without requiring the much larger Greedy expansions. For Gemma-3, \textsc{LIFT}-5K nearly preserves the base FLORES+ CTC (87.4K vs. 87.1K), while larger budgets improve fairness and fragmentation metrics such as TP, TFG, MTP, SF, and PCW. Aya-Expanse and Qwen3 show the same broad pattern: larger \lift budgets steadily reduce FineWeb2 fragmentation metrics, although FLORES+ compression and fairness gains do not always improve monotonically. This indicates that vocabulary injection is not simply a matter of adding more tokens; budget size, candidate selection, and evaluation distribution jointly shape compression and fairness.

\vspace{-2.25mm}
\paragraph{\lift tokens are selective but actively used.}
Table~\ref{tab:vocab_injection_adoption} shows that injected tokens are used in both FLORES+ and FineWeb2. Greedy achieves higher ITS because it injects tens of thousands more tokens, but \lift maintains strong ITU under smaller budgets: \textsc{LIFT}-20K reaches roughly 70\% ITU on FLORES+ and above 92\% ITU on FineWeb2 across Gemma-3, Aya-Expanse, and Qwen3. This suggests that LIFT does not add dormant vocabulary entries. Instead, it injects fewer learner-grounded tokens, a fraction of which are activated in evaluation corpora, providing a controlled alternative to unconstrained expansion (by resource results in Appendix Tables~\ref{tab:vocab_injection_resource_flores_four_metrics} and~\ref{tab:vocab_injection_resource_fineweb_four_metrics}).

\begin{wraptable}{r}{0.51\textwidth}
\vspace{-4mm}
\centering
\small
\setlength{\tabcolsep}{1.2pt}
\renewcommand{\arraystretch}{1.0}
\resizebox{\linewidth}{!}{%
\begin{tabular}{>{\raggedright\arraybackslash}p{3.3cm}ccccc}
\toprule
\textbf{Tokenizer}
& \textbf{CTC (K)}$\downarrow$
& \textbf{TP}$\downarrow$
& \textbf{CTC Gini}$\downarrow$
& \textbf{MTP}$\downarrow$
& \textbf{LexCore (\%)}$\uparrow$ \\
\midrule

\rowcolor{SectionGray}
\multicolumn{6}{l}{\textit{\textbf{Corpus-driven tokenizers}}} \\

\rowcolor{TableGray}
Standard BPE (30K)
& 60.57 & 1.058 & 0.1960 & 2.678 & 7.32 \\

Continued BPE~\citeyearpar{purason-etal-2026-teaching}
& 61.17 & 1.055 & 0.1934 & 2.648 & 7.08 \\

\rowcolor{TableGray}
AdaptBPE~\citeyearpar{pilana-liyanage-yvon-2026-adaptbpe}
& 60.92 & 1.058 & 0.1951 & 2.657 & 7.00 \\

ParityBPE~\citeyearpar{foroutan-etal-2026-parity}
& 74.85 & 1.037 & 0.1838 & \textbf{2.321} & 6.44 \\

\midrule
\rowcolor{SectionGray}
\multicolumn{6}{l}{\textit{\textbf{Learner-grounded vocabulary allocation}}} \\

\rowcolor{TableGray}
25K BPE + 5K \textsc{LexCore}
& \textbf{59.79}
& \textbf{0.941}
& \textbf{0.1731}
& 2.365
& \textbf{55.61} \\

\bottomrule
\end{tabular}%
}
\vspace{-1.25mm}
\caption{\small \textbf{Comparison with existing tokenization methods.}
All methods use a vocabulary of 30K and the same
54-language corpus.
Evaluation uses held-out FLORES+ sentences across
12 target languages and English.
Lower is better except for learner-word coverage
(\textsc{LexCore}).
Bold indicates the best result in each column.}
\label{tab:tokenizer-baselines}
\vspace{-2mm}
\end{wraptable}

\paragraph{Comparison with existing tokenization methods.}
We further compare learner-grounded vocabulary allocation with
Standard BPE~\citep{sennrich-etal-2016-neural}, Continued BPE~\citep{purason-etal-2026-teaching},
AdaptBPE~\citep{pilana-liyanage-yvon-2026-adaptbpe}, and
ParityBPE~\citep{foroutan-etal-2026-parity}.
All tokenizers use the same final vocabulary size of 30K
and the same 54-language training corpus (50\% English).
We evaluate them on held-out FLORES+ sentences covering
12 target languages and English.
Table~\ref{tab:tokenizer-baselines} shows that
25K BPE + 5K \textsc{LexCore} achieves the lowest corpus token
count, average token premium, and cross-lingual Gini,
while substantially improving learner-word coverage.
ParityBPE achieves the lowest maximum token premium.
These findings demonstrate the value of explicitly allocating
vocabulary capacity to foundational learner words under a
fixed vocabulary budget.

\vspace{1.50mm}
\begin{keybox}
\small \textbf{Main finding and implication.} \lift improves fragmentation and several fairness-sensitive tokenization metrics under smaller budgets, while maintaining high injected-type utilization. This supports learner-grounded, budgeted injection as a practical route to improving multilingual tokenization.
\end{keybox}

\section{Downstream Impact of Learner-Grounded Injection}
\label{sec:downstream-impact}

Our goal is to evaluate whether the independently established tokenizer- and embedding-level findings yield measurable downstream improvements in multilingual behavior, completing our staged evaluation strategy. We use Gemma-3 4B as the controlled testbed because Section~\ref{sec:tokenizer-fragmentation} identifies Gemma as the strongest tokenizer family in STRR and TE, while still leaving substantial fragmentation to address. We conduct four continued-pretraining runs: CPT with the original tokenizer, CPT + LIFT-3K, CPT + LIFT-5K, and an extended \lift-5K run with an additional 1B tokens. For the \textsc{LIFT} variants, newly injected tokens are initialized as the \emph{sum} of their subword embeddings, following Section~\ref{sec:lexical-grounding}, where additive composition motivates this initialization rather than random initialization.

To ensure task coverage, we use Global-MMLU-Lite~\citep{singh-etal-2025-global} for multilingual QA and FLORES+~\citep{nllb-24} for machine translation; their intersection yields 13 languages including English. We report QA accuracy, bidirectional chrF~\citep{popovic-2015-chrf}, Information Parity (IP)~\citep{tsvetkov-kipnis-2024-information}, and decoding efficiency. The original three continued-pretraining runs use a fixed 2B-token budget, while the extended \lift-5K variant receives an additional 1B tokens (3B total). All runs use an 80:20 target-language-to-English replay mix, where English replay helps mitigate catastrophic forgetting~\citep{elhady-etal-2025-emergent}. The three variants share the same sampled-text manifest, language mix, optimization recipe, and evaluation pipeline, isolating the contribution of vocabulary injection. Full training and evaluation details are provided in Appendix~\ref{sec:downstream-setup}.

\begin{figure*}[t]
\centering

\begin{minipage}[t]{0.39\textwidth}
    \vspace{0pt}
    \centering
    \captionsetup{font=small}
    \vspace{-1.15mm}
    \includegraphics[width=\linewidth,height=7cm,keepaspectratio]{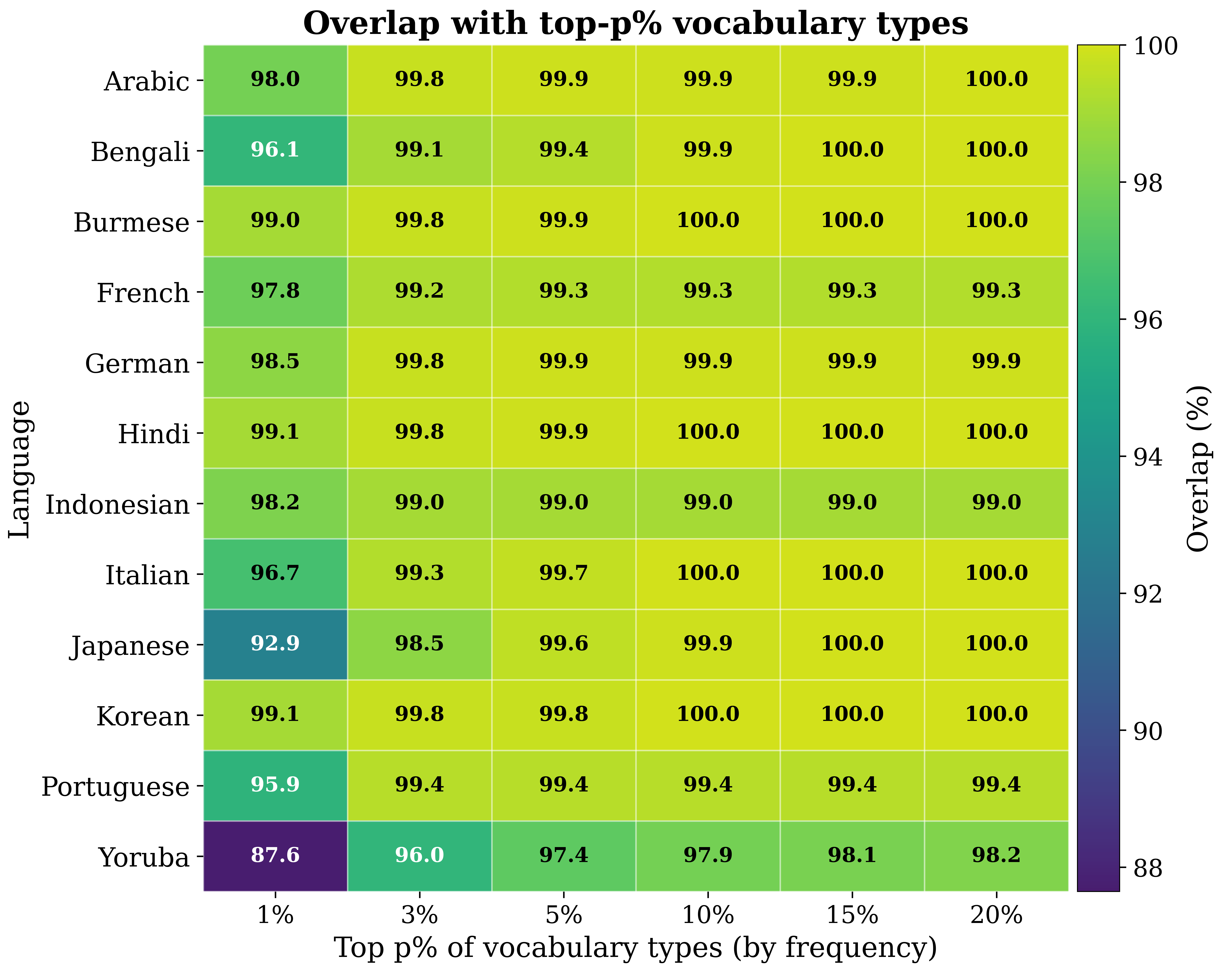}
    \captionof{figure}{
    \small \textbf{Lexical overlap between \textsc{LexCore} and pretraining corpus.} For each of the 12 training-evaluation languages, the heatmap reports the fraction of lexicon entries covered by the top-$p$\% most frequent vocabulary types in the 
    pretraining corpus, with $p \in \{1,3,5,10,15,20\}$.
    Most languages show high overlap even for small $p$, with near-saturation by the top 10--20\% of vocabulary types. A complementary token-mass view is provided in Appendix Figure~\ref{fig:tokenmass-appendix}.
    }
    \label{fig:overlap-heatmap-summary-main}
\end{minipage}
\hfill
\begin{minipage}[t]{0.59\textwidth}
    \vspace{0pt}
    \centering
    \captionsetup{font=small}

    \small
    \setlength{\tabcolsep}{1.5pt}
    \renewcommand{\arraystretch}{1.0}
    \providecommand{\DownstreamModelColWidth}{3.45cm}
    \newcommand{\cptcont}{\hspace{2.15em}+ }

\captionof{table}{\small \textbf{Downstream comparison of Gemma-3 4B variants and baseline LLMs.}
Higher is better for all metrics. CPT denotes continued pretraining; QA and IP are reported as percentages. All CPT variants share a fixed 2B-token budget with identical sampled-text training data except \textsc{LIFT}-5K (+1B). \textsc{LIFT}-3K achieves the strongest observed quality--parity--efficiency tradeoff under this budget, while \textsc{LIFT}-5K (+1B) achieves the highest quality and parity scores across languages after 3B tokens of CPT. Boldface indicates the best Gemma-3 4B CPT variant in each column.
\vspace{-2.0mm}
}

    \label{tab:downstream-main}

    \resizebox{\linewidth}{!}{%
    \begin{tabular}{>{\raggedright\arraybackslash}p{\DownstreamModelColWidth}cccccccc}
    \toprule
    & \multicolumn{5}{c}{\textbf{Quality}} & \multicolumn{3}{c}{\textbf{Efficiency}} \\
    \cmidrule(lr){2-6}\cmidrule(lr){7-9}
    \textbf{Model} & \shortstack{\textbf{IP (\%)}$\uparrow$} & \shortstack{\textbf{QA (\%)}$\uparrow$} & \shortstack{\textbf{chrF}$\uparrow$\\\textbf{E$\rightarrow$X}} & \shortstack{\textbf{chrF}$\uparrow$\\\textbf{X$\rightarrow$E}} & \shortstack{\textbf{Avg.}$\uparrow$\\\textbf{chrF}} & \shortstack{\textbf{tok/s}$\uparrow$\\\textbf{E$\rightarrow$X}} & \shortstack{\textbf{tok/s}$\uparrow$\\\textbf{X$\rightarrow$E}} & \shortstack{\textbf{Avg.}$\uparrow$\\\textbf{words/s}} \\
    \midrule
    \rowcolor{SectionGray}\multicolumn{9}{l}{\textit{\textbf{Measured baselines}}} \\
    \includegraphics[height=0.32cm]{figures/icons/cohere.png}\,\hspace{0.18em}Aya 8B & 66.5 & 47.6 & 46.3 & 56.6 & 51.5 & 9.4 & 7.5 & 5.1 \\
    \includegraphics[height=0.32cm]{figures/icons/gemini.png}\,\hspace{0.18em}Gemma-3 4B & 72.1 & 46.1 & 31.7 & 40.9 & 36.3 & 12.6 & 12.0 & 7.7 \\
    \includegraphics[height=0.32cm]{figures/icons/meta-llama.png}\,\hspace{0.18em}Llama 3.1 8B & 65.7 & 46.6 & 18.5 & 51.7 & 35.1 & 12.7 & 12.4 & 2.8 \\
    \includegraphics[height=0.32cm]{figures/icons/mistral.png}\,\hspace{0.18em}Ministral 3B & 67.4 & 55.9 & 5.8 & 41.6 & 23.7 & 6.5 & 11.3 & 4.9 \\
    \includegraphics[height=0.32cm]{figures/icons/mistral.png}\,\hspace{0.18em}Ministral 8B & 69.9 & 61.7 & 26.1 & 33.4 & 29.8 & 8.6 & 9.3 & 6.4 \\
    \includegraphics[height=0.32cm]{figures/icons/qwen.png}\,\hspace{0.18em}Qwen3 4B & 68.7 & 23.8 & 11.2 & 26.1 & 18.7 & 14.1 & 12.7 & 9.1 \\
    \includegraphics[height=0.32cm]{figures/icons/qwen.png}\,\hspace{0.18em}Qwen3 8B & 69.8 & 25.0 & 11.5 & 26.6 & 19.1 & 11.2 & 10.4 & 7.0 \\
    \cmidrule(lr){1-9}
    \rowcolor{SectionGray}\multicolumn{9}{l}{\textit{\textbf{Gemma-3 4B CPT variants}}} \\
    \rowcolor{TableGray}\includegraphics[height=0.32cm]{figures/icons/gemini.png}\,\hspace{0.18em}Gemma-3 4B + CPT & 74.6 & 48.1 & 35.2 & 43.4 & 39.3 & \textbf{12.5} & \textbf{11.9} & 7.80 \\
    \rowcolor{TableGray}\cptcont\includegraphics[height=0.32cm]{figures/icons/LIFT.png}\,\textsc{LIFT}-3K & 75.9 & 48.9 & 36.0 & 44.1 & 40.1 & 12.2 & 11.6 & \textbf{7.95} \\
    \rowcolor{TableGray}\cptcont\includegraphics[height=0.32cm]{figures/icons/LIFT.png}\,\textsc{LIFT}-5K & 75.4 & 48.6 & 35.7 & 43.6 & 39.7 & 11.9 & 11.3 & 7.75 \\
    \rowcolor{TableGray}\cptcont\includegraphics[height=0.32cm]{figures/icons/LIFT.png}\,\textsc{LIFT}-5K (+1B) & \textbf{76.3} & \textbf{49.2} & \textbf{36.4} & \textbf{44.6} & \textbf{40.5} & 11.7 & 11.2 & 7.73 \\
    \bottomrule
    \end{tabular}%
    }
\end{minipage}
\vspace{-4.25mm}
\end{figure*}

\vspace{-2.5mm}
\paragraph{Pretraining-data overlap.}
Before downstream evaluation, we verify that learner vocabulary is not simply absent from the adaptation corpora. Figure~\ref{fig:overlap-heatmap-summary-main} shows lexical overlap between \textsc{LexCore} and high-frequency vocabulary types in the corresponding pretraining corpora. Most languages show high overlap even within the top few percent of vocabulary types, with near-saturation by the top 10--20\%. Thus, the downstream challenge is not primarily lexical absence: high-coverage words can still be inefficiently segmented or weakly grounded, motivating tokenizer-aware adaptation.

\paragraph{Results and analysis.}
Table~\ref{tab:downstream-main} shows that CPT improves the original Gemma-3 4B in quality and parity while preserving decoding efficiency. Adding \lift yields further improvements. Under the fixed 2B-token budget, LIFT-3K achieves the strongest observed quality--parity--efficiency tradeoff, improving Information Parity, multilingual QA, and bidirectional translation over CPT alone. LIFT-5K also improves over CPT across all quality metrics, albeit by smaller margins. This suggests a vocabulary-budget--adaptation-data tradeoff: larger vocabulary expansions introduce more representations that must be sufficiently updated during continued pretraining~\citep{mundra-etal-2024-empirical,yamaguchi2026effectively}. Under the same adaptation budget, newly injected tokens in larger expansions may receive insufficient learning signal to realize their full potential. To examine this relationship, we extend LIFT-5K by an additional 1B tokens (3B total). The extended variant achieves the highest observed quality and parity among the CPT variants, surpassing LIFT-3K on all quality metrics. These results demonstrate the benefits of additional adaptation for larger vocabulary expansions, while LIFT-3K provides the strongest observed tradeoff under the original fixed 2B-token budget.

\vspace{1.20mm}
\begin{keybox}
\small \textbf{Main finding and implication.}
Learner-grounded vocabulary injection improves multilingual quality and parity under controlled adaptation budgets, with larger vocabulary expansions benefiting from additional pretraining. Further CPT experiments across model scales, selection strategies, candidate vocabularies, and initialization methods would help disentangle their individual contributions. We expect the benefits of \textsc{LexCore} and LIFT to become more pronounced with broader language coverage and larger adaptation corpora. Our findings provide a broad empirical foundation and a practical framework for improving multilingual tokenization and downstream performance without retraining tokenizers or models from scratch.
\end{keybox}

\section{Conclusion}
\label{sec:conclusion}

This paper examined multilingual LLMs through the human-centered lens of foundational learner vocabulary, from diagnosis to intervention. Learner vocabulary reveals systematic fragmentation across multilingual tokenizers, links it to weaker lexical grounding, and guides intervention through \textsc{LIFT}. Under controlled vocabulary budgets, \textsc{LIFT} improves compression, fairness, lexical coverage, and token adoption. In our Gemma-3 4B study, \textsc{LIFT}-3K achieves the strongest observed quality--parity--efficiency tradeoff under the fixed 2B-token budget, while extending \textsc{LIFT}-5K to 3B tokens yields the highest downstream quality and parity scores. These findings establish learner-grounded vocabulary injection as a practical approach to budget-controlled multilingual adaptation.




\subsection*{AI use statement}
\label{sec:AI-usage}

We used generative AI tools in limited assistive roles. Specifically, they
were used for \textbf{(1) text editing}, including improvements to grammar,
spelling, phrasing, and word choice; \textbf{(2) code assistance}, including
code fragments for data preprocessing and filtering, routine implementation
tasks, and debugging; and \textbf{(3) visual assistance}, limited to generating decorative icons used in Figure~\ref{fig:teaser-figure}.

All AI-assisted text, code, and visual materials were reviewed, adapted, and
approved by the authors, and any generated or modified code was manually
verified and tested before use. The authors developed the research questions
and methodology, designed the experiments, conducted the analyses, interpreted
the results, and determined the final presentation and conclusions. The
authors take full responsibility for the final content of this work.


\subsection*{Ethics Statement}
\label{sec:ethics-statement}

\paragraph{Data and research scope.}
This work studies multilingual tokenization, lexical representation, and vocabulary adaptation using publicly available research resources, including open models and tokenizers, publicly accessible lexical resources used to construct \textsc{LexCore}, pretraining corpora, and public evaluation benchmarks. The study does not involve human subjects, private communications, account-level metadata, or sensitive personal data. Lexical material collected from the web is limited to publicly accessible content required for research and excludes personal identifiers and login-protected data.

\paragraph{Linguistic scope and interpretation.}
\textsc{LexCore} uses foundational learner vocabulary as a controlled cross-lingual probe rather than a universal theory of lexical units. Word boundaries, morphology, dialectal variation, and community-specific usage differ across languages~\citep{Haspelmath2011WordSegmentation}, and single-token retention should therefore be interpreted as a diagnostic of tokenizer behavior rather than a ranking of languages or writing systems. English-anchored bilingual lexicons provide a common comparison framework but do not capture all multilingual lexical relations.

\paragraph{Intended use and release.}
\textsc{LexCore} is intended for tokenizer analysis, multilingual model diagnosis, vocabulary design, and controlled adaptation, not for high-stakes decisions concerning speakers, learners, educational placement, or language policy.

\subsection*{Reproducibility Statement}
\label{sec:reproducibility}

The paper and Appendix document \textsc{LexCore} construction and validation, tokenizer and model coverage, lexical-grounding experiments, the \textsc{LIFT} formulation and vocabulary-injection procedure, intrinsic and downstream evaluation, training configuration, prompts, metrics, statistical tests, and language-specific preprocessing. The three Gemma-3 4B continued-pretraining runs use the same sampled-text manifest, 2B-token budget, language mix, optimization recipe, and evaluation pipeline, enabling a controlled comparison of CPT, \textsc{LIFT}-3K, and \textsc{LIFT}-5K. The experimental code, \textsc{LexCore} resource, and supporting artifacts are available on our project website.\footnote{\webIcon{} \github{} \textbf{Project website:} \href{https://tafseer-nayeem.github.io/LexCore}{\texttt{\path{https://tafseer-nayeem.github.io/LexCore}}}}


\bibliography{iclr2027_conference}
\bibliographystyle{iclr2027_conference}


\clearpage
\appendix
\onecolumn
\begin{center}
    \Large\bfseries Supplementary Material: Appendices \\[22pt]
\end{center}

\vspace{6pt}


\begin{center}
\begin{minipage}{0.90\linewidth}


\noindent{\large\bfseries Appendix Contents}

\vspace{7pt}

\noindent
\hyperref[app:lexcore-validation]{\textbf{A\quad Validation of \textsc{LexCore}}}

\vspace{5pt}

\noindent
\hyperref[sec:te]{\textbf{B\quad Tokenizer Efficiency}}

\vspace{5pt}

\noindent
\hyperref[app:intrinsic_tokenization_metrics]{\textbf{C\quad Intrinsic Tokenization Metrics}}

\vspace{5pt}

\noindent
\hyperref[app:frequency-controlled-retrieval]{\textbf{D\quad Frequency-Controlled Analysis of Lexical Retrieval}}

\vspace{5pt}

\noindent
\hyperref[app:rq2-proof]{\textbf{E\quad Proof of the \textsc{LIFT} Guarantee}}

\vspace{5pt}

\noindent
\hyperref[sec:downstream-setup]{\textbf{F\quad Downstream Experimental Setup}}

\vspace{2pt}

\hspace*{1.8em}\hyperref[app:compute-reproducibility]{F.1\quad Compute and Experimental Controls}\\
\hspace*{1.8em}\hyperref[app:benchmark-details]{F.3\quad Benchmark Details}\\
\hspace*{1.8em}\hyperref[app:downstream-prompting-decoding]{F.4\quad Prompting and Decoding Details}

\vspace{5pt}

\noindent
\hyperref[app:language-specific-tokenization]{\textbf{G\quad Language-Specific Word Segmentation}}

\vspace{5pt}

\noindent
\hyperref[sec:catalog-composition]{\textbf{H\quad Composition of the 53-Language Evaluation Set}}

\vspace{5pt}

\noindent
\hyperref[sec:related-work]{\textbf{I\quad Supplementary Literature Review}}

\vspace{5pt}

\noindent
\hyperref[sec:tokenizer-design-implications]{\textbf{J\quad Implications for Multilingual Tokenizer Design}}

\vspace{5pt}

\noindent
\hyperref[sec:limitations]{\textbf{K\quad Limitations}}

\end{minipage}
\end{center}

\vspace{10pt}


\section{Validation of \textsc{LexCore}}
\label{app:lexcore-validation}

\textsc{LexCore} operationalizes our learner-vocabulary perspective through a multilingual lexical inventory designed to capture words that are foundational for early language learning. We evaluate this resource from three complementary perspectives: \textbf{(1)} source and expert provenance,
\textbf{(2)} agreement with independent learner-oriented vocabulary resources, and \textbf{(3)} agreement with corpus usage.

\paragraph{Motivation and lexical grounding.} Our use of foundational learner vocabulary follows the paper's central language-learning perspective. In second-language acquisition, learners often
relate early words in a new language (\textit{L2}) to lexical concepts already available through a stronger first language (\textit{L1}). For example, an English speaker learning Japanese may first connect mizu to “water” or inu to “dog”. We use this only as an analogy, not as a claim that LLMs learn like humans. In multilingual language models, prior work has similarly identified English-aligned internal representations and English-pivot behavior in multilingual processing~\citep{zhao2024how,wendler-etal-2024-llamas}. In our setting, English therefore serves as a shared lexical reference point, while each target language provides the corresponding learner-oriented lexical inventory.

This choice gives \textsc{LexCore} three useful properties. First, it is
\textbf{human-centered and pedagogically motivated}, because the vocabulary is defined by learner relevance rather than by model-specific corpus statistics. Second, it is \textbf{cross-lingually aligned}, providing English--target lexical pairs across 105 languages. Third, it is \textbf{empirically grounded}, as shown by its agreement with independent learner-vocabulary resources and its strong representation in multilingual corpus data. We therefore use learner vocabulary as a compact, interpretable, and cross-lingually comparable lexical core that complements corpus-level frequency and compression measures.

\paragraph{Source and expert provenance.}
The primary source of \textsc{LexCore} is \texttt{1000MostCommonWords}, a language-learning resource that provides approximately 1,000 foundational words per language together with English translations. The platform reports contributions from more than 100 language experts worldwide and broad use by language learners.\footnote{\url{https://1000mostcommonwords.com}; see also the platform description on the \href{https://1000mostcommonwords.com/about/}{About page}. The platform states that it was founded in 2014, receives hundreds of thousands of learner visits each year, and developed word lists with contributions from language experts around the world, including over 100 language experts.} This provides a pedagogically motivated starting point for constructing a multilingual lexical probe that is independent of any particular tokenizer or pretraining corpus.

\begin{table}[htbp]
    \centering
    \small
    \caption{
    Agreement between the English counterpart inventories in
    \textsc{LexCore} and two independent learner-oriented vocabulary resources across all 105 languages. Coverage is computed separately for each language-specific English inventory and summarized across languages.
    }
    \vspace{4pt}
    \label{tab:lexcore-validation}
    \resizebox{\linewidth}{!}{%
    \begin{tabular}{l l c c}
        \toprule
        \textbf{Independent resource}
        & \textbf{Role}
        & \textbf{Mean coverage}
        & \textbf{Minimum coverage} \\
        \midrule
        CEFR-J
        & Proficiency-oriented learner vocabulary
        & 94.52\%
        & 87.17\% \\
        NGSL
        & Core learner/ESL vocabulary
        & 87.10\%
        & 78.00\% \\
        \midrule
        \textbf{Macro average}
        & \textbf{Combined validation}
        & \textbf{90.81\%}
        & \textbf{82.59\%} \\
        \bottomrule
    \end{tabular}
    }
\end{table}

\paragraph{Agreement with independent learner-vocabulary resources.}
Every target-language entry in \textsc{LexCore} is aligned with an English
counterpart. This makes it possible to evaluate the learner-vocabulary content of the full 105-language inventory.

For each language, we compare its aligned English inventory against two independent learner-oriented English vocabulary resources: the New General
Service List (NGSL)~\citep{browne2013ngsl} and CEFR-J~\citep{tono2013cefrj,openlanguageprofiles_cefrj}. NGSL represents a core vocabulary for English-language learners, while CEFR-J provides a proficiency-oriented learner-vocabulary reference. Table~\ref{tab:lexcore-validation} summarizes the coverage across all 105 languages.

Across the 105 languages, the combined validation score has a mean of
\textbf{90.81\%}, a median of \textbf{90.89\%}, and a minimum of
\textbf{82.59\%}. The consistently high agreement with independently
constructed learner-vocabulary resources indicates that the English counterpart inventories in \textsc{LexCore} capture vocabulary strongly associated with foundational language learning.

This analysis evaluates the learner-oriented character of the aligned English inventories. It does not independently assess the correctness of every target-language translation, which remains a separate dimension of lexicon quality.

\paragraph{Agreement with corpus usage.}
The learner-oriented validation is complemented by corpus-based evidence from the continued-pretraining data. As shown in Figures~\ref{fig:overlap-heatmap-summary-main} and~\ref{fig:tokenmass-appendix}, \textsc{LexCore} words overlap strongly with high-frequency vocabulary types
in the corresponding multilingual corpora and account for substantial running token mass. This provides an independent usage-based signal that the vocabulary captured by \textsc{LexCore} is not only pedagogically motivated, but also frequently encountered in naturally occurring text.

In summary, source provenance, independent learner-resource agreement, and corpus usage provide complementary evidence that \textsc{LexCore} captures a meaningful foundational lexical core for multilingual tokenizer analysis.


\section{Tokenizer Efficiency}
\label{sec:te}
Raw STRR (\sref{sec:tokenizer-fragmentation}) must be interpreted in light of vocabulary scale: a tokenizer with a much larger vocabulary has more representational capacity, but that capacity may not be distributed equitably across languages. To summarize tokenizer behavior across a language set $\mathcal{L}$ while accounting for vocabulary size, we define the mean STRR and \emph{Tokenizer Efficiency} (TE) as
\begin{equation}
\bar{s}(T) = \frac{1}{|\mathcal{L}|}
\sum_{\ell \in \mathcal{L}} \mathrm{STRR}(T; W_\ell),
\qquad
\mathrm{TE}(T)
= \frac{\bar{s}(T)}{\log_{10}\!\bigl(V(T)\bigr)} ,
\end{equation}
where $V(T)$ denotes the tokenizer vocabulary size. TE contextualizes type-level lexical retention by vocabulary scale. Rather than penalizing large vocabularies, it asks how efficiently a tokenizer uses its available capacity to preserve whole-word units across languages. A tokenizer with high STRR and high TE is therefore both more lexically complete and more efficient in its vocabulary allocation.

\section{Intrinsic Tokenization Metrics}
\label{app:intrinsic_tokenization_metrics}

We evaluate intrinsic tokenization efficiency in two complementary settings: a parallel cross-lingual setting based on FLORES+~\citep{nllb-24}\footnote{\url{https://huggingface.co/datasets/openlanguagedata/flores_plus}} and a natural-distribution setting based on FineWeb2~\citep{penedo2025fineweb}. Let $T(\cdot)$ denote a tokenizer, let $|T(x)|$ be the number of tokens produced for text $x$, and let $b(x)$ denote the number of UTF-8 bytes in $x$.

\paragraph{\textbf{FLORES+: Parallel Crosslingual Compression.}}
For each language $\ell \in L$, let
\[
\mathcal{D}_\ell = \{x_1^\ell, \dots, x_N^\ell\}
\]
denote the aligned FLORES+ corpus for language $\ell$~\citep{nllb-24}. Because FLORES+ is parallel, token counts are directly comparable across languages. Following~\citet{arnett2025explaining}, CTC on parallel text is treated as the primary crosslingual compression metric, while byte-normalized quantities are retained only for the non-parallel FineWeb2 setting.

\paragraph{\textbf{Corpus Token Count (CTC).}}
We define the corpus token count of language $\ell$ as
\[
\mathrm{CTC}_\ell = \sum_{x \in \mathcal{D}_\ell} |T(x)|.
\]
This quantity captures the total number of tokenizer outputs required to encode content-matched text in language $\ell$. We summarize tokenizer-level compression by the average language-level corpus token count
\[
\mathrm{CTC} = \frac{1}{|L|}\sum_{\ell \in L}\mathrm{CTC}_\ell,
\]
where lower values indicate greater compression efficiency on parallel text~\citep{arnett2025explaining}.

\paragraph{\textbf{Token Premium Relative to English (TP).}}
Let $\ell_{\mathrm{en}}$ denote English. We define the token premium of language $\ell$ relative to English as
\[
\mathrm{TP}_\ell = \frac{\mathrm{CTC}_\ell}{\mathrm{CTC}_{\ell_{\mathrm{en}}}} - 1.
\]
This quantity measures how much more expensive language $\ell$ is to encode than English on matched content. We report the mean non-English token premium
\[
\mathrm{TP} = \frac{1}{|L|-1}\sum_{\ell \in L \setminus \{\ell_{\mathrm{en}}\}} \mathrm{TP}_\ell,
\]
so that lower values indicate smaller average disadvantage relative to English~\citep{petrov2023language, ali-etal-2024-tokenizer}.

\paragraph{\textbf{Tokenizer Fairness Gini (TFG).}}
To quantify inequality in tokenization cost across languages, we use the Gini coefficient over language-level costs. For non-negative values $c_1,\dots,c_n$ with mean
\[
\mu = \frac{1}{n}\sum_{i=1}^n c_i,
\]
the Gini coefficient is
\[
\mathrm{Gini}(c_1,\dots,c_n)
=
\frac{\sum_{i=1}^n \sum_{j=1}^n |c_i-c_j|}{2n^2\mu}.
\]
For FLORES+, we define
\[
\mathrm{TFG} = \mathrm{Gini}(\mathrm{CTC}_1,\dots,\mathrm{CTC}_{|L|}),
\]
where lower values indicate more even tokenization cost across languages~\citep{meister_tokenizer_analysis_2025}\footnote{\url{https://github.com/cimeister/tokenizer-analysis-suite}}.

\paragraph{\textbf{Maximum Token Premium (MTP).}}
To characterize worst-case disparity relative to English, we define
\[
\mathrm{MTP} = \max_{\ell \in L \setminus \{\ell_{\mathrm{en}}\}} \mathrm{TP}_\ell.
\]
Lower values indicate a smaller worst-language penalty~\citep{petrov2023language, ali-etal-2024-tokenizer}.

\paragraph{\textbf{FineWeb2: Natural-Distribution Tokenization Efficiency.}}
For each language $\ell \in L_{\mathrm{FW}}$, let $\mathcal{C}_\ell$ denote the corresponding FineWeb2 corpus~\citep{penedo2025fineweb}. Since FineWeb2 is not parallel, we do not interpret raw token counts as a controlled crosslingual compression signal. Instead, we report corpus-level efficiency and fragmentation statistics on natural-distribution text.

\paragraph{\textbf{Tokens per Byte (TPB).}}
We define the byte-normalized token cost of language $\ell$ as
\[
\mathrm{TPB}_\ell
=
\frac{\sum_{x \in \mathcal{C}_\ell} |T(x)|}{\sum_{x \in \mathcal{C}_\ell} b(x)}.
\]
This quantity measures corpus-level encoding efficiency normalized by raw text size. We report the pooled value
\[
\mathrm{TPB}
=
\frac{\sum_{\ell \in L_{\mathrm{FW}}}\sum_{x \in \mathcal{C}_\ell}|T(x)|}
{\sum_{\ell \in L_{\mathrm{FW}}}\sum_{x \in \mathcal{C}_\ell}b(x)},
\]
where lower values indicate more efficient byte-normalized encoding.

\paragraph{\textbf{Subword Fertility (SF).}}
Let $W_\ell$ denote the multiset of segmented words in language $\ell$. We define
\[
\mathrm{SF}_\ell
=
\frac{\sum_{w \in W_\ell}|T(w)|}{|W_\ell|},
\]
and report the pooled value
\[
\mathrm{SF}
=
\frac{\sum_{\ell \in L_{\mathrm{FW}}}\sum_{w \in W_\ell}|T(w)|}
{\sum_{\ell \in L_{\mathrm{FW}}}|W_\ell|}.
\]
Subword fertility is the average number of tokenizer pieces per word; lower values indicate less over-segmentation~\citep{rust-etal-2021-good}.

\paragraph{\textbf{Proportion of Continued Words (PCW).}}
We define
\[
\mathrm{PCW}_\ell
=
\frac{\sum_{w \in W_\ell}\mathbf{1}[|T(w)|>1]}{|W_\ell|},
\]
and report the pooled value
\[
\mathrm{PCW}
=
\frac{\sum_{\ell \in L_{\mathrm{FW}}}\sum_{w \in W_\ell}\mathbf{1}[|T(w)|>1]}
{\sum_{\ell \in L_{\mathrm{FW}}}|W_\ell|}.
\]
This measures the fraction of words split into multiple pieces; lower values indicate more whole-word coverage~\citep{rust-etal-2021-good}.

\paragraph{\textbf{Tokenizer Fairness Gini on FineWeb2 (TFG).}}
To quantify crosslingual inequality under natural-distribution text, we compute the Gini coefficient over per-language TPB values:
\[
\mathrm{TFG}_{\mathrm{FW}} = \mathrm{Gini}(\mathrm{TPB}_1,\dots,\mathrm{TPB}_{|L_{\mathrm{FW}}|}).
\]
Lower values indicate more uniform byte-normalized tokenization cost across languages~\citep{meister_tokenizer_analysis_2025}.

\paragraph{\textbf{Supporting Adoption Metrics.}}
As a supporting analysis, we measure whether injected vocabulary entries are actively used in practice. Let $V_{\mathrm{inj}}$ denote the set of injected vocabulary types.

\paragraph{\textbf{Injected Token Share (ITS).}}
For a corpus $\mathcal{C}$, injected token share is
\[
\mathrm{ITS}(\mathcal{C})
=
\frac{\#\{\text{token instances in } \mathcal{C} \text{ whose ids are in } V_{\mathrm{inj}}\}}
{\#\{\text{all token instances in } \mathcal{C}\}}.
\]
This quantifies how much of the produced token mass comes from injected entries.

\paragraph{\textbf{Injected Type Utilization (ITU).}}
We define injected type utilization as
\[
\mathrm{ITU}(\mathcal{C})
=
\frac{\#\{\text{distinct injected token types observed in } \mathcal{C}\}}
{|V_{\mathrm{inj}}|}.
\]
This measures how much of the injected vocabulary is activated at least once. ITS and ITU are not direct quality metrics; rather, they provide supporting evidence that the injected vocabulary is meaningfully used in the evaluation corpora~\citep{foroutan-etal-2026-parity}.


\section{Frequency-Controlled Analysis of Lexical Retrieval}
\label{app:frequency-controlled-retrieval}

The retrieval analysis in Section~\ref{sec:lexical-grounding} establishes an association between target-side fragmentation and weaker bilingual lexical retrieval. Because more fragmented words may also differ systematically in corpus frequency, we further test whether word frequency explains this pattern.

\paragraph{Frequency-controlled regression.}
We analyze 877{,}176 word--model--language retrieval instances. For each target word, we obtain its corpus frequency from FineWeb2 and predict retrieval quality from the target token count while controlling for log word frequency, model identity, and language identity. Standard errors are clustered by language.

\begin{table}[t]
    \centering
    \small
    \caption{
    Frequency-controlled regression of lexical retrieval quality on target token count. Negative coefficients indicate lower retrieval quality as fragmentation increases, after controlling for FineWeb2 word frequency, model identity, and language identity.
    }
    \vspace{3pt}
    \label{tab:frequency-controlled-retrieval}
    \begin{tabular}{lccc}
        \toprule
        \textbf{Outcome}
        & \textbf{Token-count coefficient}
        & \textbf{Language-clustered SE}
        & \textbf{$p$-value} \\
        \midrule
        Reciprocal rank & -0.0133 & 0.0029 & $2.42\times10^{-5}$ \\
        P@1             & -0.0109 & 0.0027 & $1.50\times10^{-4}$ \\
        \bottomrule
    \end{tabular}
\end{table}

The token-count coefficient remains negative and statistically significant for both reciprocal rank and P@1 after controlling for corpus frequency. Replacing raw frequency with each word's within-language frequency percentile yields nearly identical estimates: $-0.0131$ for reciprocal rank ($p=2.32\times10^{-5}$) and $-0.0107$ for P@1 ($p=1.48\times10^{-4}$).

\begin{table}[t]
    \centering
    \small
    \caption{
    Retrieval performance by within-language frequency tertile and target-side fragmentation. Scores are item-weighted means across 18 models and 53 languages. In each tertile, pooled MRR and P@1 are lower for target words tokenized into five or more pieces than for single-token words.
    }
    \vspace{3pt}
    \label{tab:frequency-tertiles-retrieval}
    \begin{tabular}{lcccc}
        \toprule
        \textbf{Frequency tertile}
        & \textbf{MRR: 1 token}
        & \textbf{MRR: 5+ tokens}
        & \textbf{P@1: 1 token}
        & \textbf{P@1: 5+ tokens} \\
        \midrule
        Low  & 0.4325 & 0.0211 & 0.3855 & 0.0060 \\
        Mid  & 0.2759 & 0.0190 & 0.2343 & 0.0054 \\
        High & 0.2016 & 0.0157 & 0.1563 & 0.0043 \\
        \bottomrule
    \end{tabular}
\end{table}

\paragraph{Within-frequency comparison.}
As a complementary check, we divide words into low-, mid-, and high-frequency tertiles within each language and compare retrieval performance across fragmentation levels. Across all three frequency tertiles, retrieval performance declines sharply as target words require more tokenizer pieces. Together with the regression results, this indicates that the fragmentation--retrieval relationship is not explained solely by corpus frequency.

We nevertheless interpret this evidence as associational rather than causal. The regression isolates frequency as an important observable confounder, but it does not establish that fragmentation alone causes weaker lexical retrieval. The intervention experiments in Sections~\ref{sec:lift} and \ref{sec:downstream-impact} provide evidence on the effects of reducing fragmentation at the tokenizer and downstream levels.



\begin{algorithm}[t]
\caption{\textsc{LIFT}: Learner-grounded Injection for Fair Tokenization}
\label{alg:lift}
\begin{algorithmic}[1]
\Require Tokenizer $T$, learner word lists $\{W_\ell\}_{\ell \in \mathcal{L}}$, budget $B$
\Ensure Injected vocabulary $\mathcal{S}$

\For{each language $\ell \in \mathcal{L}$}
    \State Construct fragmented candidates 
    $\mathcal{C}_\ell \gets \{\, w \in W_\ell : |T(w)| > 1 \,\}$
    \State Compute unmet burden 
    $U_\ell \gets \sum_{w \in \mathcal{C}_\ell} (|T(w)| - 1)$
\EndFor

\State Form global candidates 
$\mathcal{G} \gets \bigcup_{\ell \in \mathcal{L}} \mathcal{C}_\ell$
\State Define language-specific burdens $b_\ell(u)$ for all $\ell \in \mathcal{L}$ and $u \in \mathcal{G}$ as in Eq.~\eqref{eq:global-burden-removed}
\State Let $\mathcal{L}^+ \gets \{\, \ell \in \mathcal{L} : U_\ell > 0 \,\}$
\State Solve the maximin problem in Eq.~\eqref{eq:maximin-lift} to obtain $\mathbf{x}^\star$
\State Return $\mathcal{S} \gets \{\, u \in \mathcal{G} : x_u^\star = 1 \,\}$

\end{algorithmic}
\end{algorithm}


\begin{table}[t]
\centering
\small
\setlength{\tabcolsep}{4pt}
\renewcommand{\arraystretch}{1.12}
\begin{tabular}{c c|c c}
\toprule
\rowcolor{gray!8}
\multicolumn{2}{c|}{\textbf{Additive family}} & \multicolumn{2}{c}{\textbf{Non-additive family}} \\
\rowcolor{gray!4}
\textbf{Operator} & \textbf{Definition} & \textbf{Operator} & \textbf{Definition} \\
\midrule
Sum 
& $\displaystyle v_{\mathrm{sum}}(w)=\sum_{j=1}^{k} e(t_j)$
& Max 
& $\displaystyle v_{\mathrm{max}}(w)[\ell]=\max_{1\leq j\leq k} e(t_j)[\ell]$
\\[6pt]
Mean 
& $\displaystyle v_{\mathrm{mean}}(w)=\frac{1}{k}\sum_{j=1}^{k} e(t_j)$
& Product 
& $\displaystyle v_{\mathrm{prod}}(w)[\ell]=\prod_{j=1}^{k} e(t_j)[\ell]$
\\
\bottomrule
\end{tabular}
\vspace{2mm}
\caption{Composition operators used to construct word-level vectors from token embeddings. The additive family contrasts token-count accumulation (\textsc{Sum}) with length-normalized aggregation (\textsc{Mean}), while the non-additive family contrasts dimension-wise selection (\textsc{Max}) with multiplicative interaction (\textsc{Product}).}
\label{tab:composition-ops}
\end{table}

\section{Proof of the \textsc{LIFT} Guarantee}
\label{app:rq2-proof}

Let $t^\star$ denote the optimum of Eq.~\eqref{eq:maximin-lift}, and let $\mathbf{x}^\star$ be any optimal solution. By the first constraint in Eq.~\eqref{eq:maximin-lift}, for every language $\ell \in \mathcal{L}^+$,
\[
\sum_{u \in \mathcal{G}} x_u^\star\, b_\ell(u) \ge t^\star U_\ell .
\]
By the definition of $I_\ell(\mathbf{x})$ in Eq.~\eqref{eq:global-burden-removed}, the left-hand side is the total burden removed for language $\ell$ under the selected injected vocabulary. Hence,
\[
I_\ell(\mathbf{x}^\star) \ge t^\star U_\ell
\qquad \forall \ell \in \mathcal{L}^+ .
\]
Since $\mathcal{L}^+ = \{\, \ell \in \mathcal{L} : U_\ell > 0 \,\}$, division by $U_\ell$ is valid for every $\ell \in \mathcal{L}^+$. Therefore,
\[
\frac{I_\ell(\mathbf{x}^\star)}{U_\ell} \ge t^\star
\qquad \forall \ell \in \mathcal{L}^+ .
\]
Using the definition of relative burden reduction in Eq.~\eqref{eq:relative-gain},
\[
R_\ell(\mathbf{x}^\star) =
\frac{I_\ell(\mathbf{x}^\star)}{U_\ell},
\]
we obtain
\[
R_\ell(\mathbf{x}^\star) \ge t^\star
\qquad \forall \ell \in \mathcal{L}^+ .
\]
Thus, every language with non-zero unmet burden receives at least a $t^\star$ fraction reduction of its initial burden under any optimal \textsc{LIFT} solution.

\section{Downstream Experimental Setup}
\label{sec:downstream-setup}

We evaluate whether multilingual continued pretraining and tokenizer adaptation improve downstream multilingual behavior for a mid-scale open model. Our controlled comparison starts from Gemma-3 4B~\citep{gemmateam2025gemma3} and consists of three full continued-pretraining runs: (\emph{i}) CPT, which keeps the original tokenizer and updates only the model weights; (\emph{ii}) CPT + \textsc{LIFT}-3K; and (\emph{iii}) CPT + \textsc{LIFT}-5K. This design separates weight adaptation from tokenizer adaptation: CPT measures continued pretraining alone, while the \textsc{LIFT} variants measure the additional effect of vocabulary injection under the same training recipe.

\paragraph{Languages, training mix, and pretraining data.}
The downstream study uses 12 target languages: Arabic, Bengali, Burmese, French, German, Hindi, Indonesian, Italian, Japanese, Korean, Portuguese, and Yoruba. For target-language continued pretraining, we sample from FineWeb2,\footnote{\url{https://huggingface.co/datasets/HuggingFaceFW/fineweb-2}} a large multilingual pretraining dataset extending FineWeb to more than 1,000 languages~\citep{penedo2025fineweb}. For English replay, we use FineWeb-Edu,\footnote{\url{https://huggingface.co/datasets/HuggingFaceFW/fineweb-edu}} a 1.3T-token educational subset of FineWeb that provides high-quality English text during continued pretraining.

Each of the three continued-pretraining runs uses a fixed 2B-token budget,\footnote{The token budget is computed using the \texttt{gpt-4o} budgeting tokenizer from \url{https://github.com/openai/tiktoken}.} with 20\% English replay and 80\% target-language data. Each run makes a single pass over the same sampled-text manifest, with the multilingual portion divided equally across the 12 target languages. English replay serves as a stability anchor during multilingual adaptation. Using the same manifest across CPT and both \textsc{LIFT} variants keeps data exposure fixed and isolates the effect of vocabulary injection.

We use the same sampled corpora for the \textsc{LexCore} overlap analysis, with language-specific word segmentation for Japanese, Thai, and Burmese to avoid whitespace-tokenization artifacts in languages that do not consistently mark word boundaries with spaces (Appendix~\ref{app:language-specific-tokenization}).

\paragraph{Benchmarks and metrics.}
We evaluate multilingual question answering and machine translation. For QA, we use Global-MMLU-Lite~\citep{singh-etal-2025-global}, a multilingual and human-annotated benchmark suite, which avoids relying on machine-translated test items.\footnote{\url{https://huggingface.co/datasets/CohereLabs/Global-MMLU-Lite}} Translation is evaluated bidirectionally, English$\rightarrow$X and X$\rightarrow$English, on FLORES+~\citep{nllb-24}, a multilingual parallel benchmark used in our evaluation pipeline. We report QA accuracy and chrF~\citep{popovic-2015-chrf} for both translation directions, along with average chrF. We use chrF because its character $n$-gram formulation is largely independent of tokenization and word segmentation, making it suitable for multilingual evaluation across diverse morphologies, scripts, and tokenizer designs; prior work reports that chrF correlates well with human judgments~\citep{popovic-2015-chrf}. We compute chrF with SacreBLEU for reproducibility and comparability with standard MT evaluation practice~\citep{post-2018-call}.

We also report Information Parity (IP)~\citep{tsvetkov-kipnis-2024-information} as an aggregate multilingual support metric. IP is an information-theoretic measure that compares the model's negative log-likelihood for text in a target language against the negative log-likelihood of the corresponding English text. We compute IP on parallel FLORES+ data, using English as the reference language. Unlike perplexity, IP is less sensitive to tokenizer variation across languages and models, making it appropriate for comparing systems with different tokenizers. Finally, we report decoding efficiency using tokens per second and average words per second. We emphasize words per second in the tradeoff analysis because it better reflects language-facing decoding efficiency when tokenizers differ.

\paragraph{Baselines and ablations.}
Our primary scientific comparison is among the Gemma-3 4B variants, which share the same base architecture, training budget, language mix, and optimization settings. To contextualize performance, we also report measured results for open multilingual or multilingual-capable models, including Aya 8B~\citep{dang2024ayaexpanse}, Gemma-3 4B~\citep{gemmateam2025gemma3}, Llama 3.1 8B~\citep{grattafiori2024llama3}, Ministral 3B and 8B\footnote{\url{https://mistral.ai/news/mistral-3}}, and Qwen3 4B and 8B~\citep{yang2025qwen3}. These are not size-matched controls; they provide external reference points for interpreting the quality, parity, and efficiency of the adapted Gemma-3 4B variants. The controlled ablations are: (\emph{i}) weight adaptation only, Gemma-3 4B + CPT; (\emph{ii}) moderate vocabulary injection, Gemma-3 4B + CPT + \textsc{LIFT}-3K; and (\emph{iii}) larger vocabulary injection, Gemma-3 4B + CPT + \textsc{LIFT}-5K.

\paragraph{Training configuration.}
All Gemma-3 4B adaptation runs use the same continued-pretraining recipe. We pack sequences to a context length of 1024 tokens and use a sequence
shuffle buffer of 8192 with shards of 4096 packed sequences. Training uses per-device batch size 4, gradient accumulation 16, learning rate $2\times10^{-5}$, weight decay 0.1, warmup ratio 0.03, bf16 mixed precision, gradient checkpointing, and 4 data workers. The same optimization and evaluation settings are used for CPT, CPT + \textsc{LIFT}-3K, and CPT + \textsc{LIFT}-5K; only the tokenizer changes for the \textsc{LIFT} ablations. A compact summary is given in Table~\ref{tab:downstream-hparams-appendix}.

\subsection{Compute and Experimental Controls}
\label{app:compute-reproducibility}

The main downstream comparison consists of three full-model Gemma-3 4B continued-pretraining runs: CPT, CPT + \textsc{LIFT}-3K, and CPT + \textsc{LIFT}-5K. Each run processes 2B tokens in a single pass over the same sampled-text manifest, with the same 20\% English / 80\% multilingual mix and optimization settings. Experiments are run on a single NVIDIA GB10 Blackwell GPU with a Grace CPU host and 128GB system memory.

Under this configuration, each 2B-token Gemma-3 4B continued-pretraining run takes approximately 173.2 hours of training wall clock, excluding downstream evaluation and one-time data packing. Runtime may vary with checkpointing overhead, data-loading efficiency, and evaluation cadence.

The comparison is controlled at three levels. First, all Gemma-3 4B variants use the same sampled-text manifest, constructed once using the GPT-4o tokenizer as the reference budgeting tokenizer. Second, all three continued-pretraining runs use the same GPT-4o-measured text budget, sequence length, optimizer settings, and checkpoint schedule; their realized Gemma-token counts and optimizer updates may differ because their tokenizers differ. Third, downstream evaluation uses the same language set, metrics, task directions, prompting, and decoding rules. Under this design, CPT isolates weight adaptation alone, while the \textsc{LIFT} variants isolate the additional contribution of tokenizer modification under the same sampled-text budget.

\begin{table}[ht]
\centering
\small
\setlength{\tabcolsep}{4.3pt}
\renewcommand{\arraystretch}{0.95}
\begin{tabular}{>{\raggedright\arraybackslash}p{5.00cm}p{5.15cm}}
\toprule
\textbf{Setting} & \textbf{Value} \\
\midrule
\rowcolor{SectionGray}\multicolumn{2}{l}{\textit{\textbf{Model and tokenizer}}} \\
Base model & Gemma-3 4B~\citep{gemmateam2025gemma3} \\
Tokenizer control & Original Gemma-3 4B tokenizer \\
Tokenizer ablations & \textsc{LIFT}-3K, \textsc{LIFT}-5K \\
\midrule
\rowcolor{SectionGray}\multicolumn{2}{l}{\textit{\textbf{Training budget}}} \\
Main-comparison budget per run & 2B tokens \\
Epoch / pass & 1 pass over the locked shared manifest \\
English replay & 20\% of total tokens \\
Target-language mix & 80\% of total tokens \\
Target languages & 12 \\
Controlled adaptation runs & 3 \\
Runtime per run & $\approx$173.2 hours \\
\midrule
\rowcolor{SectionGray}\multicolumn{2}{l}{\textit{\textbf{Optimization}}} \\
Context length & 1024 tokens \\
Per-device batch size & 4 \\
Gradient accumulation & 16 \\
Learning rate & $2\times10^{-5}$ \\
Weight decay & 0.1 \\
Warmup ratio & 0.03 \\
Precision & bf16 \\
Gradient checkpointing & enabled \\
\midrule
\rowcolor{SectionGray}\multicolumn{2}{l}{\textit{\textbf{Hardware}}} \\
GPU setup & single NVIDIA GB10 Blackwell GPU \\
CPU & NVIDIA GB10 Grace CPU \\
System memory & 128GB LPDDR5X \\
Operating system & NVIDIA DGX OS 7 \\
\midrule
\rowcolor{SectionGray}\multicolumn{2}{l}{\textit{\textbf{Evaluation}}} \\
QA benchmark & Global-MMLU-Lite~\citep{singh-etal-2025-global} \\
MT benchmark & FLORES+~\citep{nllb-24} \\
MT directions & English$\rightarrow$X and X$\rightarrow$English \\
Quality metrics & QA accuracy, chrF, IP \\
Efficiency metrics & tok/s, words/s \\
\midrule
\rowcolor{SectionGray}\multicolumn{2}{l}{\textit{\textbf{Controlled across variants}}} \\
Training data & same sampled-text manifest \\
Optimizer and schedule & held fixed \\
Context length & held fixed \\
Batch construction & held fixed \\
Evaluation pipeline & held fixed \\
\bottomrule
\end{tabular}
\vspace{2.5mm}
\caption{\textbf{Downstream adaptation configuration.} All Gemma-3 4B variants use the same continued-pretraining recipe except for tokenizer modification in the \textsc{LIFT} runs.}
\label{tab:downstream-hparams-appendix}
\end{table}

\subsection{Benchmark Details}
\label{app:benchmark-details}

Table~\ref{tab:benchmark-details-appendix} summarizes the language set and task directions used in downstream evaluation. QA is evaluated on the same 12 target languages used for continued pretraining. Translation is evaluated in both English$\rightarrow$X and X$\rightarrow$English directions for the same language set.

\begin{table}[t]
\centering
\small
\setlength{\tabcolsep}{4.5pt}
\renewcommand{\arraystretch}{0.95}
\begin{tabular}{>{\raggedright\arraybackslash}p{2.4cm}cc}
\toprule
\textbf{Language} & \textbf{QA} & \textbf{MT directions} \\
\midrule
Arabic & yes & En$\leftrightarrow$Ar \\
Bengali & yes & En$\leftrightarrow$Bn \\
Burmese & yes & En$\leftrightarrow$My \\
French & yes & En$\leftrightarrow$Fr \\
German & yes & En$\leftrightarrow$De \\
Hindi & yes & En$\leftrightarrow$Hi \\
Indonesian & yes & En$\leftrightarrow$Id \\
Italian & yes & En$\leftrightarrow$It \\
Japanese & yes & En$\leftrightarrow$Ja \\
Korean & yes & En$\leftrightarrow$Ko \\
Portuguese & yes & En$\leftrightarrow$Pt \\
Yoruba & yes & En$\leftrightarrow$Yo \\
\bottomrule
\end{tabular}
\vspace{2.5mm}
\caption{\textbf{Downstream language set and task directions.}}
\label{tab:benchmark-details-appendix}
\end{table}

\subsection{Prompting and Decoding Details}
\label{app:downstream-prompting-decoding}

For completeness, Table~\ref{tab:downstream-prompting-decoding-appendix} summarizes prompting and decoding for downstream QA and translation. For tokenizers with a chat template, we wrap the task prompt as a single user turn and enable the generation prompt; otherwise, we use the raw prompt string.

\begin{table*}[t]
\centering
\footnotesize
\setlength{\tabcolsep}{3.6pt}
\renewcommand{\arraystretch}{1.02}
\newcolumntype{Y}{>{\raggedright\arraybackslash}X}

\caption{\textbf{Prompting and decoding configuration for downstream evaluation.}}
\label{tab:downstream-prompting-decoding-appendix}

\begin{tabularx}{\textwidth}{
>{\raggedright\arraybackslash}p{1.35cm}
>{\raggedright\arraybackslash}p{6.3cm}
Y
}
\toprule
\textbf{Task} & \textbf{Prompt template} & \textbf{Decoding and prediction rule} \\
\midrule

QA &
{\ttfamily
You are taking a multiple-choice exam.\newline
Only choose the single best answer.\newline
[QUESTION] question\newline
[OPTIONS]\newline
A) option\_a\newline
B) option\_b\newline
C) option\_c\newline
D) option\_d\newline
Answer:
}
&
Greedy decoding with \texttt{do\_sample=False}, \texttt{temperature=0.0}, \texttt{top\_p=1.0}, no beam search, \texttt{max\_new\_tokens=16}, and batch size 8. Predictions follow \texttt{gen\_match\_then\_loglik}: if the generated text matches an answer option, the matched option is used; otherwise, labels A--D are scored by log-likelihood and the highest-scoring label is selected. \\

\midrule

Translation &
{\ttfamily
You are a professional translator.\newline
Translate the text from \{src\_lang\} to \{tgt\_lang\}.\newline
Preserve meaning, named entities, numbers, and punctuation.\newline
Output only the translation, with no explanation.\newline
Source (\{src\_lang\}): source\_text\newline
Translation (\{tgt\_lang\}):
}
&
Greedy decoding with \texttt{do\_sample=False}, \texttt{temperature=0.0}, \texttt{top\_p=1.0}, \texttt{top\_k=None}, no beam search, and batch size 8. Translation uses a dynamic length budget:
\(\texttt{max\_new\_tokens}=\min(256,\max(32,\lceil 2.0\cdot\texttt{source\_token\_len}\rceil+8))\).
Output text is lightly normalized to remove trivial wrappers such as fenced blocks or prefixes like \texttt{Translation:}. \\

\bottomrule
\end{tabularx}
\end{table*}

\begin{table*}[t]
\centering
\scriptsize
\setlength{\tabcolsep}{2.35pt} 
\renewcommand{\arraystretch}{1.2} 

\setlength{\heavyrulewidth}{0.08em}
\setlength{\lightrulewidth}{0.05em}

\newcommand{\LangHdr}[2]{%
  \makebox[1.25em][c]{\rotatebox{90}{#1 (#2)}}%
}

\caption{
Single-Token Retention Rate (STRR, \%) for foundational learner vocabulary across 53 languages and 10 tokenizers. Values are rounded to one decimal, and darker cells indicate higher single-token retention. The heatmap shows that lexical integrity is highly uneven across languages and tokenizers: Latin-script and high-resource languages often receive stronger whole-word coverage, while several non-Latin and low-resource languages remain heavily fragmented. Gemma-3 provides the broadest coverage overall, with particularly strong retention for languages such as Japanese, French, German, Thai, and Hindi, whereas several tokenizers assign near-zero single-token coverage to languages such as Bengali, Gujarati, Kannada, Tamil, Telugu, and Sinhala. These patterns show that tokenizer vocabulary allocation is not merely a matter of vocabulary size, but reflects language- and script-specific allocation decisions that shape multilingual lexical access before model inference.
}

\begin{minipage}{\textwidth}
\centering
\resizebox{\linewidth}{!}  
{
\begin{tabular}{l*{27}{r}}
\rowcolor{tableheader}
\toprule
\textbf{Tokenizers}
& \LangHdr{Arabic}{\code{arb}}
& \LangHdr{Basque}{\code{eus}}
& \LangHdr{Bengali}{\code{ben}}
& \LangHdr{Burmese}{\code{mya}}
& \LangHdr{Cebuano}{\code{ceb}}
& \LangHdr{Chichewa}{\code{nya}}
& \LangHdr{Danish}{\code{dan}}
& \LangHdr{Dutch}{\code{nld}}
& \LangHdr{Filipino}{\code{fil}}
& \LangHdr{Finnish}{\code{fin}}
& \LangHdr{French}{\code{fra}}
& \LangHdr{German}{\code{deu}}
& \LangHdr{Greek}{\code{ell}}
& \LangHdr{Gujarati}{\code{guj}}
& \LangHdr{Haitian}{\code{hat}}
& \LangHdr{Hausa}{\code{hau}}
& \LangHdr{Hindi}{\code{hin}}
& \LangHdr{Hungarian}{\code{hun}}
& \LangHdr{Igbo}{\code{ibo}}
& \LangHdr{Indonesian}{\code{ind}}
& \LangHdr{Irish}{\code{gle}}
& \LangHdr{Italian}{\code{ita}}
& \LangHdr{Japanese}{\code{jpn}}
& \LangHdr{Javanese}{\code{jav}}
& \LangHdr{Kannada}{\code{kan}}
& \LangHdr{Korean}{\code{kor}}
& \LangHdr{Kyrgyz}{\code{kir}}
\\
\midrule
\href{https://platform.openai.com/docs/models/gpt-4}{openai/GPT-4} 
& \hm{0.9} & \hm{17.2} & \hm{0.0} & \hm{0.3} & \hm{3.4} & \hm{3.7} & \hm{21.8} & \hm{21.2} & \hm{14.2} & \hm{7.0} & \hm{27.0} & \hm{22.8} & \hm{1.0} & \hm{0.0} & \hm{18.5} & \hm{28.9} & \hm{0.2} & \hm{10.7} & \hm{20.7} & \hm{14.2} & \hm{9.9} & \hm{15.1} & \hm{8.2} & \hm{17.2} & \hm{0.0} & \hm{7.6} & \hm{2.5}
\\
\href{https://platform.openai.com/docs/models/gpt-5}{openai/GPT-5}
& \hm{15.9} & \hm{19.9} & \hm{5.6} & \hm{3.3} & \hm{10.6} & \hm{6.6} & \hm{32.3} & \hm{41.2} & \hm{18.2} & \hm{10.5} & \hm{32.1} & \hm{42.8} & \hm{4.1} & \hm{5.5} & \hm{23.8} & \hm{34.1} & \hm{9.2} & \hm{15.1} & \hm{32.8} & \hm{20.9} & \hm{13.9} & \hm{19.2} & \hm{26.3} & \hm{21.8} & \hm{2.0} & \hm{23.8} & \hm{12.1}
\\
\href{https://huggingface.co/openai/gpt-oss-120b}{openai/gpt-oss-120b}
& \hm{15.9} & \hm{19.9} & \hm{5.6} & \hm{3.3} & \hm{10.6} & \hm{6.6} & \hm{32.3} & \hm{41.2} & \hm{18.2} & \hm{10.5} & \hm{32.1} & \hm{42.8} & \hm{4.1} & \hm{5.5} & \hm{23.8} & \hm{34.1} & \hm{9.2} & \hm{15.1} & \hm{32.8} & \hm{20.9} & \hm{13.9} & \hm{19.2} & \hm{26.3} & \hm{21.8} & \hm{2.0} & \hm{23.8} & \hm{12.1}
\\
\href{https://huggingface.co/CohereLabs/aya-expanse-32b}{CohereLabs/aya-expanse-32b}
& \hm{14.4} & \hm{21.4} & \hm{0.0} & \hm{0.4} & \hm{14.0} & \hm{5.6} & \hm{30.5} & \hm{42.4} & \hm{17.8} & \hm{10.6} & \hm{48.4} & \hm{42.9} & \hm{7.4} & \hm{0.0} & \hm{25.1} & \hm{35.8} & \hm{4.5} & \hm{14.5} & \hm{29.1} & \hm{26.8} & \hm{15.9} & \hm{28.4} & \hm{58.5} & \hm{25.0} & \hm{0.0} & \hm{36.2} & \hm{9.8}
\\
\href{https://huggingface.co/mistralai/Ministral-3-14B-Base-2512}{mistralai/Ministral-3-14B}
& \hm{19.5} & \hm{17.9} & \hm{1.3} & \hm{1.4} & \hm{11.4} & \hm{4.2} & \hm{25.1} & \hm{25.4} & \hm{14.4} & \hm{8.4} & \hm{29.0} & \hm{34.1} & \hm{3.5} & \hm{0.8} & \hm{19.9} & \hm{29.5} & \hm{4.7} & \hm{18.2} & \hm{23.4} & \hm{16.2} & \hm{11.5} & \hm{16.6} & \hm{28.3} & \hm{16.8} & \hm{0.9} & \hm{23.1} & \hm{7.3}
\\
\href{https://huggingface.co/meta-llama/Llama-3.1-70B}{meta-llama/Llama-3.1-70B}
& \hm{9.3} & \hm{17.4} & \hm{0.0} & \hm{0.3} & \hm{8.1} & \hm{4.4} & \hm{22.3} & \hm{21.5} & \hm{14.3} & \hm{7.6} & \hm{27.0} & \hm{23.0} & \hm{4.7} & \hm{0.0} & \hm{19.8} & \hm{29.4} & \hm{2.7} & \hm{11.7} & \hm{23.3} & \hm{14.9} & \hm{10.8} & \hm{15.2} & \hm{28.8} & \hm{18.1} & \hm{0.0} & \hm{23.0} & \hm{5.2}
\\
\href{https://huggingface.co/Qwen/Qwen3-32B}{Qwen/Qwen3-32B}
& \hm{28.2} & \hm{17.2} & \hm{0.1} & \hm{0.9} & \hm{9.8} & \hm{3.7} & \hm{21.8} & \hm{21.2} & \hm{14.3} & \hm{7.0} & \hm{28.8} & \hm{23.9} & \hm{1.0} & \hm{0.4} & \hm{18.6} & \hm{28.9} & \hm{0.3} & \hm{11.3} & \hm{20.7} & \hm{14.2} & \hm{10.8} & \hm{15.3} & \hm{43.0} & \hm{17.2} & \hm{0.5} & \hm{23.7} & \hm{5.6}
\\
\href{https://huggingface.co/google/gemma-3-27b-pt}{google/gemma-3-27b}
& \hm{14.2} & \hm{22.0} & \hm{28.8} & \hm{9.5} & \hm{13.9} & \hm{5.7} & \hm{33.1} & \hm{34.9} & \hm{19.0} & \hm{10.4} & \hm{43.8} & \hm{44.0} & \hm{4.4} & \hm{6.0} & \hm{25.6} & \hm{35.2} & \hm{34.1} & \hm{17.1} & \hm{29.3} & \hm{27.8} & \hm{14.4} & \hm{27.1} & \hm{66.0} & \hm{24.9} & \hm{2.2} & \hm{30.4} & \hm{9.6}
\\
\href{https://huggingface.co/allenai/Olmo-3-1125-32B}{allenai/Olmo-3-1125-32B}
& \hm{0.9} & \hm{17.2} & \hm{0.0} & \hm{0.3} & \hm{3.4} & \hm{3.7} & \hm{21.8} & \hm{21.2} & \hm{14.2} & \hm{7.0} & \hm{27.0} & \hm{22.8} & \hm{1.0} & \hm{0.0} & \hm{18.5} & \hm{28.9} & \hm{0.2} & \hm{10.6} & \hm{20.7} & \hm{14.2} & \hm{9.9} & \hm{15.1} & \hm{8.2} & \hm{17.2} & \hm{0.0} & \hm{7.6} & \hm{2.5}
\\
\href{https://huggingface.co/deepseek-ai/DeepSeek-V3.2}{deepseek-ai/DeepSeek-V3.2}
& \hm{9.5} & \hm{17.7} & \hm{1.9} & \hm{0.9} & \hm{9.9} & \hm{3.8} & \hm{23.3} & \hm{23.9} & \hm{13.5} & \hm{7.2} & \hm{27.6} & \hm{25.9} & \hm{3.1} & \hm{0.3} & \hm{19.2} & \hm{30.0} & \hm{1.2} & \hm{12.8} & \hm{23.3} & \hm{16.2} & \hm{10.9} & \hm{14.6} & \hm{35.2} & \hm{17.2} & \hm{0.3} & \hm{15.6} & \hm{4.5}
\\
\bottomrule
\end{tabular}
}
\end{minipage}

\vspace{6pt}

\begin{minipage}{\textwidth}
\centering
\resizebox{\linewidth}{!}  
{
\begin{tabular}{l*{26}{r}}
\rowcolor{tableheader}
\toprule
\textbf{Tokenizers}
& \LangHdr{Lithuanian}{\code{lit}}
& \LangHdr{Malayalam}{\code{mal}}
& \LangHdr{Marathi}{\code{mar}}
& \LangHdr{Persian}{\code{fas}}
& \LangHdr{Polish}{\code{pol}}
& \LangHdr{Portuguese}{\code{por}}
& \LangHdr{Punjabi}{\code{pan}}
& \LangHdr{Russian}{\code{rus}}
& \LangHdr{Serbian}{\code{srp}}
& \LangHdr{Shona}{\code{sna}}
& \LangHdr{Sindhi}{\code{snd}}
& \LangHdr{Sinhala}{\code{sin}}
& \LangHdr{Somali}{\code{som}}
& \LangHdr{Spanish}{\code{spa}}
& \LangHdr{Sundanese}{\code{sun}}
& \LangHdr{Swedish}{\code{swe}}
& \LangHdr{Tamil}{\code{tam}}
& \LangHdr{Telugu}{\code{tel}}
& \LangHdr{Thai}{\code{tha}}
& \LangHdr{Turkish}{\code{tur}}
& \LangHdr{Ukrainian}{\code{ukr}}
& \LangHdr{Urdu}{\code{urd}}
& \LangHdr{Vietnamese}{\code{vie}}
& \LangHdr{Xhosa}{\code{xho}}
& \LangHdr{Yoruba}{\code{yor}}
& \LangHdr{Zulu}{\code{zul}}
\\
\midrule
\href{https://platform.openai.com/docs/models/gpt-4}{openai/GPT-4} 
& \hm{4.4} & \hm{0.6} & \hm{0.0} & \hm{0.5} & \hm{9.7} & \hm{16.0} & \hm{0.5} & \hm{3.1} & \hm{3.2} & \hm{5.8} & \hm{0.7} & \hm{0.4} & \hm{11.2} & \hm{16.4} & \hm{9.9} & \hm{22.0} & \hm{0.0} & \hm{0.0} & \hm{0.1} & \hm{11.3} & \hm{1.5} & \hm{1.1} & \hm{8.9} & \hm{3.5} & \hm{23.9} & \hm{6.6}
\\
\href{https://platform.openai.com/docs/models/gpt-5}{openai/GPT-5}
& \hm{6.6} & \hm{1.8} & \hm{5.8} & \hm{18.0} & \hm{12.4} & \hm{22.6} & \hm{2.4} & \hm{10.7} & \hm{11.3} & \hm{9.1} & \hm{14.7} & \hm{1.5} & \hm{14.6} & \hm{21.8} & \hm{14.7} & \hm{30.5} & \hm{1.3} & \hm{1.7} & \hm{23.2} & \hm{15.6} & \hm{9.7} & \hm{16.7} & \hm{10.0} & \hm{6.9} & \hm{35.8} & \hm{9.6}
\\
\href{https://huggingface.co/openai/gpt-oss-120b}{openai/gpt-oss-120b}
& \hm{6.6} & \hm{1.8} & \hm{5.8} & \hm{18.0} & \hm{12.4} & \hm{22.6} & \hm{2.4} & \hm{10.7} & \hm{11.3} & \hm{9.1} & \hm{14.7} & \hm{1.5} & \hm{14.6} & \hm{21.8} & \hm{14.7} & \hm{30.5} & \hm{1.3} & \hm{1.7} & \hm{23.2} & \hm{15.6} & \hm{9.7} & \hm{16.7} & \hm{10.0} & \hm{6.9} & \hm{35.8} & \hm{9.6}
\\
\href{https://huggingface.co/CohereLabs/aya-expanse-32b}{CohereLabs/aya-expanse-32b}
& \hm{7.4} & \hm{0.6} & \hm{1.8} & \hm{25.9} & \hm{15.5} & \hm{29.0} & \hm{0.5} & \hm{15.1} & \hm{14.0} & \hm{10.2} & \hm{13.2} & \hm{0.4} & \hm{15.1} & \hm{25.4} & \hm{17.8} & \hm{29.3} & \hm{0.1} & \hm{0.0} & \hm{0.1} & \hm{18.9} & \hm{13.9} & \hm{14.2} & \hm{21.7} & \hm{5.1} & \hm{30.0} & \hm{7.4}
\\
\href{https://huggingface.co/mistralai/Ministral-3-14B-Base-2512}{mistralai/Ministral-3-14B}
& \hm{5.8} & \hm{0.7} & \hm{3.1} & \hm{17.2} & \hm{10.8} & \hm{17.6} & \hm{1.1} & \hm{9.6} & \hm{10.6} & \hm{6.8} & \hm{13.2} & \hm{0.4} & \hm{11.5} & \hm{17.0} & \hm{11.2} & \hm{25.2} & \hm{0.4} & \hm{1.0} & \hm{8.3} & \hm{13.5} & \hm{9.0} & \hm{13.3} & \hm{11.2} & \hm{3.8} & \hm{26.0} & \hm{5.9}
\\
\href{https://huggingface.co/meta-llama/Llama-3.1-70B}{meta-llama/Llama-3.1-70B}
& \hm{4.9} & \hm{0.6} & \hm{0.8} & \hm{14.8} & \hm{10.2} & \hm{16.3} & \hm{0.5} & \hm{8.2} & \hm{8.6} & \hm{6.1} & \hm{10.1} & \hm{0.4} & \hm{11.2} & \hm{16.6} & \hm{10.5} & \hm{22.5} & \hm{0.0} & \hm{0.0} & \hm{11.4} & \hm{14.8} & \hm{9.2} & \hm{9.2} & \hm{9.7} & \hm{3.7} & \hm{25.0} & \hm{6.7}
\\
\href{https://huggingface.co/Qwen/Qwen3-32B}{Qwen/Qwen3-32B}
& \hm{4.7} & \hm{0.8} & \hm{0.0} & \hm{13.6} & \hm{10.7} & \hm{16.5} & \hm{1.0} & \hm{10.1} & \hm{9.2} & \hm{5.9} & \hm{13.9} & \hm{0.9} & \hm{11.2} & \hm{16.6} & \hm{10.0} & \hm{22.1} & \hm{0.2} & \hm{0.5} & \hm{18.0} & \hm{12.9} & \hm{7.3} & \hm{10.8} & \hm{11.5} & \hm{3.5} & \hm{24.2} & \hm{6.6}
\\
\href{https://huggingface.co/google/gemma-3-27b-pt}{google/gemma-3-27b}
& \hm{7.9} & \hm{3.2} & \hm{22.4} & \hm{20.2} & \hm{14.1} & \hm{27.6} & \hm{1.9} & \hm{14.6} & \hm{13.1} & \hm{9.3} & \hm{13.2} & \hm{2.5} & \hm{15.3} & \hm{26.9} & \hm{18.1} & \hm{32.2} & \hm{10.1} & \hm{3.5} & \hm{40.9} & \hm{17.1} & \hm{11.9} & \hm{19.2} & \hm{18.0} & \hm{5.6} & \hm{29.9} & \hm{7.7}
\\
\href{https://huggingface.co/allenai/Olmo-3-1125-32B}{allenai/Olmo-3-1125-32B}
& \hm{4.4} & \hm{0.6} & \hm{0.0} & \hm{0.5} & \hm{9.7} & \hm{16.0} & \hm{0.5} & \hm{3.1} & \hm{3.2} & \hm{5.8} & \hm{0.7} & \hm{0.4} & \hm{11.2} & \hm{16.4} & \hm{9.9} & \hm{22.0} & \hm{0.0} & \hm{0.0} & \hm{0.1} & \hm{11.3} & \hm{1.5} & \hm{1.1} & \hm{8.9} & \hm{3.5} & \hm{23.9} & \hm{6.6}
\\
\href{https://huggingface.co/deepseek-ai/DeepSeek-V3.2}{deepseek-ai/DeepSeek-V3.2}
& \hm{5.2} & \hm{0.5} & \hm{1.0} & \hm{12.0} & \hm{10.6} & \hm{14.0} & \hm{0.5} & \hm{8.9} & \hm{8.8} & \hm{5.7} & \hm{8.6} & \hm{0.9} & \hm{11.3} & \hm{13.1} & \hm{10.4} & \hm{23.2} & \hm{0.3} & \hm{0.2} & \hm{32.6} & \hm{11.2} & \hm{7.6} & \hm{6.9} & \hm{9.7} & \hm{3.5} & \hm{25.1} & \hm{5.7}
\\
\bottomrule
\end{tabular}
}
\end{minipage}
\label{tab:strr_53lang_matrix_split}
\end{table*}

\begin{table*}[ht]
\centering
\scriptsize
\setlength{\tabcolsep}{1.30pt}
\renewcommand{\arraystretch}{1.4} 

\newcommand{\LangHead}[1]{\rotatebox{90}{\scriptsize\strut #1}}


\newcolumntype{T}{>{\centering\arraybackslash}m{1.90cm}}  
\newcolumntype{M}{>{\centering\arraybackslash}m{1.20cm}} 
\newcolumntype{C}{>{\centering\arraybackslash}m{0.60cm}} 

\newcommand{\TokSep}{\addlinespace[1.5pt]\midrule\addlinespace[0.5pt]}

\setlength{\heavyrulewidth}{0.08em}
\setlength{\lightrulewidth}{0.05em}

\caption{
Token-length distribution of foundational learner vocabulary across 53 languages and 10 tokenizers. Each tokenizer is shown as a three-row block reporting STRR, the fraction of words split into exactly two tokens ($P[=2]$), and the fraction split into three or more tokens ($P[\ge 3]$); darker cells indicate larger values. Low STRR is often accompanied by severe multi-piece fragmentation, especially for non-Latin and low-resource languages. Newer tokenizers reduce fragmentation for some languages, with Gemma-3 showing the broadest gains, but substantial $P[\ge 3]$ mass remains across scripts and families. These results show that tokenizer inequity concerns not only whether words are split, but how severely they are fragmented.
}

\begin{minipage}{\textwidth}
\centering
\resizebox{\linewidth}{!}{%
\begin{tabular}{@{} T M *{27}{C} @{}}
\rowcolor{tableheader}
\toprule
Tokenizers & Metric
& \LangHead{Arabic (arb)}
& \LangHead{Basque (eus)}
& \LangHead{Bengali (ben)}
& \LangHead{Burmese (mya)}
& \LangHead{Cebuano (ceb)}
& \LangHead{Chichewa (nya)}
& \LangHead{Danish (dan)}
& \LangHead{Dutch (nld)}
& \LangHead{Filipino (fil)}
& \LangHead{Finnish (fin)}
& \LangHead{French (fra)}
& \LangHead{German (deu)}
& \LangHead{Greek (ell)}
& \LangHead{Gujarati (guj)}
& \LangHead{Haitian (hat)}
& \LangHead{Hausa (hau)}
& \LangHead{Hindi (hin)}
& \LangHead{Hungarian (hun)}
& \LangHead{Igbo (ibo)}
& \LangHead{Indonesian (ind)}
& \LangHead{Irish (gle)}
& \LangHead{Italian (ita)}
& \LangHead{Japanese (jpn)}
& \LangHead{Javanese (jav)}
& \LangHead{Kannada (kan)}
& \LangHead{Korean (kor)}
& \LangHead{Kyrgyz (kir)}
\\
\midrule

\multirow{3}{*}{\href{https://platform.openai.com/docs/models/gpt-4}{GPT-4}}
& STRR
& \hn{0.9} & \hn{17.2} & \hn{0.0} & \hn{0.3} & \hn{3.4} & \hn{3.7} & \hn{21.8} & \hn{21.2} & \hn{14.2} & \hn{7.0} & \hn{27.0} & \hn{22.8} & \hn{1.0} & \hn{0.0} & \hn{18.5} & \hn{28.9} & \hn{0.2} & \hn{10.7} & \hn{20.7} & \hn{14.2} & \hn{9.9} & \hn{15.1} & \hn{8.2} & \hn{17.2} & \hn{0.0} & \hn{7.6} & \hn{2.5}
\\
& $P[=2]$
& \hn{8.5} & \hn{37.6} & \hn{0.6} & \hn{1.1} & \hn{16.4} & \hn{31.5} & \hn{47.7} & \hn{48.3} & \hn{36.2} & \hn{40.9} & \hn{50.1} & \hn{53.0} & \hn{2.8} & \hn{0.7} & \hn{47.9} & \hn{42.4} & \hn{2.6} & \hn{37.1} & \hn{37.9} & \hn{54.0} & \hn{39.7} & \hn{53.4} & \hn{25.2} & \hn{48.8} & \hn{0.7} & \hn{31.3} & \hn{12.8}
\\
& $P[\ge 3]$
& \hn{90.6} & \hn{45.3} & \hn{99.4} & \hn{98.6} & \hn{80.2} & \hn{64.8} & \hn{30.5} & \hn{30.5} & \hn{49.6} & \hn{52.1} & \hn{22.9} & \hn{24.3} & \hn{96.2} & \hn{99.3} & \hn{33.6} & \hn{28.7} & \hn{97.2} & \hn{52.2} & \hn{41.4} & \hn{31.8} & \hn{50.4} & \hn{31.4} & \hn{66.6} & \hn{34.0} & \hn{99.3} & \hn{61.1} & \hn{84.7} \\
\TokSep

\multirow{3}{*}{\href{https://platform.openai.com/docs/models/gpt-5}{GPT-5}}
& STRR
& \hn{15.9} & \hn{19.9} & \hn{5.6} & \hn{3.3} & \hn{10.6} & \hn{6.6} & \hn{32.3} & \hn{41.2} & \hn{18.2} & \hn{10.5} & \hn{32.1} & \hn{42.8} & \hn{4.1} & \hn{5.5} & \hn{23.8} & \hn{34.1} & \hn{9.2} & \hn{15.1} & \hn{32.8} & \hn{20.9} & \hn{13.9} & \hn{19.2} & \hn{26.3} & \hn{21.8} & \hn{2.0} & \hn{23.8} & \hn{12.1}
\\
& $P[=2]$
& \hn{63.4} & \hn{47.0} & \hn{40.0} & \hn{17.5} & \hn{39.0} & \hn{48.7} & \hn{50.5} & \hn{45.0} & \hn{51.2} & \hn{53.9} & \hn{55.1} & \hn{46.1} & \hn{22.8} & \hn{38.6} & \hn{59.4} & \hn{52.0} & \hn{49.2} & \hn{45.1} & \hn{43.5} & \hn{60.3} & \hn{48.1} & \hn{57.5} & \hn{46.1} & \hn{56.9} & \hn{23.7} & \hn{62.4} & \hn{43.3}
\\
& $P[\ge 3]$
& \hn{20.7} & \hn{33.1} & \hn{54.3} & \hn{79.2} & \hn{50.4} & \hn{44.7} & \hn{17.2} & \hn{13.8} & \hn{30.6} & \hn{35.5} & \hn{12.8} & \hn{11.1} & \hn{73.1} & \hn{55.9} & \hn{16.8} & \hn{13.9} & \hn{41.5} & \hn{39.9} & \hn{23.7} & \hn{18.8} & \hn{38.0} & \hn{23.3} & \hn{27.6} & \hn{21.4} & \hn{74.3} & \hn{13.8} & \hn{44.7} \\
\TokSep

\multirow{3}{*}{\href{https://huggingface.co/openai/gpt-oss-120b}{gpt-oss-120b}}
& STRR
& \hn{15.9} & \hn{19.9} & \hn{5.6} & \hn{3.3} & \hn{10.6} & \hn{6.6} & \hn{32.3} & \hn{41.2} & \hn{18.2} & \hn{10.5} & \hn{32.1} & \hn{42.8} & \hn{4.1} & \hn{5.5} & \hn{23.8} & \hn{34.1} & \hn{9.2} & \hn{15.1} & \hn{32.8} & \hn{20.9} & \hn{13.9} & \hn{19.2} & \hn{26.3} & \hn{21.8} & \hn{2.0} & \hn{23.8} & \hn{12.1}
\\
& $P[=2]$
& \hn{63.4} & \hn{47.0} & \hn{40.0} & \hn{17.5} & \hn{39.0} & \hn{48.7} & \hn{50.5} & \hn{45.0} & \hn{51.2} & \hn{53.9} & \hn{55.1} & \hn{46.1} & \hn{22.8} & \hn{38.6} & \hn{59.4} & \hn{52.0} & \hn{49.2} & \hn{45.1} & \hn{43.5} & \hn{60.3} & \hn{48.1} & \hn{57.5} & \hn{46.1} & \hn{56.9} & \hn{23.7} & \hn{62.4} & \hn{43.3}
\\
& $P[\ge 3]$
& \hn{20.7} & \hn{33.1} & \hn{54.3} & \hn{79.2} & \hn{50.4} & \hn{44.7} & \hn{17.2} & \hn{13.8} & \hn{30.6} & \hn{35.5} & \hn{12.8} & \hn{11.1} & \hn{73.1} & \hn{55.9} & \hn{16.8} & \hn{13.9} & \hn{41.5} & \hn{39.9} & \hn{23.7} & \hn{18.8} & \hn{38.0} & \hn{23.3} & \hn{27.6} & \hn{21.4} & \hn{74.3} & \hn{13.8} & \hn{44.7} \\
\TokSep

\multirow{3}{*}{\href{https://huggingface.co/CohereLabs/aya-expanse-32b}{aya-expanse-32b}}
& STRR
& \hn{14.4} & \hn{21.4} & \hn{0.0} & \hn{0.4} & \hn{14.0} & \hn{5.6} & \hn{30.5} & \hn{42.4} & \hn{17.8} & \hn{10.6} & \hn{48.4} & \hn{42.9} & \hn{7.4} & \hn{0.0} & \hn{25.1} & \hn{35.8} & \hn{4.5} & \hn{14.5} & \hn{29.1} & \hn{26.8} & \hn{15.9} & \hn{28.4} & \hn{58.5} & \hn{25.0} & \hn{0.0} & \hn{36.2} & \hn{9.8}
\\
& $P[=2]$
& \hn{62.5} & \hn{44.1} & \hn{2.4} & \hn{1.0} & \hn{41.9} & \hn{41.8} & \hn{43.7} & \hn{44.9} & \hn{48.4} & \hn{46.0} & \hn{42.5} & \hn{45.9} & \hn{35.7} & \hn{0.7} & \hn{51.4} & \hn{46.7} & \hn{11.5} & \hn{43.4} & \hn{32.4} & \hn{61.7} & \hn{41.6} & \hn{56.3} & \hn{36.5} & \hn{53.4} & \hn{0.7} & \hn{54.5} & \hn{33.1}
\\
& $P[\ge 3]$
& \hn{23.2} & \hn{34.5} & \hn{97.6} & \hn{98.6} & \hn{44.1} & \hn{52.6} & \hn{25.9} & \hn{12.7} & \hn{33.8} & \hn{43.4} & \hn{9.2} & \hn{11.2} & \hn{56.9} & \hn{99.3} & \hn{23.5} & \hn{17.4} & \hn{84.0} & \hn{42.0} & \hn{38.5} & \hn{11.5} & \hn{42.5} & \hn{15.3} & \hn{5.0} & \hn{21.6} & \hn{99.3} & \hn{9.3} & \hn{57.1} \\
\TokSep

\multirow{3}{*}{\href{https://huggingface.co/mistralai/Ministral-3-14B-Base-2512}{Ministral-3-14B}}
& STRR
& \hn{19.5} & \hn{17.9} & \hn{1.3} & \hn{1.4} & \hn{11.4} & \hn{4.2} & \hn{25.1} & \hn{25.4} & \hn{14.4} & \hn{8.4} & \hn{29.0} & \hn{34.1} & \hn{3.5} & \hn{0.8} & \hn{19.9} & \hn{29.5} & \hn{4.7} & \hn{18.2} & \hn{23.4} & \hn{16.2} & \hn{11.5} & \hn{16.6} & \hn{28.3} & \hn{16.8} & \hn{0.9} & \hn{23.1} & \hn{7.3}
\\
& $P[=2]$
& \hn{62.5} & \hn{44.8} & \hn{30.8} & \hn{8.0} & \hn{39.5} & \hn{33.5} & \hn{50.7} & \hn{50.1} & \hn{40.9} & \hn{48.1} & \hn{52.7} & \hn{54.0} & \hn{23.7} & \hn{13.3} & \hn{52.8} & \hn{46.5} & \hn{38.4} & \hn{45.8} & \hn{35.9} & \hn{57.0} & \hn{40.0} & \hn{58.0} & \hn{46.8} & \hn{52.0} & \hn{13.8} & \hn{65.2} & \hn{33.4}
\\
& $P[\ge 3]$
& \hn{18.1} & \hn{37.4} & \hn{68.0} & \hn{90.6} & \hn{49.1} & \hn{62.3} & \hn{24.2} & \hn{24.6} & \hn{44.7} & \hn{43.5} & \hn{18.3} & \hn{11.9} & \hn{72.8} & \hn{85.8} & \hn{27.3} & \hn{24.0} & \hn{56.9} & \hn{36.1} & \hn{40.7} & \hn{26.8} & \hn{48.6} & \hn{25.4} & \hn{24.9} & \hn{31.2} & \hn{85.3} & \hn{11.7} & \hn{59.2} \\
\TokSep

\multirow{3}{*}{\href{https://huggingface.co/meta-llama/Llama-3.1-70B}{Llama-3.1-70B}}
& STRR
& \hn{9.3} & \hn{17.4} & \hn{0.0} & \hn{0.3} & \hn{8.1} & \hn{4.4} & \hn{22.3} & \hn{21.5} & \hn{14.3} & \hn{7.6} & \hn{27.0} & \hn{23.0} & \hn{4.7} & \hn{0.0} & \hn{19.8} & \hn{29.4} & \hn{2.7} & \hn{11.7} & \hn{23.3} & \hn{14.9} & \hn{10.8} & \hn{15.2} & \hn{28.8} & \hn{18.1} & \hn{0.0} & \hn{23.0} & \hn{5.2}
\\
& $P[=2]$
& \hn{55.7} & \hn{37.9} & \hn{0.6} & \hn{1.1} & \hn{30.4} & \hn{32.7} & \hn{47.9} & \hn{48.8} & \hn{38.9} & \hn{41.3} & \hn{50.9} & \hn{53.4} & \hn{22.7} & \hn{0.7} & \hn{50.3} & \hn{43.3} & \hn{27.7} & \hn{39.1} & \hn{35.8} & \hn{54.1} & \hn{41.2} & \hn{53.6} & \hn{52.1} & \hn{49.0} & \hn{0.7} & \hn{62.5} & \hn{23.9}
\\
& $P[\ge 3]$
& \hn{35.0} & \hn{44.8} & \hn{99.4} & \hn{98.6} & \hn{61.5} & \hn{62.9} & \hn{29.8} & \hn{29.6} & \hn{46.9} & \hn{51.1} & \hn{22.1} & \hn{23.7} & \hn{72.6} & \hn{99.3} & \hn{29.9} & \hn{27.3} & \hn{69.6} & \hn{49.2} & \hn{40.9} & \hn{31.0} & \hn{48.0} & \hn{31.1} & \hn{19.1} & \hn{32.9} & \hn{99.3} & \hn{14.5} & \hn{70.9} \\
\TokSep

\multirow{3}{*}{\href{https://huggingface.co/Qwen/Qwen3-32B}{Qwen3-32B}}
& STRR
& \hn{28.2} & \hn{17.2} & \hn{0.1} & \hn{0.9} & \hn{9.8} & \hn{3.7} & \hn{21.8} & \hn{21.2} & \hn{14.3} & \hn{7.0} & \hn{28.8} & \hn{23.9} & \hn{1.0} & \hn{0.4} & \hn{18.6} & \hn{28.9} & \hn{0.3} & \hn{11.3} & \hn{20.7} & \hn{14.2} & \hn{10.8} & \hn{15.3} & \hn{43.0} & \hn{17.2} & \hn{0.5} & \hn{23.7} & \hn{5.6}
\\
& $P[=2]$
& \hn{46.8} & \hn{37.8} & \hn{4.3} & \hn{0.8} & \hn{28.5} & \hn{31.5} & \hn{47.7} & \hn{48.4} & \hn{36.1} & \hn{41.1} & \hn{49.4} & \hn{53.8} & \hn{2.9} & \hn{1.1} & \hn{49.1} & \hn{43.0} & \hn{7.7} & \hn{38.4} & \hn{38.3} & \hn{54.0} & \hn{40.9} & \hn{53.3} & \hn{40.8} & \hn{48.8} & \hn{0.9} & \hn{63.5} & \hn{23.1}
\\
& $P[\ge 3]$
& \hn{25.0} & \hn{45.1} & \hn{95.6} & \hn{98.3} & \hn{61.7} & \hn{64.8} & \hn{30.5} & \hn{30.4} & \hn{49.6} & \hn{51.9} & \hn{21.8} & \hn{22.4} & \hn{96.1} & \hn{98.4} & \hn{32.3} & \hn{28.1} & \hn{92.0} & \hn{50.3} & \hn{41.0} & \hn{31.8} & \hn{48.3} & \hn{31.3} & \hn{16.2} & \hn{34.0} & \hn{98.6} & \hn{12.8} & \hn{71.3} \\
\TokSep

\multirow{3}{*}{\href{https://huggingface.co/google/gemma-3-27b-pt}{gemma-3-27b}}
& STRR
& \hn{14.2} & \hn{22.0} & \hn{28.8} & \hn{9.5} & \hn{13.9} & \hn{5.7} & \hn{33.1} & \hn{34.9} & \hn{19.0} & \hn{10.4} & \hn{43.8} & \hn{44.0} & \hn{4.4} & \hn{6.0} & \hn{25.6} & \hn{35.2} & \hn{34.1} & \hn{17.1} & \hn{29.3} & \hn{27.8} & \hn{14.4} & \hn{27.1} & \hn{66.0} & \hn{24.9} & \hn{2.2} & \hn{30.4} & \hn{9.6}
\\
& $P[=2]$
& \hn{62.7} & \hn{44.9} & \hn{51.5} & \hn{24.8} & \hn{47.1} & \hn{41.4} & \hn{48.0} & \hn{48.7} & \hn{50.3} & \hn{54.0} & \hn{45.9} & \hn{45.6} & \hn{22.1} & \hn{42.9} & \hn{53.7} & \hn{48.0} & \hn{51.6} & \hn{49.3} & \hn{33.1} & \hn{60.9} & \hn{44.8} & \hn{57.1} & \hn{31.2} & \hn{55.1} & \hn{30.6} & \hn{61.8} & \hn{39.5}
\\
& $P[\ge 3]$
& \hn{23.2} & \hn{33.1} & \hn{19.7} & \hn{65.8} & \hn{38.9} & \hn{52.8} & \hn{18.9} & \hn{16.3} & \hn{30.7} & \hn{35.5} & \hn{10.3} & \hn{10.4} & \hn{73.5} & \hn{51.1} & \hn{20.7} & \hn{16.7} & \hn{14.3} & \hn{33.6} & \hn{37.6} & \hn{11.3} & \hn{40.8} & \hn{15.7} & \hn{2.8} & \hn{19.9} & \hn{67.2} & \hn{7.8} & \hn{50.9} \\
\TokSep

\multirow{3}{*}{\href{https://huggingface.co/allenai/Olmo-3-1125-32B}{Olmo-3-1125-32B}}
& STRR
& \hn{0.9} & \hn{17.2} & \hn{0.0} & \hn{0.3} & \hn{3.4} & \hn{3.7} & \hn{21.8} & \hn{21.2} & \hn{14.2} & \hn{7.0} & \hn{27.0} & \hn{22.8} & \hn{1.0} & \hn{0.0} & \hn{18.5} & \hn{28.9} & \hn{0.2} & \hn{10.6} & \hn{20.7} & \hn{14.2} & \hn{9.9} & \hn{15.1} & \hn{8.2} & \hn{17.2} & \hn{0.0} & \hn{7.6} & \hn{2.5}
\\
& $P[=2]$
& \hn{8.5} & \hn{37.6} & \hn{0.6} & \hn{1.1} & \hn{16.4} & \hn{31.5} & \hn{47.7} & \hn{48.3} & \hn{36.1} & \hn{40.9} & \hn{50.1} & \hn{53.0} & \hn{2.8} & \hn{0.7} & \hn{47.9} & \hn{42.4} & \hn{2.6} & \hn{37.2} & \hn{37.9} & \hn{54.0} & \hn{39.7} & \hn{53.4} & \hn{25.2} & \hn{48.8} & \hn{0.7} & \hn{31.3} & \hn{12.8}
\\
& $P[\ge 3]$
& \hn{90.6} & \hn{45.3} & \hn{99.4} & \hn{98.6} & \hn{80.2} & \hn{64.8} & \hn{30.5} & \hn{30.5} & \hn{49.7} & \hn{52.1} & \hn{22.9} & \hn{24.3} & \hn{96.2} & \hn{99.3} & \hn{33.6} & \hn{28.7} & \hn{97.2} & \hn{52.2} & \hn{41.4} & \hn{31.8} & \hn{50.4} & \hn{31.4} & \hn{66.6} & \hn{34.0} & \hn{99.3} & \hn{61.1} & \hn{84.7} \\
\TokSep

\multirow{3}{*}{\href{https://huggingface.co/deepseek-ai/DeepSeek-V3.2}{DeepSeek-V3.2}}
& STRR
& \hn{9.5} & \hn{17.7} & \hn{1.9} & \hn{0.9} & \hn{9.9} & \hn{3.8} & \hn{23.3} & \hn{23.9} & \hn{13.5} & \hn{7.2} & \hn{27.6} & \hn{25.9} & \hn{3.1} & \hn{0.3} & \hn{19.2} & \hn{30.0} & \hn{1.2} & \hn{12.8} & \hn{23.3} & \hn{16.2} & \hn{10.9} & \hn{14.6} & \hn{35.2} & \hn{17.2} & \hn{0.3} & \hn{15.6} & \hn{4.5}
\\
& $P[=2]$
& \hn{57.2} & \hn{40.8} & \hn{30.6} & \hn{1.6} & \hn{31.5} & \hn{32.7} & \hn{47.4} & \hn{50.6} & \hn{42.0} & \hn{45.2} & \hn{51.9} & \hn{54.9} & \hn{14.2} & \hn{4.4} & \hn{51.6} & \hn{45.3} & \hn{17.5} & \hn{42.3} & \hn{35.6} & \hn{57.0} & \hn{40.9} & \hn{56.7} & \hn{46.0} & \hn{50.7} & \hn{3.0} & \hn{59.8} & \hn{26.4}
\\
& $P[\ge 3]$
& \hn{33.2} & \hn{41.5} & \hn{67.6} & \hn{97.5} & \hn{58.6} & \hn{63.5} & \hn{29.3} & \hn{25.6} & \hn{44.5} & \hn{47.6} & \hn{20.6} & \hn{19.2} & \hn{82.8} & \hn{95.3} & \hn{29.2} & \hn{24.7} & \hn{81.3} & \hn{44.8} & \hn{41.2} & \hn{26.8} & \hn{48.2} & \hn{28.7} & \hn{18.8} & \hn{32.1} & \hn{96.7} & \hn{24.5} & \hn{69.0} \\
\bottomrule
\end{tabular}%
}
\end{minipage}

\vspace{7pt}

\begin{minipage}{\textwidth}
\centering
\resizebox{\linewidth}{!}{%
\begin{tabular}{@{} T M *{26}{C} @{}}
\rowcolor{tableheader}
\toprule
Tokenizers & Metric
& \LangHead{Lithuanian (lit)}
& \LangHead{Malayalam (mal)}
& \LangHead{Marathi (mar)}
& \LangHead{Persian (fas)}
& \LangHead{Polish (pol)}
& \LangHead{Portuguese (por)}
& \LangHead{Punjabi (pan)}
& \LangHead{Russian (rus)}
& \LangHead{Serbian (srp)}
& \LangHead{Shona (sna)}
& \LangHead{Sindhi (snd)}
& \LangHead{Sinhala (sin)}
& \LangHead{Somali (som)}
& \LangHead{Spanish (spa)}
& \LangHead{Sundanese (sun)}
& \LangHead{Swedish (swe)}
& \LangHead{Tamil (tam)}
& \LangHead{Telugu (tel)}
& \LangHead{Thai (tha)}
& \LangHead{Turkish (tur)}
& \LangHead{Ukrainian (ukr)}
& \LangHead{Urdu (urd)}
& \LangHead{Vietnamese (vie)}
& \LangHead{Xhosa (xho)}
& \LangHead{Yoruba (yor)}
& \LangHead{Zulu (zul)}
\\
\midrule

\multirow{3}{*}{\href{https://platform.openai.com/docs/models/gpt-4}{GPT-4}}
& STRR
& \hn{4.4} & \hn{0.6} & \hn{0.0} & \hn{0.5} & \hn{9.7} & \hn{16.0} & \hn{0.5} & \hn{3.1} & \hn{3.2} & \hn{5.8} & \hn{0.7} & \hn{0.4} & \hn{11.2} & \hn{16.4} & \hn{9.9} & \hn{22.0} & \hn{0.0} & \hn{0.0} & \hn{0.1} & \hn{11.3} & \hn{1.5} & \hn{1.1} & \hn{8.9} & \hn{3.5} & \hn{23.9} & \hn{6.6} \\
& $P[=2]$
& \hn{26.5} & \hn{0.6} & \hn{1.3} & \hn{14.7} & \hn{29.8} & \hn{57.6} & \hn{0.5} & \hn{18.2} & \hn{18.3} & \hn{42.0} & \hn{11.6} & \hn{0.4} & \hn{28.8} & \hn{57.6} & \hn{51.2} & \hn{43.6} & \hn{0.2} & \hn{0.8} & \hn{8.3} & \hn{40.4} & \hn{12.4} & \hn{10.8} & \hn{52.8} & \hn{33.1} & \hn{42.6} & \hn{25.2} \\
& $P[\ge 3]$
& \hn{69.1} & \hn{98.8} & \hn{98.7} & \hn{84.9} & \hn{60.5} & \hn{26.4} & \hn{99.0} & \hn{78.7} & \hn{78.4} & \hn{52.3} & \hn{87.7} & \hn{99.1} & \hn{60.0} & \hn{26.0} & \hn{39.0} & \hn{34.4} & \hn{99.8} & \hn{99.2} & \hn{91.6} & \hn{48.3} & \hn{86.0} & \hn{88.1} & \hn{38.3} & \hn{63.5} & \hn{33.6} & \hn{68.2} \\
\TokSep

\multirow{3}{*}{\href{https://platform.openai.com/docs/models/gpt-5}{GPT-5}}
& STRR
& \hn{6.6} & \hn{1.8} & \hn{5.8} & \hn{18.0} & \hn{12.4} & \hn{22.6} & \hn{2.4} & \hn{10.7} & \hn{11.3} & \hn{9.1} & \hn{14.7} & \hn{1.5} & \hn{14.6} & \hn{21.8} & \hn{14.7} & \hn{30.5} & \hn{1.3} & \hn{1.7} & \hn{23.2} & \hn{15.6} & \hn{9.7} & \hn{16.7} & \hn{10.0} & \hn{6.9} & \hn{35.8} & \hn{9.6} \\
& $P[=2]$
& \hn{39.4} & \hn{17.8} & \hn{39.8} & \hn{56.4} & \hn{38.5} & \hn{61.7} & \hn{21.9} & \hn{44.5} & \hn{45.6} & \hn{54.4} & \hn{54.4} & \hn{19.5} & \hn{40.8} & \hn{62.7} & \hn{58.7} & \hn{50.9} & \hn{19.3} & \hn{18.3} & \hn{32.9} & \hn{50.8} & \hn{34.9} & \hn{51.8} & \hn{83.8} & \hn{53.6} & \hn{47.9} & \hn{41.5} \\
& $P[\ge 3]$
& \hn{54.0} & \hn{80.4} & \hn{54.4} & \hn{25.7} & \hn{49.1} & \hn{15.8} & \hn{75.8} & \hn{44.8} & \hn{43.1} & \hn{36.5} & \hn{30.9} & \hn{79.0} & \hn{44.6} & \hn{15.5} & \hn{26.6} & \hn{18.6} & \hn{79.4} & \hn{80.0} & \hn{43.9} & \hn{33.6} & \hn{55.4} & \hn{31.5} & \hn{6.1} & \hn{39.5} & \hn{16.3} & \hn{48.9} \\
\TokSep

\multirow{3}{*}{\href{https://huggingface.co/openai/gpt-oss-120b}{gpt-oss-120b}}
& STRR
& \hn{6.6} & \hn{1.8} & \hn{5.8} & \hn{18.0} & \hn{12.4} & \hn{22.6} & \hn{2.4} & \hn{10.7} & \hn{11.3} & \hn{9.1} & \hn{14.7} & \hn{1.5} & \hn{14.6} & \hn{21.8} & \hn{14.7} & \hn{30.5} & \hn{1.3} & \hn{1.7} & \hn{23.2} & \hn{15.6} & \hn{9.7} & \hn{16.7} & \hn{10.0} & \hn{6.9} & \hn{35.8} & \hn{9.6} \\
& $P[=2]$
& \hn{39.4} & \hn{17.8} & \hn{39.8} & \hn{56.4} & \hn{38.5} & \hn{61.7} & \hn{21.9} & \hn{44.5} & \hn{45.6} & \hn{54.4} & \hn{54.4} & \hn{19.5} & \hn{40.8} & \hn{62.7} & \hn{58.7} & \hn{50.9} & \hn{19.3} & \hn{18.3} & \hn{32.9} & \hn{50.8} & \hn{34.9} & \hn{51.8} & \hn{83.8} & \hn{53.6} & \hn{47.9} & \hn{41.5} \\
& $P[\ge 3]$
& \hn{54.0} & \hn{80.4} & \hn{54.4} & \hn{25.7} & \hn{49.1} & \hn{15.8} & \hn{75.8} & \hn{44.8} & \hn{43.1} & \hn{36.5} & \hn{30.9} & \hn{79.0} & \hn{44.6} & \hn{15.5} & \hn{26.6} & \hn{18.6} & \hn{79.4} & \hn{80.0} & \hn{43.9} & \hn{33.6} & \hn{55.4} & \hn{31.5} & \hn{6.1} & \hn{39.5} & \hn{16.3} & \hn{48.9} \\
\TokSep

\multirow{3}{*}{\href{https://huggingface.co/CohereLabs/aya-expanse-32b}{aya-expanse-32b}}
& STRR
& \hn{7.4} & \hn{0.6} & \hn{1.8} & \hn{25.9} & \hn{15.5} & \hn{29.0} & \hn{0.5} & \hn{15.1} & \hn{14.0} & \hn{10.2} & \hn{13.2} & \hn{0.4} & \hn{15.1} & \hn{25.4} & \hn{17.8} & \hn{29.3} & \hn{0.1} & \hn{0.0} & \hn{0.1} & \hn{18.9} & \hn{13.9} & \hn{14.2} & \hn{21.7} & \hn{5.1} & \hn{30.0} & \hn{7.4} \\
& $P[=2]$
& \hn{35.6} & \hn{0.6} & \hn{7.4} & \hn{55.7} & \hn{46.6} & \hn{58.6} & \hn{0.5} & \hn{53.3} & \hn{47.3} & \hn{49.0} & \hn{34.4} & \hn{0.4} & \hn{36.9} & \hn{62.1} & \hn{57.5} & \hn{44.8} & \hn{1.1} & \hn{0.8} & \hn{6.0} & \hn{56.3} & \hn{46.4} & \hn{34.9} & \hn{77.0} & \hn{41.3} & \hn{46.8} & \hn{33.7} \\
& $P[\ge 3]$
& \hn{57.0} & \hn{98.8} & \hn{90.9} & \hn{18.4} & \hn{37.9} & \hn{12.4} & \hn{99.0} & \hn{31.6} & \hn{38.7} & \hn{40.7} & \hn{52.4} & \hn{99.1} & \hn{48.0} & \hn{12.4} & \hn{24.8} & \hn{26.0} & \hn{98.8} & \hn{99.2} & \hn{93.9} & \hn{24.8} & \hn{39.7} & \hn{50.9} & \hn{1.3} & \hn{53.6} & \hn{23.2} & \hn{59.0} \\
\TokSep

\multirow{3}{*}{\href{https://huggingface.co/mistralai/Ministral-3-14B-Base-2512}{Ministral-3-14B}}
& STRR
& \hn{5.8} & \hn{0.7} & \hn{3.1} & \hn{17.2} & \hn{10.8} & \hn{17.6} & \hn{1.1} & \hn{9.6} & \hn{10.6} & \hn{6.8} & \hn{13.2} & \hn{0.4} & \hn{11.5} & \hn{17.0} & \hn{11.2} & \hn{25.2} & \hn{0.4} & \hn{1.0} & \hn{8.3} & \hn{13.5} & \hn{9.0} & \hn{13.3} & \hn{11.2} & \hn{3.8} & \hn{26.0} & \hn{5.9} \\
& $P[=2]$
& \hn{34.3} & \hn{7.8} & \hn{29.3} & \hn{57.6} & \hn{38.8} & \hn{58.3} & \hn{13.2} & \hn{43.8} & \hn{48.0} & \hn{43.9} & \hn{35.7} & \hn{0.0} & \hn{32.2} & \hn{60.4} & \hn{53.4} & \hn{49.0} & \hn{11.3} & \hn{11.1} & \hn{29.1} & \hn{48.2} & \hn{36.5} & \hn{50.7} & \hn{82.9} & \hn{34.4} & \hn{45.5} & \hn{26.7} \\
& $P[\ge 3]$
& \hn{60.0} & \hn{91.5} & \hn{67.6} & \hn{25.2} & \hn{50.4} & \hn{24.1} & \hn{85.6} & \hn{46.6} & \hn{41.4} & \hn{49.3} & \hn{51.2} & \hn{99.6} & \hn{56.2} & \hn{22.6} & \hn{35.4} & \hn{25.9} & \hn{88.3} & \hn{87.9} & \hn{62.6} & \hn{38.3} & \hn{54.5} & \hn{35.9} & \hn{5.9} & \hn{61.8} & \hn{28.5} & \hn{67.3} \\
\TokSep

\multirow{3}{*}{\href{https://huggingface.co/meta-llama/Llama-3.1-70B}{Llama-3.1-70B}}
& STRR
& \hn{4.9} & \hn{0.6} & \hn{0.8} & \hn{14.8} & \hn{10.2} & \hn{16.3} & \hn{0.5} & \hn{8.2} & \hn{8.6} & \hn{6.1} & \hn{10.1} & \hn{0.4} & \hn{11.2} & \hn{16.6} & \hn{10.5} & \hn{22.5} & \hn{0.0} & \hn{0.0} & \hn{11.4} & \hn{14.8} & \hn{9.2} & \hn{9.2} & \hn{9.7} & \hn{3.7} & \hn{25.0} & \hn{6.7} \\
& $P[=2]$
& \hn{27.0} & \hn{0.6} & \hn{19.4} & \hn{59.0} & \hn{30.7} & \hn{57.8} & \hn{0.5} & \hn{40.3} & \hn{38.2} & \hn{43.3} & \hn{33.6} & \hn{0.4} & \hn{29.8} & \hn{58.0} & \hn{52.7} & \hn{43.4} & \hn{0.2} & \hn{0.8} & \hn{35.5} & \hn{50.8} & \hn{34.7} & \hn{36.6} & \hn{85.7} & \hn{34.0} & \hn{44.7} & \hn{25.9} \\
& $P[\ge 3]$
& \hn{68.1} & \hn{98.8} & \hn{79.8} & \hn{26.2} & \hn{59.1} & \hn{25.9} & \hn{99.0} & \hn{51.6} & \hn{53.3} & \hn{50.7} & \hn{56.3} & \hn{99.1} & \hn{59.1} & \hn{25.4} & \hn{36.8} & \hn{34.1} & \hn{99.8} & \hn{99.2} & \hn{53.0} & \hn{34.5} & \hn{56.1} & \hn{54.2} & \hn{4.6} & \hn{62.3} & \hn{30.3} & \hn{67.4} \\
\TokSep

\multirow{3}{*}{\href{https://huggingface.co/Qwen/Qwen3-32B}{Qwen3-32B}}
& STRR
& \hn{4.7} & \hn{0.8} & \hn{0.0} & \hn{13.6} & \hn{10.7} & \hn{16.5} & \hn{1.0} & \hn{10.1} & \hn{9.2} & \hn{5.9} & \hn{13.9} & \hn{0.9} & \hn{11.2} & \hn{16.6} & \hn{10.0} & \hn{22.1} & \hn{0.2} & \hn{0.5} & \hn{18.0} & \hn{12.9} & \hn{7.3} & \hn{10.8} & \hn{11.5} & \hn{3.5} & \hn{24.2} & \hn{6.6} \\
& $P[=2]$
& \hn{27.7} & \hn{1.1} & \hn{3.9} & \hn{41.0} & \hn{33.9} & \hn{57.6} & \hn{0.8} & \hn{38.9} & \hn{34.1} & \hn{41.9} & \hn{37.0} & \hn{3.1} & \hn{28.8} & \hn{58.0} & \hn{51.2} & \hn{44.6} & \hn{0.9} & \hn{1.0} & \hn{25.3} & \hn{45.0} & \hn{22.2} & \hn{29.8} & \hn{78.4} & \hn{33.2} & \hn{45.8} & \hn{25.2} \\
& $P[\ge 3]$
& \hn{67.6} & \hn{98.1} & \hn{96.1} & \hn{45.3} & \hn{55.4} & \hn{25.9} & \hn{98.2} & \hn{51.1} & \hn{56.7} & \hn{52.3} & \hn{49.1} & \hn{96.0} & \hn{60.0} & \hn{25.4} & \hn{38.9} & \hn{33.3} & \hn{98.9} & \hn{98.5} & \hn{56.7} & \hn{42.1} & \hn{70.5} & \hn{59.4} & \hn{10.0} & \hn{63.4} & \hn{30.0} & \hn{68.2} \\
\TokSep

\multirow{3}{*}{\href{https://huggingface.co/google/gemma-3-27b-pt}{gemma-3-27b}}
& STRR
& \hn{7.9} & \hn{3.2} & \hn{22.4} & \hn{20.2} & \hn{14.1} & \hn{27.6} & \hn{1.9} & \hn{14.6} & \hn{13.1} & \hn{9.3} & \hn{13.2} & \hn{2.5} & \hn{15.3} & \hn{26.9} & \hn{18.1} & \hn{32.2} & \hn{10.1} & \hn{3.5} & \hn{40.9} & \hn{17.1} & \hn{11.9} & \hn{19.2} & \hn{18.0} & \hn{5.6} & \hn{29.9} & \hn{7.7} \\
& $P[=2]$
& \hn{39.6} & \hn{32.4} & \hn{53.0} & \hn{58.3} & \hn{42.2} & \hn{59.3} & \hn{17.4} & \hn{56.5} & \hn{50.6} & \hn{49.1} & \hn{49.4} & \hn{27.3} & \hn{38.2} & \hn{60.7} & \hn{57.4} & \hn{48.7} & \hn{48.6} & \hn{37.0} & \hn{34.8} & \hn{55.1} & \hn{45.9} & \hn{57.0} & \hn{79.2} & \hn{41.4} & \hn{47.0} & \hn{33.4} \\
& $P[\ge 3]$
& \hn{52.5} & \hn{64.4} & \hn{24.7} & \hn{21.5} & \hn{43.7} & \hn{13.0} & \hn{80.7} & \hn{28.9} & \hn{36.4} & \hn{41.6} & \hn{37.5} & \hn{70.2} & \hn{46.5} & \hn{12.4} & \hn{24.6} & \hn{19.1} & \hn{41.3} & \hn{59.5} & \hn{24.3} & \hn{27.8} & \hn{42.2} & \hn{23.8} & \hn{2.8} & \hn{53.0} & \hn{23.1} & \hn{59.0} \\
\TokSep

\multirow{3}{*}{\href{https://huggingface.co/allenai/Olmo-3-1125-32B}{Olmo-3-1125-32B}}
& STRR
& \hn{4.4} & \hn{0.6} & \hn{0.0} & \hn{0.5} & \hn{9.7} & \hn{16.0} & \hn{0.5} & \hn{3.1} & \hn{3.2} & \hn{5.8} & \hn{0.7} & \hn{0.4} & \hn{11.2} & \hn{16.4} & \hn{9.9} & \hn{22.0} & \hn{0.0} & \hn{0.0} & \hn{0.1} & \hn{11.3} & \hn{1.5} & \hn{1.1} & \hn{8.9} & \hn{3.5} & \hn{23.9} & \hn{6.6} \\
& $P[=2]$
& \hn{26.5} & \hn{0.6} & \hn{1.3} & \hn{14.7} & \hn{29.8} & \hn{57.6} & \hn{0.5} & \hn{18.2} & \hn{18.3} & \hn{42.0} & \hn{11.6} & \hn{0.4} & \hn{28.8} & \hn{57.6} & \hn{51.2} & \hn{43.6} & \hn{0.2} & \hn{0.8} & \hn{5.8} & \hn{40.4} & \hn{12.4} & \hn{10.8} & \hn{52.8} & \hn{33.0} & \hn{42.6} & \hn{25.2} \\
& $P[\ge 3]$
& \hn{69.1} & \hn{98.8} & \hn{98.7} & \hn{84.9} & \hn{60.5} & \hn{26.4} & \hn{99.0} & \hn{78.7} & \hn{78.4} & \hn{52.3} & \hn{87.7} & \hn{99.1} & \hn{60.0} & \hn{26.0} & \hn{39.0} & \hn{34.4} & \hn{99.8} & \hn{99.2} & \hn{94.1} & \hn{48.3} & \hn{86.0} & \hn{88.1} & \hn{38.3} & \hn{63.6} & \hn{33.6} & \hn{68.2} \\
\TokSep

\multirow{3}{*}{\href{https://huggingface.co/deepseek-ai/DeepSeek-V3.2}{DeepSeek-V3.2}}
& STRR
& \hn{5.2} & \hn{0.5} & \hn{1.0} & \hn{12.0} & \hn{10.6} & \hn{14.0} & \hn{0.5} & \hn{8.9} & \hn{8.8} & \hn{5.7} & \hn{8.6} & \hn{0.9} & \hn{11.3} & \hn{13.1} & \hn{10.4} & \hn{23.2} & \hn{0.3} & \hn{0.2} & \hn{32.6} & \hn{11.2} & \hn{7.6} & \hn{6.9} & \hn{9.7} & \hn{3.5} & \hn{25.1} & \hn{5.7} \\
& $P[=2]$
& \hn{29.1} & \hn{2.0} & \hn{12.8} & \hn{56.8} & \hn{37.0} & \hn{60.3} & \hn{3.5} & \hn{41.6} & \hn{43.5} & \hn{43.5} & \hn{33.2} & \hn{3.7} & \hn{31.1} & \hn{60.9} & \hn{53.6} & \hn{48.6} & \hn{5.1} & \hn{2.7} & \hn{34.6} & \hn{40.5} & \hn{30.7} & \hn{41.5} & \hn{68.4} & \hn{34.6} & \hn{44.0} & \hn{27.8} \\
& $P[\ge 3]$
& \hn{65.7} & \hn{97.5} & \hn{86.1} & \hn{31.1} & \hn{52.3} & \hn{25.7} & \hn{96.0} & \hn{49.5} & \hn{47.7} & \hn{50.9} & \hn{58.2} & \hn{95.5} & \hn{57.6} & \hn{26.0} & \hn{36.0} & \hn{28.2} & \hn{94.6} & \hn{97.1} & \hn{32.7} & \hn{48.3} & \hn{61.7} & \hn{51.5} & \hn{21.9} & \hn{61.9} & \hn{30.9} & \hn{66.4} \\
\bottomrule
\end{tabular}%
}
\end{minipage}

\label{tab:tokenlen_3metric_matrix_split}
\end{table*}



\begin{figure*}[t]
    \centering
    \includegraphics[width=\linewidth,height=7cm,keepaspectratio]{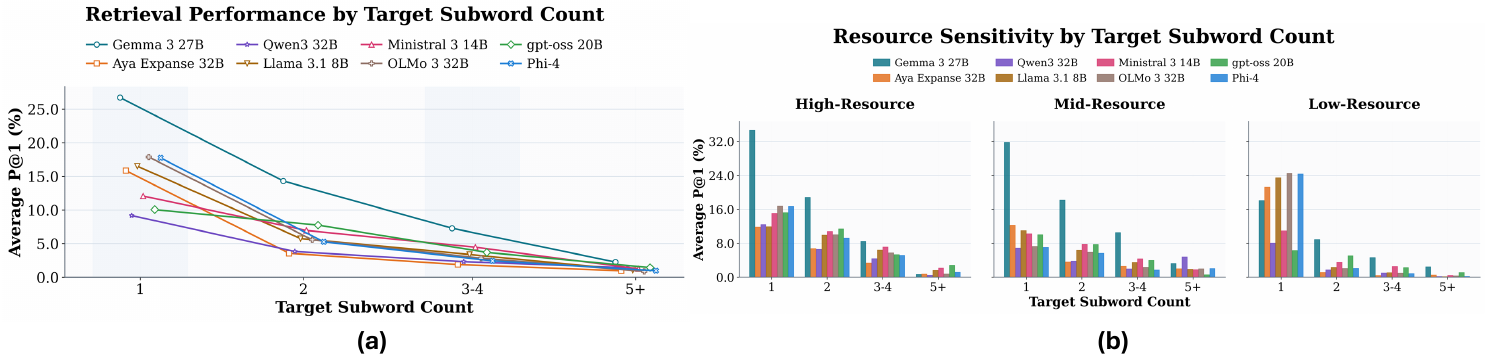}
    \caption{\textbf{Subword fragmentation is strongly associated with degraded multilingual lexical retrieval.} (a) Average P@1 across eight representative models as a function of target subword count (`1', `2', `3--4', `5+'). Retrieval performance generally decreases as the target requires more subword pieces, indicating that lexical grounding becomes progressively more difficult under greater compositional load. This mirrors the MRR analysis in Figure~\ref{fig:operations-regimes-main} while showing that the same effect is also visible in top-1 retrieval accuracy. (b) The same analysis stratified by language resource class (`High', `Mid', `Low'). The same trend is observed in every stratum, with the largest degradation typically appearing in lower-resource languages. 
    }
    \label{fig:operations-regimes-appendix}
\end{figure*}

\begin{figure*}[t]
    \centering
    \includegraphics[width=0.80\linewidth,height=9cm,keepaspectratio]{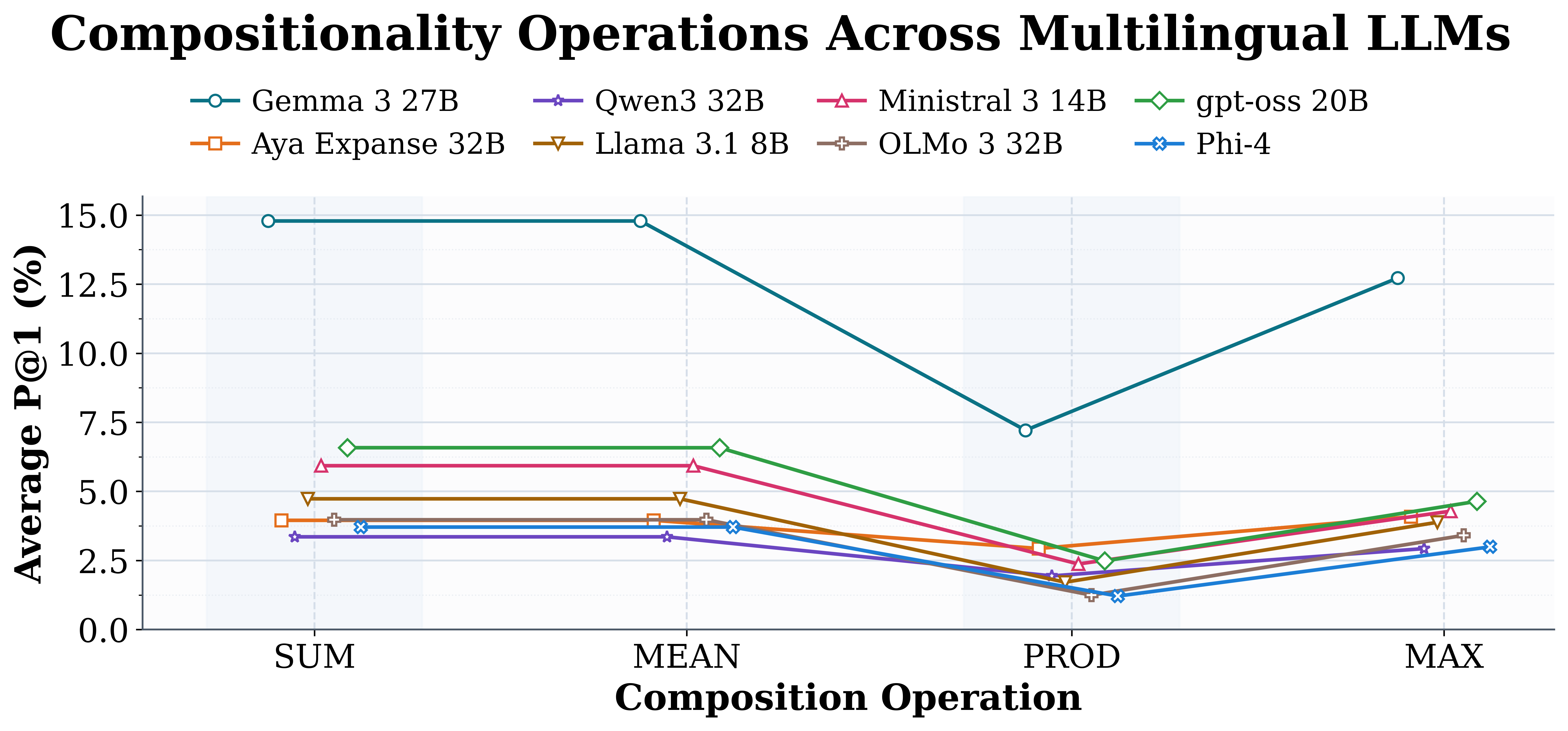}
    \caption{Composition-operation sensitivity across multilingual LLM embeddings, measured by average P@1 over 53 evaluation languages. The ranking largely mirrors the MRR results: \textsc{sum} is slightly stronger in the main MRR analysis~(Figure~\ref{fig:compositionality-ops-main}), while \textsc{mean} remains very close at top rank. The additive operators consistently outperform the non-additive ones, with \textsc{prod} the weakest choice and \textsc{max} typically below \textsc{sum} and \textsc{mean}. The agreement between P@1 and MRR suggests that the preference for additive composition, especially \textsc{sum} for model-native initialization, is robust across both top-rank and full-ranking evaluations.}
    \label{fig:compositionality-ops-appendix}
\end{figure*}

\begin{figure*}[t]
    \centering
    \includegraphics[scale = 0.71]{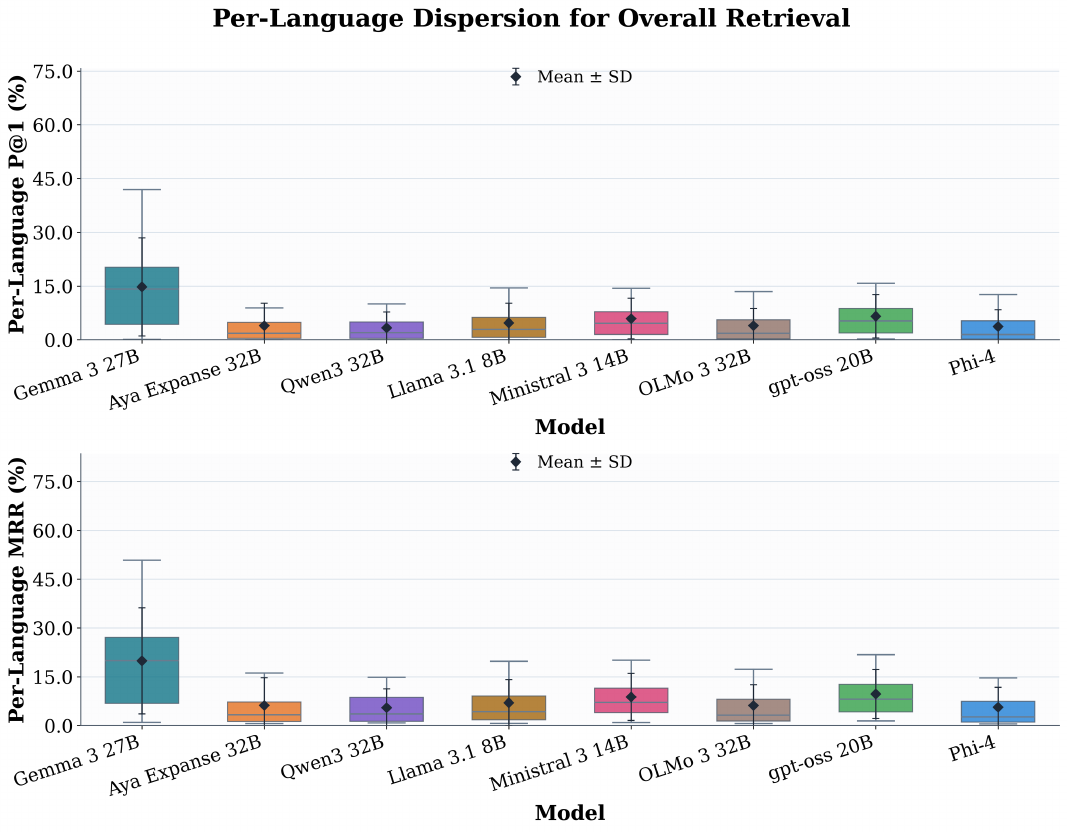}
    \caption{\textbf{Average retrieval performance can mask substantial cross-lingual variation.} Boxplots summarize the distribution of language-level retrieval scores over the 53 languages for each model, with diamonds and error bars indicating the mean and one standard deviation. The top panel reports P@1 and the bottom panel reports MRR. Although all models exhibit cross-lingual dispersion, the magnitude of that dispersion varies substantially across architectures, showing that multilingual consistency is a distinct and consequential axis of evaluation. In particular, models with similar aggregate performance can differ markedly in how evenly that performance is distributed across languages, making dispersion informative for assessing multilingual robustness and parity. 
    }
    \label{fig:language-dispersion-appendix}
\end{figure*}

\begin{figure*}[t]
\centering
\captionsetup[subfigure]{font=small, justification=centering, singlelinecheck=false}

\begin{subfigure}[t]{0.48\textwidth}
\centering
\begin{tikzpicture}
\begin{axis}[
    width=\linewidth,
    height=6.1cm,
    xlabel={Average words/s},
    ylabel={IP Mean},
    xmin=7.66, xmax=8.02,
    ymin=0.718, ymax=0.7615,
    xtick={7.7,7.8,7.9,8.0},
    xticklabels={7.7,7.8,7.9,8.0},
    ytick={0.72,0.73,0.74,0.75,0.76},
    grid=both,
    major grid style={draw=gray!25},
    minor grid style={draw=gray!12},
    tick label style={font=\small},
    label style={font=\small},
    axis line style={draw=black!70},
    tick style={draw=black!70},
    clip=false,
    legend to name=gemmacptlegend,
    legend columns=4,
    legend style={
        draw=none,
        fill=none,
        font=\scriptsize,
        column sep=1.2em
    }
]
\addplot[
    only marks,
    mark=*,
    mark size=2.8pt,
    color=black
] coordinates {(7.70,0.721)};
\addlegendentry{Gemma 4B}

\addplot[
    only marks,
    mark=triangle*,
    mark size=3.0pt,
    color=black
] coordinates {(7.80,0.746)};
\addlegendentry{+ CPT}

\addplot[
    only marks,
    mark=square*,
    mark size=2.8pt,
    color=black
] coordinates {(7.95,0.759)};
\addlegendentry{+ CPT + \textsc{LIFT}-3K}

\addplot[
    only marks,
    mark=diamond*,
    mark size=3.0pt,
    color=black
] coordinates {(7.75,0.754)};
\addlegendentry{+ CPT + \textsc{LIFT}-5K}
\end{axis}
\end{tikzpicture}
\caption{Fairness-quality tradeoff.}
\end{subfigure}
\hfill
\begin{subfigure}[t]{0.48\textwidth}
\centering
\begin{tikzpicture}
\begin{axis}[
    width=\linewidth,
    height=6.1cm,
    xlabel={Average words/s},
    ylabel={Average chrF},
    xmin=7.66, xmax=8.02,
    ymin=36.0, ymax=40.45,
    xtick={7.7,7.8,7.9,8.0},
    xticklabels={7.7,7.8,7.9,8.0},
    ytick={36,37,38,39,40},
    grid=both,
    major grid style={draw=gray!25},
    minor grid style={draw=gray!12},
    tick label style={font=\small},
    label style={font=\small},
    axis line style={draw=black!70},
    tick style={draw=black!70},
    clip=false
]
\addplot[
    only marks,
    mark=*,
    mark size=2.8pt,
    color=black
] coordinates {(7.70,36.3)};

\addplot[
    only marks,
    mark=triangle*,
    mark size=3.0pt,
    color=black
] coordinates {(7.80,39.3)};

\addplot[
    only marks,
    mark=square*,
    mark size=2.8pt,
    color=black
] coordinates {(7.95,40.1)};

\addplot[
    only marks,
    mark=diamond*,
    mark size=3.0pt,
    color=black
] coordinates {(7.75,39.7)};
\end{axis}
\end{tikzpicture}
\caption{Translation-quality tradeoff.}
\end{subfigure}

\vspace{1mm}

\ref{gemmacptlegend}

\vspace{1mm}

\caption{\textbf{Quality-efficiency tradeoffs in the Gemma-3 4B CPT comparison.} The two panels place the original Gemma-3 4B and the three Gemma-3 4B CPT variants on a shared average decoding-efficiency axis. The CPT control uses the same tokenizer as the original Gemma-3 4B, so its movement reflects weight adaptation alone; the \textsc{LIFT} variants add tokenizer modification on top of continued pretraining. Continued pretraining improves both parity and translation quality, and \textsc{LIFT}-3K extends this frontier further while retaining most of the efficiency of CPT alone. By contrast, \textsc{LIFT}-5K yields smaller additional quality gains while incurring a somewhat larger efficiency cost.}
\label{fig:quality-efficiency-tradeoff}
\end{figure*}
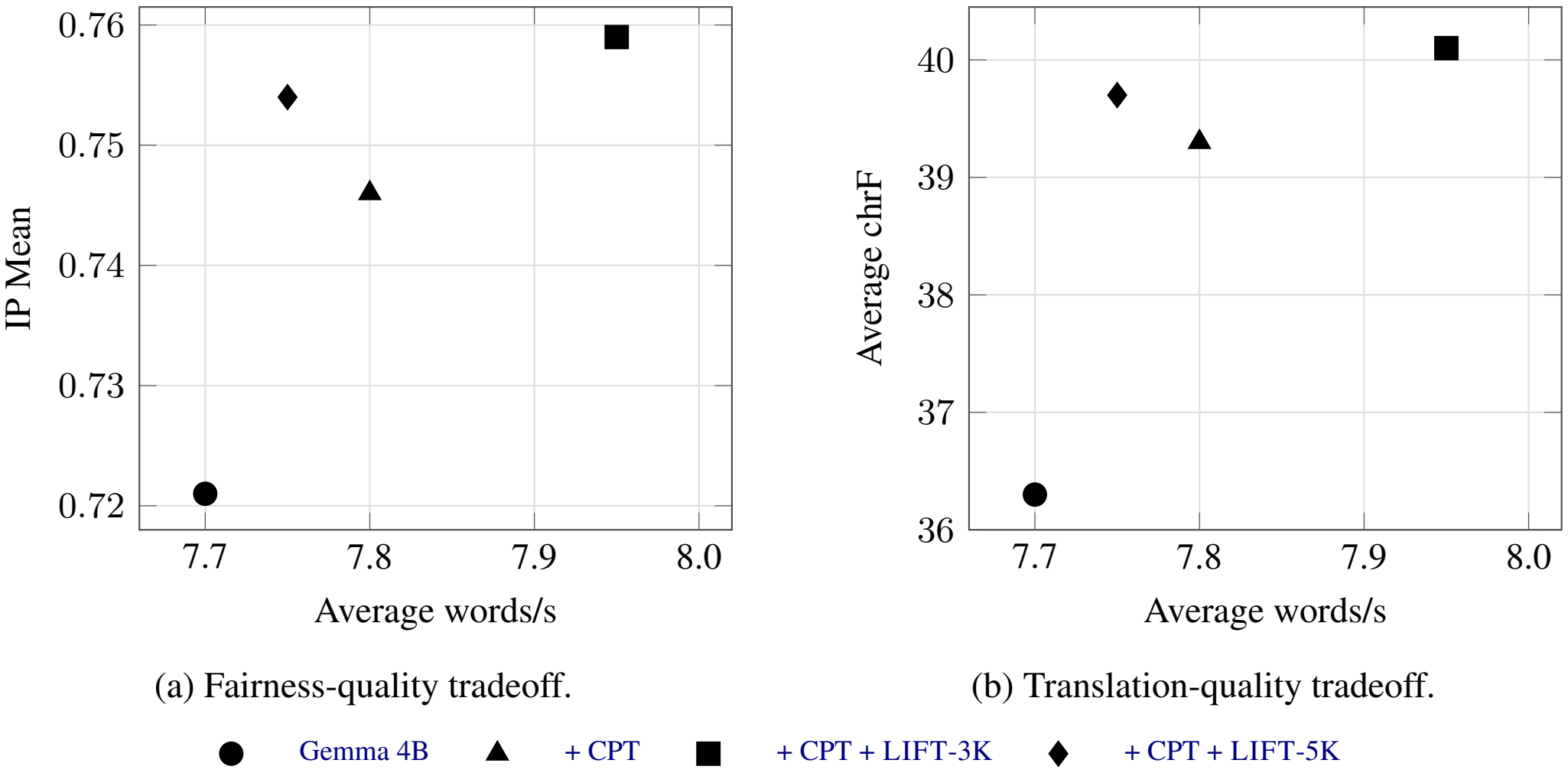

\begin{figure*}[t]
    \centering
    \includegraphics[scale = 0.53]{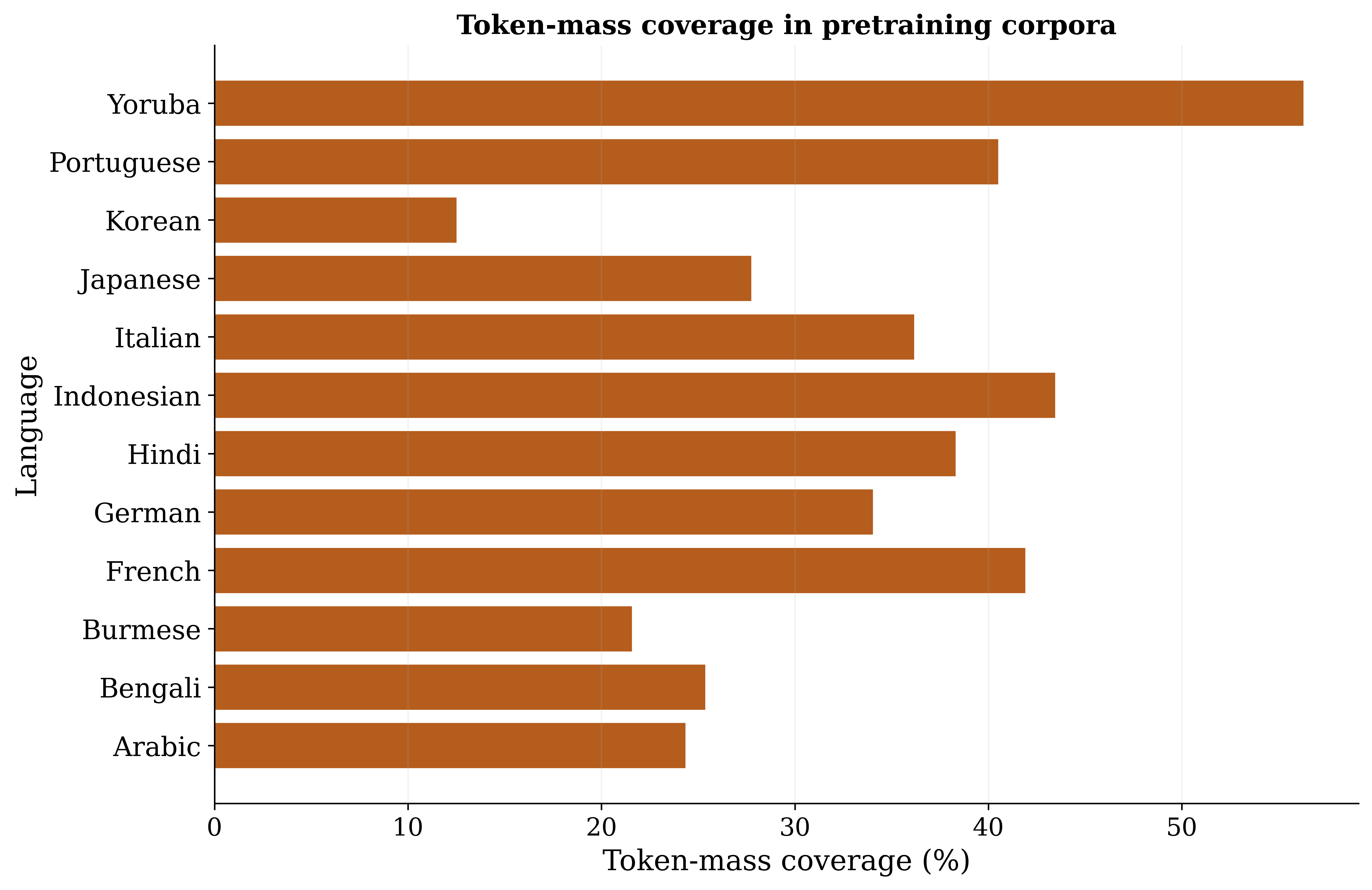}
    \caption{\textbf{Token-mass coverage of the 1K translation lexicons across the 12 training-evaluation languages.} For each language, we report the fraction of running corpus token mass in the pretraining data accounted for by the corresponding 1K translation lexicon. Together with Figure~\ref{fig:overlap-heatmap-summary-main}, the results show that these lexicons are not only well represented among high-frequency vocabulary types, but also cover a substantial portion of the token mass in pretraining corpora. However, token-mass coverage exhibits greater cross-language variation than type-level overlap, showing that strong lexical overlap does not imply uniform concentration in running text.}
    \label{fig:tokenmass-appendix}
\end{figure*}

\begin{table*}[!htbp]
\centering
\footnotesize
\setlength{\tabcolsep}{3.5pt}
\renewcommand{\arraystretch}{1.05}
\resizebox{\textwidth}{!}{%
\begin{tabular}{lllll}
\toprule
\textbf{Short Name} & \textbf{Model Name} & \textbf{Training Stage} & \textbf{License} & \textbf{Hugging Face Model ID} \\
\midrule
Aya 32B 
& Aya Expanse 32B 
& Pretrained + post-trained 
& CC-BY-NC + AUP 
& \href{https://huggingface.co/CohereLabs/aya-expanse-32b}{\texttt{CohereLabs/aya-expanse-32b}} \\

Gemma 27B 
& Gemma 3 27B PT 
& Base / pre-trained 
& Gemma Terms 
& \href{https://huggingface.co/google/gemma-3-27b-pt}{\texttt{google/gemma-3-27b-pt}} \\

gpt-oss 20B 
& GPT-OSS 20B 
& Reasoning-oriented 
& Apache 2.0 
& \href{https://huggingface.co/openai/gpt-oss-20b}{\texttt{openai/gpt-oss-20b}} \\

Llama 3.1 8B 
& Llama 3.1 8B 
& Base / pre-trained 
& Llama 3.1 Community 
& \href{https://huggingface.co/meta-llama/Llama-3.1-8B}{\texttt{meta-llama/Llama-3.1-8B}} \\

Ministral 14B 
& Ministral 3 14B Base 2512 
& Base / pre-trained 
& Apache 2.0 
& \href{https://huggingface.co/mistralai/Ministral-3-14B-Base-2512}{\texttt{mistralai/Ministral-3-14B-Base-2512}} \\

OLMo 32B 
& OLMo 3 1125 32B 
& Base / pre-trained 
& Apache 2.0 
& \href{https://huggingface.co/allenai/Olmo-3-1125-32B}{\texttt{allenai/Olmo-3-1125-32B}} \\

Phi-4 
& Phi-4 
& Pretrained + safety post-trained 
& MIT 
& \href{https://huggingface.co/microsoft/phi-4}{\texttt{microsoft/phi-4}} \\

Qwen3 32B 
& Qwen3 32B 
& Pretraining + post-training 
& Apache 2.0 
& \href{https://huggingface.co/Qwen/Qwen3-32B}{\texttt{Qwen/Qwen3-32B}} \\
\bottomrule
\end{tabular}%
}
\caption{\footnotesize Short display names used in the plots, together with the corresponding full model names, training stage, license label, and Hugging Face model identifiers. GPT-4 and GPT-5 refer to tokenizer-only baselines obtained through the \texttt{tiktoken} library. License labels are reported according to the corresponding model cards or license files and should be interpreted as concise identifiers rather than substitutes for the full license terms. For readability, the heatmaps and related plots use shortened display names (e.g., \textit{Gemma 27B}, \textit{Qwen3 32B}, \textit{OLMo 32B}) rather than raw repository strings.}
\label{tab:model-details}
\end{table*}

\begin{table*}[t]
\centering
\small
\setlength{\tabcolsep}{4.0pt}
\renewcommand{\arraystretch}{0.92}
\providecommand{\PerLanguageColWidth}{2.8cm}
\label{tab:downstream-eval-per-language}
\resizebox{8.5cm}{!}{%
\begin{tabular}{>{\raggedright\arraybackslash}p{\PerLanguageColWidth}cccc}
\toprule
\textbf{Language} & \shortstack{\textbf{QA (\%)}$\uparrow$} & \shortstack{\textbf{chrF}$\uparrow$\\\textbf{E$\rightarrow$X}} & \shortstack{\textbf{chrF}$\uparrow$\\\textbf{X$\rightarrow$E}} & \shortstack{\textbf{Avg.}$\uparrow$\\\textbf{chrF}} \\
\midrule
\rowcolor{SectionGray}\multicolumn{5}{l}{\textbf{Gemma 4B + CPT + \includegraphics[height=0.32cm]{figures/icons/LIFT.png}\,\textsc{LIFT}-3K}} \\
Arabic & 49.7 & 34.8 & 43.0 & 38.9 \\
Bengali & 49.1 & 32.9 & 41.8 & 37.4 \\
Burmese & 47.6 & 28.4 & 39.2 & 33.8 \\
French & 51.2 & 40.6 & 49.8 & 45.2 \\
German & 50.6 & 39.8 & 48.7 & 44.3 \\
Hindi & 49.5 & 35.1 & 43.6 & 39.4 \\
Indonesian & 49.4 & 37.4 & 45.5 & 41.5 \\
Italian & 50.8 & 41.0 & 48.9 & 45.0 \\
Japanese & 48.6 & 33.7 & 42.0 & 37.9 \\
Korean & 48.9 & 34.9 & 43.4 & 39.2 \\
Portuguese & 50.3 & 40.2 & 48.1 & 44.2 \\
Yoruba & 41.1 & 33.2 & 35.2 & 34.2 \\
\cmidrule(lr){1-5}
\textbf{Mean} & \textbf{48.9} & \textbf{36.0} & \textbf{44.1} & \textbf{40.1} \\
\bottomrule
\end{tabular}%
}
\caption{\textbf{Per-language results for Gemma 4B + CPT + \textsc{LIFT}-3K.} CPT denotes continued pretraining, and QA is reported as percentages. Improvements are broadly distributed across languages rather than concentrated in a small subset, with particularly strong gains for several script-diverse and tokenizer-sensitive languages.}
\end{table*}

\begin{table*}[t]
\centering
\small
\setlength{\tabcolsep}{3.0pt}
\renewcommand{\arraystretch}{0.90}
\providecommand{\DownstreamModelColWidth}{5.0cm}
\label{tab:delta-vs-gemma}
\resizebox{13cm}{!}{%
\begin{tabular}{>{\raggedright\arraybackslash}p{\DownstreamModelColWidth}cccccccc}
\toprule
& \multicolumn{5}{c}{\textbf{Quality}} & \multicolumn{3}{c}{\textbf{Efficiency}} \\
\cmidrule(lr){2-6}\cmidrule(lr){7-9}
\textbf{Model} & \shortstack{\textbf{$\Delta$IP}\\\textbf{(pp)}$\uparrow$} & \shortstack{\textbf{$\Delta$QA}\\\textbf{(pp)}$\uparrow$} & \shortstack{\textbf{$\Delta$chrF}$\uparrow$\\\textbf{E$\rightarrow$X}} & \shortstack{\textbf{$\Delta$chrF}$\uparrow$\\\textbf{X$\rightarrow$E}} & \shortstack{\textbf{$\Delta$Avg.}$\uparrow$\\\textbf{chrF}} & \shortstack{\textbf{$\Delta$tok/s}$\uparrow$\\\textbf{E$\rightarrow$X}} & \shortstack{\textbf{$\Delta$tok/s}$\uparrow$\\\textbf{X$\rightarrow$E}} & \shortstack{\textbf{$\Delta$Avg.}$\uparrow$\\\textbf{words/s}} \\
\midrule
\rowcolor{SectionGray}\multicolumn{9}{l}{\textit{\textbf{Gemma 4B CPT variants vs. original Gemma 4B}}} \\
\rowcolor{TableGray}\includegraphics[height=0.32cm]{figures/icons/gemini.png}\,\hspace{0.18em}Gemma 4B + CPT & +2.5 & +2.0 & +3.5 & +2.5 & +3.0 & \textbf{-0.1} & \textbf{-0.1} & +0.10 \\
\rowcolor{TableGray}\includegraphics[height=0.32cm]{figures/icons/gemini.png}\,\hspace{0.18em}Gemma 4B + CPT + \includegraphics[height=0.32cm]{figures/icons/LIFT.png}\,\textsc{LIFT}-3K & \textbf{+3.8} & \textbf{+2.8} & \textbf{+4.3} & \textbf{+3.2} & \textbf{+3.8} & -0.4 & -0.4 & \textbf{+0.25} \\
\rowcolor{TableGray}\includegraphics[height=0.32cm]{figures/icons/gemini.png}\,\hspace{0.18em}Gemma 4B + CPT + \includegraphics[height=0.32cm]{figures/icons/LIFT.png}\,\textsc{LIFT}-5K & +3.3 & +2.5 & +4.0 & +2.7 & +3.4 & -0.7 & -0.7 & +0.05 \\
\bottomrule
\end{tabular}%
}
\caption{\textbf{Change relative to the original Gemma 4B.} Positive values indicate improvement; negative values indicate slowdown. CPT denotes continued pretraining, and QA and IP are reported in percentage points. All three Gemma 4B CPT variants improve parity, QA, and translation quality over the original model, showing that multilingual continued pretraining is beneficial even before tokenizer modification. The largest quality gains are achieved by \textsc{LIFT}-3K, while the CPT-only control incurs the smallest efficiency cost. The CPT control uses the same tokenizer, vocabulary, and architecture as the original Gemma 4B, so any changes in QA, translation quality, or information parity reflect weight adaptation rather than tokenization changes. In particular, continued pretraining can alter generation quality, sequence length, and stopping behavior even when segmentation is unchanged. Accordingly, the CPT row isolates the effect of multilingual weight adaptation, while the \textsc{LIFT} rows measure the additional effect of tokenizer modification on top of the same continued-pretraining recipe. Boldface marks the strongest Gemma 4B CPT variant in each column.}
\end{table*}

\begin{table*}[t]
\centering
\small
\setlength{\tabcolsep}{4.0pt}
\renewcommand{\arraystretch}{1.0}
\caption{\textbf{FLORES+ resource-class breakdown across metrics.} Lower is better for all reported metrics. We report average corpus token count in thousands of tokens (CTC (K)), token premium relative to English derived from CTC (TP), tokenizer fairness Gini over language-level CTC (TFG), and maximum CTC-based token premium (MTP), each computed within the corresponding resource class. TP uses the English-relative definition from the main analysis, TFG is the Gini coefficient over language-level CTC within a resource class, and MTP is the maximum non-English CTC-based token premium within that resource class. The \textit{Greedy} variants are reported as an unconstrained large-vocabulary reference and are therefore excluded from best-value highlighting; \textit{LIFT-$k$} denotes our maximin MILP-based vocabulary injection with budget $k$. Best displayed values among non-Greedy systems in each column are boldfaced. Across Gemma-3, Aya-Expanse, and Qwen3, \textsc{LIFT} most consistently improves the more fragmented mid- and low-resource groups, especially by reducing TP, TFG, and MTP under larger budgets. The gains are not uniformly monotonic for every metric or resource class, but the result shows that budgeted learner-grounded injection can reduce worst-case and fairness-sensitive tokenization disparities without resorting to full Greedy expansion.}
\resizebox{\textwidth}{!}{%
\begin{tabular}{>{\raggedright\arraybackslash}p{4.58cm}cccccccccccc}
\toprule
& \multicolumn{12}{c}{\includegraphics[height=0.32cm]{figures/icons/oldi.png}\,\hspace{0.18em}\textbf{FLORES+}} \\
\cmidrule(lr){2-13}
& \multicolumn{3}{c}{\textbf{CTC (K)}$\downarrow$} & \multicolumn{3}{c}{\textbf{TP}$\downarrow$} & \multicolumn{3}{c}{\textbf{TFG}$\downarrow$} & \multicolumn{3}{c}{\textbf{MTP}$\downarrow$} \\
\cmidrule(lr){2-4}\cmidrule(lr){5-7}\cmidrule(lr){8-10}\cmidrule(lr){11-13}
\textbf{Tokenizer} & \textbf{High} & \textbf{Mid} & \textbf{Low} & \textbf{High} & \textbf{Mid} & \textbf{Low} & \textbf{High} & \textbf{Mid} & \textbf{Low} & \textbf{High} & \textbf{Mid} & \textbf{Low} \\
\midrule
\rowcolor{SectionGray}\multicolumn{13}{l}{\textit{\textbf{Base tokenizers}}} \\
\includegraphics[height=0.32cm]{figures/icons/gemini.png}\,\hspace{0.18em}Gemma-3 & \textbf{73.0} & \textbf{83.2} & 100.2 & \textbf{0.402} & 0.570 & 0.891 & \textbf{0.060} & 0.089 & 0.080 & 0.679 & 1.176 & 1.402 \\
\includegraphics[height=0.32cm]{figures/icons/OpenAI.png}\,\hspace{0.18em}GPT-OSS & 75.1 & 88.6 & \textbf{96.3} & 0.462 & 0.690 & 0.838 & 0.074 & \textbf{0.078} & 0.108 & 0.788 & 1.129 & 2.170 \\
\includegraphics[height=0.32cm]{figures/icons/cohere.png}\,\hspace{0.18em}Aya-Expanse & 78.7 & 139.9 & 207.6 & 0.527 & 1.655 & 2.940 & 0.149 & 0.320 & 0.363 & 2.235 & 5.382 & 8.113 \\
\includegraphics[height=0.32cm]{figures/icons/qwen.png}\,\hspace{0.18em}Qwen3 & 95.5 & 155.1 & 202.4 & 0.825 & 1.880 & 2.758 & 0.155 & 0.258 & 0.320 & 3.430 & 5.106 & 7.931 \\
\includegraphics[height=0.32cm]{figures/icons/AI2.png}\,\hspace{0.18em}OLMo-3 & 110.3 & 183.2 & 232.8 & 1.154 & 2.457 & 3.394 & 0.193 & 0.280 & 0.365 & 3.775 & 6.629 & 10.637 \\
\includegraphics[height=0.32cm]{figures/icons/meta-llama.png}\,\hspace{0.18em}Llama-3.1 & 87.4 & 144.9 & 221.1 & 0.694 & 1.736 & 3.175 & 0.101 & 0.287 & 0.371 & 1.528 & 6.631 & 10.641 \\
\includegraphics[height=0.32cm]{figures/icons/mistral.png}\,\hspace{0.18em}Ministral-3 & 77.5 & 96.9 & 146.0 & 0.456 & 0.784 & 1.688 & 0.068 & 0.100 & 0.247 & 0.795 & 1.362 & 11.433 \\
\midrule
\rowcolor{SectionGray}\multicolumn{13}{l}{\textit{\textbf{Our injected tokenizers}}} \\
\rowcolor{TableGray} \includegraphics[height=0.32cm]{figures/icons/gemini.png}\,\hspace{0.18em}Gemma-3 + Greedy (34,809) & 82.0 & 89.6 & 101.7 & 0.441 & 0.545 & 0.754 & 0.063 & 0.075 & 0.065 & 0.666 & 1.032 & 1.170 \\
\includegraphics[height=0.32cm]{figures/icons/gemini.png}\,\hspace{0.18em}Gemma-3 + \includegraphics[height=0.32cm]{figures/icons/LIFT.png} \textsc{LIFT}-5,000 & 74.1 & 83.6 & 99.8 & 0.409 & 0.562 & 0.865 & \textbf{0.060} & 0.087 & 0.077 & 0.665 & 1.143 & 1.374 \\
\hspace{2.9em} \ThickVLine \textbf{------}  + \includegraphics[height=0.32cm]{figures/icons/LIFT.png} \textsc{LIFT}-10,000 & 74.9 & 83.7 & 99.3 & 0.419 & 0.557 & 0.847 & 0.061 & 0.084 & 0.075 & \textbf{0.647} & 1.124 & 1.353 \\
\hspace{2.9em} \ThickVLine \textbf{------}  + \includegraphics[height=0.32cm]{figures/icons/LIFT.png} \textsc{LIFT}-20,000 & 77.6 & 85.7 & 99.5 & 0.435 & \textbf{0.555} & \textbf{0.807} & 0.061 & \textbf{0.078} & \textbf{0.070} & 0.668 & \textbf{1.063} & \textbf{1.289} \\
\cmidrule(lr){1-13}
\rowcolor{TableGray} \includegraphics[height=0.32cm]{figures/icons/cohere.png}\,\hspace{0.18em}Aya-Expanse + Greedy (37,647) & 96.4 & 139.9 & 169.8 & 0.658 & 1.346 & 1.848 & 0.154 & 0.196 & 0.290 & 1.929 & 3.083 & 5.941 \\
\includegraphics[height=0.32cm]{figures/icons/cohere.png}\,\hspace{0.18em}Aya-Expanse + \includegraphics[height=0.32cm]{figures/icons/LIFT.png} \textsc{LIFT}-5,000 & 79.1 & 137.9 & 204.4 & 0.522 & 1.596 & 2.849 & 0.142 & 0.312 & 0.360 & 2.106 & 5.190 & 7.966 \\
\hspace{2.9em} \ThickVLine \textbf{----------}  + \includegraphics[height=0.32cm]{figures/icons/LIFT.png} \textsc{LIFT}-10,000 & 79.3 & 134.4 & 200.6 & 0.518 & 1.516 & 2.756 & 0.136 & 0.300 & 0.357 & 2.015 & 4.832 & 7.789 \\
\hspace{2.9em} \ThickVLine \textbf{----------}  + \includegraphics[height=0.32cm]{figures/icons/LIFT.png} \textsc{LIFT}-20,000 & 80.8 & 130.2 & 191.5 & 0.516 & 1.390 & 2.514 & 0.123 & 0.277 & 0.344 & 1.820 & 4.375 & 7.271 \\
\cmidrule(lr){1-13}
\rowcolor{TableGray} \includegraphics[height=0.32cm]{figures/icons/qwen.png}\,\hspace{0.18em}Qwen3 + Greedy (38,846) & 107.8 & 145.0 & 167.7 & 0.661 & 1.177 & 1.519 & 0.132 & 0.191 & 0.252 & 1.725 & 2.594 & 4.025 \\
\includegraphics[height=0.32cm]{figures/icons/qwen.png}\,\hspace{0.18em}Qwen3 + \includegraphics[height=0.32cm]{figures/icons/LIFT.png} \textsc{LIFT}-5,000 & 95.6 & 153.1 & 199.4 & 0.786 & 1.783 & 2.625 & 0.148 & 0.252 & 0.318 & 3.202 & 4.856 & 7.669 \\
\hspace{2.8em} \ThickVLine \textbf{---}  + \includegraphics[height=0.32cm]{figures/icons/LIFT.png} \textsc{LIFT}-10,000 & 95.8 & 150.9 & 196.0 & 0.781 & 1.729 & 2.543 & 0.141 & 0.247 & 0.314 & 3.073 & 4.657 & 7.427 \\
\hspace{2.8em} \ThickVLine \textbf{---}  + \includegraphics[height=0.32cm]{figures/icons/LIFT.png} \textsc{LIFT}-20,000 & 96.7 & 146.3 & 187.8 & 0.727 & 1.544 & 2.265 & 0.130 & 0.235 & 0.305 & 2.741 & 4.082 & 6.693 \\
\bottomrule
\end{tabular}%
}
\label{tab:vocab_injection_resource_flores_four_metrics}
\end{table*}

\begin{table*}[t]
\centering
\small
\setlength{\tabcolsep}{4.00pt}
\renewcommand{\arraystretch}{1.0}
\caption{\textbf{FineWeb2 resource-class breakdown across metrics.} Lower is better for all reported metrics. We report byte-normalized token cost (TPB), subword fertility (SF), tokenizer fairness Gini (TFG), and proportion of continued words (PCW), each computed within the corresponding resource class. Here, TFG is the Gini coefficient over language-level TPB within a resource class. The \textit{Greedy} variants are reported as an unconstrained large-vocabulary reference and are therefore excluded from best-value highlighting; \textit{LIFT-$k$} denotes our maximin MILP-based vocabulary injection with budget $k$. Best values among non-Greedy systems in each column are boldfaced. Across Gemma-3, Aya-Expanse, and Qwen3, \textsc{LIFT} consistently reduces subword fertility and continued-word rates as the budget increases, with the clearest gains in mid- and low-resource groups where fragmentation is highest. TPB and TFG improvements are more distribution-dependent, but larger \textsc{LIFT} budgets generally reduce low-resource fragmentation and improve fairness-sensitive metrics without requiring full Greedy expansion.}
\resizebox{\textwidth}{!}{%
\begin{tabular}{>{\raggedright\arraybackslash}p{4.58cm}cccccccccccc}
\toprule
& \multicolumn{12}{c}{\includegraphics[height=0.32cm]{figures/icons/hf.pdf}\,\hspace{0.18em}\textbf{FineWeb2}} \\
\cmidrule(lr){2-13}
& \multicolumn{3}{c}{\textbf{TPB}$\downarrow$} & \multicolumn{3}{c}{\textbf{SF}$\downarrow$} & \multicolumn{3}{c}{\textbf{TFG}$\downarrow$} & \multicolumn{3}{c}{\textbf{PCW}$\downarrow$} \\
\cmidrule(lr){2-4}\cmidrule(lr){5-7}\cmidrule(lr){8-10}\cmidrule(lr){11-13}
\textbf{Tokenizer} & \textbf{High} & \textbf{Mid} & \textbf{Low} & \textbf{High} & \textbf{Mid} & \textbf{Low} & \textbf{High} & \textbf{Mid} & \textbf{Low} & \textbf{High} & \textbf{Mid} & \textbf{Low} \\
\midrule
\rowcolor{SectionGray}\multicolumn{13}{l}{\textit{\textbf{Base tokenizers}}} \\
\includegraphics[height=0.32cm]{figures/icons/gemini.png}\,\hspace{0.18em}Gemma-3 & \textbf{0.221} & \textbf{0.208} & 0.249 & 2.044 & 2.288 & 2.514 & 0.127 & 0.178 & 0.167 & 0.596 & 0.652 & 0.730 \\
\includegraphics[height=0.32cm]{figures/icons/OpenAI.png}\,\hspace{0.18em}GPT-OSS & 0.223 & 0.213 & \textbf{0.226} & 2.112 & 2.411 & 2.442 & 0.122 & 0.138 & 0.135 & 0.632 & 0.695 & 0.738 \\
\includegraphics[height=0.32cm]{figures/icons/cohere.png}\,\hspace{0.18em}Aya-Expanse & 0.237 & 0.289 & 0.440 & 2.123 & 2.951 & 4.143 & 0.115 & 0.158 & 0.148 & 0.611 & 0.743 & 0.813 \\
\includegraphics[height=0.32cm]{figures/icons/qwen.png}\,\hspace{0.18em}Qwen3 & 0.283 & 0.328 & 0.438 & 2.396 & 3.181 & 3.954 & 0.102 & 0.116 & 0.097 & 0.678 & 0.795 & 0.825 \\
\includegraphics[height=0.32cm]{figures/icons/AI2.png}\,\hspace{0.18em}OLMo-3 & 0.335 & 0.382 & 0.498 & 2.744 & 3.801 & 4.664 & \textbf{0.084} & \textbf{0.100} & 0.130 & 0.726 & 0.836 & 0.862 \\
\includegraphics[height=0.32cm]{figures/icons/meta-llama.png}\,\hspace{0.18em}Llama-3.1 & 0.255 & 0.289 & 0.466 & 2.283 & 3.003 & 4.392 & 0.117 & 0.160 & 0.157 & 0.672 & 0.762 & 0.841 \\
\includegraphics[height=0.32cm]{figures/icons/mistral.png}\,\hspace{0.18em}Ministral-3 & 0.234 & 0.234 & 0.352 & 2.203 & 2.599 & 3.419 & 0.113 & 0.132 & 0.199 & 0.653 & 0.745 & 0.809 \\
\midrule
\rowcolor{SectionGray}\multicolumn{13}{l}{\textit{\textbf{Our injected tokenizers}}} \\
\rowcolor{TableGray} \includegraphics[height=0.32cm]{figures/icons/gemini.png}\,\hspace{0.18em}Gemma-3 + Greedy (34,809) & 0.246 & 0.223 & 0.252 & 1.932 & 2.152 & 2.196 & 0.119 & 0.174 & 0.152 & 0.516 & 0.566 & 0.581 \\
\includegraphics[height=0.32cm]{figures/icons/gemini.png}\,\hspace{0.18em}Gemma-3 + \includegraphics[height=0.32cm]{figures/icons/LIFT.png} \textsc{LIFT}-5,000 & 0.225 & 0.209 & 0.248 & 2.025 & 2.272 & 2.474 & 0.123 & 0.176 & 0.164 & 0.586 & 0.645 & 0.718 \\
\hspace{2.9em} \ThickVLine \textbf{------}  + \includegraphics[height=0.32cm]{figures/icons/LIFT.png} \textsc{LIFT}-10,000 & 0.227 & 0.209 & 0.247 & 2.006 & 2.254 & 2.438 & 0.122 & 0.176 & 0.162 & 0.576 & 0.639 & 0.707 \\
\hspace{2.9em} \ThickVLine \textbf{------}  + \includegraphics[height=0.32cm]{figures/icons/LIFT.png} \textsc{LIFT}-20,000 & 0.234 & 0.214 & 0.247 & \textbf{1.967} & \textbf{2.213} & \textbf{2.357} & 0.119 & 0.173 & 0.159 & \textbf{0.548} & \textbf{0.613} & \textbf{0.671} \\
\cmidrule(lr){1-13}
\rowcolor{TableGray} \includegraphics[height=0.32cm]{figures/icons/cohere.png}\,\hspace{0.18em}Aya-Expanse + Greedy (37,647) & 0.301 & 0.323 & 0.379 & 2.142 & 2.809 & 3.245 & 0.065 & 0.069 & 0.078 & 0.533 & 0.613 & 0.634 \\
\includegraphics[height=0.32cm]{figures/icons/cohere.png}\,\hspace{0.18em}Aya-Expanse + \includegraphics[height=0.32cm]{figures/icons/LIFT.png} \textsc{LIFT}-5,000 & 0.238 & 0.287 & 0.435 & 2.099 & 2.911 & 4.069 & 0.110 & 0.153 & 0.146 & 0.601 & 0.734 & 0.800 \\
\hspace{2.9em} \ThickVLine \textbf{----------}  + \includegraphics[height=0.32cm]{figures/icons/LIFT.png} \textsc{LIFT}-10,000 & 0.239 & 0.283 & 0.429 & 2.079 & 2.856 & 3.997 & 0.107 & 0.148 & 0.144 & 0.592 & 0.724 & 0.789 \\
\hspace{2.9em} \ThickVLine \textbf{----------}  + \includegraphics[height=0.32cm]{figures/icons/LIFT.png} \textsc{LIFT}-20,000 & 0.244 & 0.280 & 0.415 & 2.032 & 2.762 & 3.828 & 0.103 & 0.138 & 0.136 & 0.566 & 0.697 & 0.756 \\
\cmidrule(lr){1-13}
\rowcolor{TableGray} \includegraphics[height=0.32cm]{figures/icons/qwen.png}\,\hspace{0.18em}Qwen3 + Greedy (38,846) & 0.326 & 0.334 & 0.380 & 2.268 & 2.840 & 3.160 & 0.052 & 0.085 & 0.050 & 0.559 & 0.621 & 0.636 \\
\includegraphics[height=0.32cm]{figures/icons/qwen.png}\,\hspace{0.18em}Qwen3 + \includegraphics[height=0.32cm]{figures/icons/LIFT.png} \textsc{LIFT}-5,000 & 0.283 & 0.326 & 0.433 & 2.364 & 3.134 & 3.880 & 0.098 & 0.115 & 0.096 & 0.668 & 0.785 & 0.813 \\
\hspace{2.8em} \ThickVLine \textbf{---}  + \includegraphics[height=0.32cm]{figures/icons/LIFT.png} \textsc{LIFT}-10,000 & 0.284 & 0.324 & 0.428 & 2.329 & 3.085 & 3.815 & 0.093 & 0.113 & 0.095 & 0.652 & 0.773 & 0.800 \\
\hspace{2.8em} \ThickVLine \textbf{---}  + \includegraphics[height=0.32cm]{figures/icons/LIFT.png} \textsc{LIFT}-20,000 & 0.286 & 0.319 & 0.414 & 2.266 & 2.986 & 3.660 & 0.086 & 0.112 & \textbf{0.092} & 0.622 & 0.747 & 0.769 \\
\bottomrule
\end{tabular}%
}
\label{tab:vocab_injection_resource_fineweb_four_metrics}
\end{table*}

\section{Language-Specific Word Segmentation}
\label{app:language-specific-tokenization}

Several languages in our evaluation set do not reliably mark word boundaries with whitespace. This matters for any preprocessing step that treats whitespace-delimited strings as word types, such as filtering single-word entries, computing word-level overlap, or estimating word-level fragmentation statistics. In particular, Japanese, Thai, and Burmese can contain multiword expressions without spaces; therefore, a ``no-space'' heuristic is not a reliable proxy for ``single word.'' 

To avoid misclassifying phrases as word types, we apply language-specific word segmentation for these languages before word-level filtering and corpus-level word statistics. For Japanese, we use \texttt{fugashi} with \texttt{unidic-lite}. \texttt{fugashi} provides a Python interface to MeCab-style Japanese morphological analysis, while \texttt{unidic-lite} supplies a pip-installable UniDic dictionary.\footnote{\url{https://pypi.org/project/fugashi/}} For Thai, we use PyThaiNLP's \texttt{word\_tokenize(..., engine="newmm")}. The \texttt{newmm} engine is documented as PyThaiNLP's default word-tokenization engine and implements dictionary-based maximal matching constrained by Thai character-cluster boundaries.\footnote{\url{https://pythainlp.org/docs/4.0/api/tokenize.html}} For Burmese, we use \texttt{pyidaungsu}, which provides Myanmar-language processing utilities and supports word-level tokenization for Burmese.\footnote{\url{https://pypi.org/project/pyidaungsu/}}

This language-specific segmentation is used only to make word-level preprocessing more linguistically appropriate for scripts without consistent whitespace word boundaries. It does not change the model tokenizer being evaluated. The tokenizer metrics still measure how each LLM tokenizer segments the original surface forms; the external segmenters are used only to avoid artifacts in auxiliary word-level filtering and corpus statistics. This distinction is important because treating all no-space strings as single words would overestimate lexical coverage for Japanese, Thai, and Burmese and could distort comparisons with languages whose word boundaries are explicitly marked by spaces.

\section{Composition of the 53-language Evaluation Set}
\label{sec:catalog-composition}

For readability, the grouped analyses in the main text use abbreviated bucket names. In particular, Table~\ref{tab:STRR-groups} uses \textit{IndoE} (Indo-European), \textit{AustN} (Austronesian), \textit{NigerC} (Niger--Congo), and \textit{Drav} (Dravidian), while all remaining lower-frequency family groups are aggregated into \textit{Others}. Likewise, script summaries use \textit{Latn}, \textit{Cyrl}, \textit{Arab}, and \textit{Others}. Table~\ref{tab:catalog-composition-appendix} provides the corresponding counts for the full 53-language catalog.

\section{Supplementary Literature Review}
\label{sec:related-work}

\paragraph{Learner vocabulary as a lexical core.}
Our work draws on second-language learning and vocabulary acquisition, where high-utility foundational vocabulary is central to early comprehension, communicative use, and broader lexical development~\citep{Nation2001LearningVocabulary,webb2017vocabulary,Schmitt2019VocabularyAgenda}. Work on language transfer and bilingual lexical processing further shows that early \textit{L2} learning is often mediated by a stronger \textit{L1} lexicon~\citep{Odlin1989,KROLL1994149}. Related work in human-centered NLP highlights the importance of grounding model design in the linguistic needs and information preferences of intended users~\citep{nayeem-rafiei-2023-role,nayeem-rafiei-2024-kidlm,nayeem2025opiniorag}. These traditions motivate our learner-vocabulary lens, but they have rarely been connected systematically to multilingual LLM analysis. We make this connection explicit through \textsc{LexCore}, an LLM-facing multilingual learner-vocabulary lexicon used as a compact lexical probe for diagnosis and intervention.

\paragraph{Tokenizer inequity in multilingual LLMs.}
Tokenization is increasingly recognized as a core modeling decision rather than a neutral preprocessing step~\citep{mielke2021between,alqahtani-etal-2026-stop}. Prior work shows that tokenizer design affects monolingual and multilingual model performance~\citep{rust-etal-2021-good}, vocabulary allocation and overlap across languages~\citep{limisiewicz-etal-2023-tokenization}, compression behavior across scales~\citep{lotz2025beyond}, and representational disparities across regional varieties of the same language~\citep{nayeem2027englishdefault}. Recent studies further show that tokenizers can introduce systematic cross-lingual disparities, causing some languages to require substantially more tokens for the same content and thereby increasing cost, latency, and context-window pressure~\citep{ahia-etal-2023-languages,petrov2023language,arnett2025explaining}. Our work complements this literature by shifting the unit of analysis from broad corpus-level token cost to foundational learner vocabulary, exposing where multilingual support fails at the lexical core.

\paragraph{Vocabulary expansion and tokenizer adaptation.}
Several approaches seek to mitigate tokenizer mismatch by redesigning tokenizers, improving vocabulary allocation, or expanding vocabularies for target languages. Parity-aware BPE modifies the BPE objective to improve cross-lingual fairness during tokenizer training~\citep{foroutan-etal-2026-parity}. \citet{abagyan2026one} demonstrate how universal multilingual tokenizers can facilitate subsequent language adaptation, while~\citet{minixhofer2024zero} introduce zero-shot tokenizer transfer through learned embedding prediction. Vocabulary-expansion methods instead adapt existing models by adding new tokens, initializing their embeddings, and continuing training for a target language or language set~\citep{kim2024efficient,mundra-etal-2024-empirical,yamaguchi2026effectively}. These works are closely related to our intervention, but they primarily focus on tokenizer design, transfer, language adaptation, or initialization strategies. Building on earlier recommendations for vocabulary expansion~\citep{nayeem2025strrmetric}, \textsc{LIFT} introduces a learner-grounded, tokenizer-native optimization framework that selects fragmented learner words under a global budget and optimizes for fair relative burden reduction without training a new tokenizer from scratch, which can necessitate costly model retraining.

\paragraph{Subword composition and lexical grounding.}
A parallel line of work studies how subword units compose into word-level representations. Prior work has examined subword-level composition for word embeddings~\citep{li-etal-2018-subword}, lexically grounded subword segmentation~\citep{libovicky-helcl-2024-lexically}, and how LLMs compose subword information across layers~\citep{peng-etal-2025-understanding}. Related work further shows that language-model embeddings exhibit shared geometric structure across models~\citep{lee2025shared,kulkarni2026disentangling}. Complementary studies suggest that multilingual LLM behavior can remain English-centric in inference or internal representation~\citep{etxaniz-etal-2024-multilingual,schut2025do}. Our work brings these threads together by asking whether tokenizer-induced fragmentation of learner vocabulary weakens embedding-only bilingual retrieval, and by using the resulting compositional evidence to motivate sum-based initialization for injected tokens.


\section{Implications for Multilingual Tokenizer Design}
\label{sec:tokenizer-design-implications}

Standard subword tokenizers such as BPE are learned mainly from corpus statistics, so they naturally favor languages that dominate the training data. Simply adding more multilingual data does not fully solve this problem. As the number of languages grows, it becomes harder to control language coverage fairly because high-resource languages still contribute much more data.

At the same time, moving too far away from the original BPE vocabulary is also not ideal. Unconstrained vocabulary expansion can scale poorly as more languages are added because every new token increases the embedding and output-softmax size. Training a new tokenizer also typically means retraining the model from scratch, which is very costly.

Our motivation is to address this gap with a human-centered and pedagogically motivated vocabulary, rather than relying only on model-specific corpus statistics. In Section~\ref{sec:tokenizer-fragmentation}, STRR identifies foundational learner words that are poorly represented by the existing tokenizer. In Section~\ref{sec:lift}, \textsc{LIFT} then selects which of these words to inject fairly and under a fixed vocabulary budget, so high-resource languages do not simply receive most of the added capacity. Based on the findings in Section~\ref{sec:lexical-grounding}, we initialize each new token using the sum of its existing subword embeddings rather than random initialization.

This lets us keep the existing tokenizer and pretrained model, carefully inject a limited number of useful tokens, and continue pretraining instead of retraining the tokenizer and model from scratch. This is especially important for improving multilingual coverage without making adaptation prohibitively expensive. More broadly, the framework separates three design decisions: which lexical units are poorly represented, how a fixed vocabulary budget should be distributed across languages, and how newly introduced tokens should be initialized.

The same idea can also guide tokenizer design before pretraining. STRR can be used together with standard corpus-compression objectives (Section~\ref{sec:tokenizer-fragmentation}), while \textsc{LIFT} can help distribute a fixed vocabulary budget more fairly across languages (Section~\ref{sec:lift}). In this setting, learner-oriented vocabulary complements rather than replaces corpus statistics, providing an explicit coverage objective alongside corpus-driven tokenization.

Our current \textsc{LexCore} already covers 105 languages, and the framework can support all of them and be extended to additional languages or broader vocabulary sets, including those suggested by the pretraining-overlap results in Figures~\ref{fig:overlap-heatmap-summary-main} and~\ref{fig:tokenmass-appendix}. Broader lexical inventories could therefore combine learner-oriented vocabulary with corpus-derived candidates while retaining an explicit budget for cross-lingual allocation. More generally, our findings suggest treating multilingual lexical coverage as an explicit allocation problem rather than as a by-product of corpus frequency alone.

\section{Limitations}
\label{sec:limitations}

\paragraph{Evaluation scope.}
Our evaluation is staged from broad diagnosis to controlled intervention. \textsc{LexCore} covers 105 languages, while tokenizer analysis, embedding-only retrieval, and intrinsic \textsc{LIFT} evaluation span 53 languages across 10 tokenizer/model families and multiple corpora. Downstream evaluation uses the 12-language intersection of \textsc{LexCore}, human-annotated Global-MMLU-Lite, and FLORES+, enabling matched multilingual QA and bidirectional translation without machine-translated QA data. This stage tests whether earlier tokenizer- and representation-level findings translate into downstream gains. Broader language coverage, dialectal varieties, non-English-centric translation, and open-ended generation would further characterize generality.

\paragraph{Controlled continued pretraining.}
Our downstream study compares three Gemma-3 4B variants under a fixed 2B-token budget, with an additional \textsc{LIFT}-5K run extended to 3B tokens. The fixed-budget runs share the same sampled-text manifest, language mix, optimization recipe, and evaluation pipeline, isolating the contribution of vocabulary injection. Further experiments across seeds, model families, and scales would characterize training-level variability and transfer.

\paragraph{Vocabulary budget and adaptation data.}
\textsc{LIFT} treats vocabulary expansion as an allocation problem because injected tokens enlarge the embedding and output-vocabulary matrices and require adaptation through continued pretraining. Under the fixed 2B-token budget, \textsc{LIFT}-3K achieves the strongest downstream tradeoff, while extending \textsc{LIFT}-5K to 3B tokens yields higher quality and parity. This suggests that injection budgets should scale with available adaptation data. Pruning unused, rare, or undertrained tokens offers a complementary strategy~\citep{cognetta-etal-2024-analysis}.

\paragraph{Wordhood and segmentation.}
\textsc{LexCore} uses foundational learner vocabulary as a consistent lexical unit, although word boundaries vary across writing systems and morphological traditions~\citep{Haspelmath2011WordSegmentation}. We use language-specific segmentation for Japanese, Thai, and Burmese in auxiliary filtering and corpus statistics, while applying LLM tokenizers to the original surface forms. Morphemes, compounds, and multiword constructions could provide complementary units where orthographic words are less informative.

\paragraph{Composition and initialization.}
Our lexical-grounding experiments identify additive composition as a robust reconstruction strategy, with \textsc{Sum} offering a slight aggregate advantage and a natural model-native initialization for \textsc{LIFT}. Learned, frequency-aware, or architecture-specific initialization strategies could provide complementary gains.

\paragraph{Scaling the lexical inventory.}
\textsc{LexCore} provides a learner-grounded foundation across 105 languages rather than an endpoint for multilingual vocabulary design. Figure~\ref{fig:overlap-heatmap-summary-main} and Figure~\ref{fig:tokenmass-appendix} show strong alignment with pretraining corpora at both frequent-type and token-mass levels. Larger models and training regimes can use \textsc{LexCore} as an initial human-centered coverage objective, augment it with corpus-derived candidates, and scale injection budgets with vocabulary capacity and adaptation data. This principle extends beyond the current 105 languages through learner-oriented inventories or language-specific corpus statistics. More broadly, our framework treats multilingual lexical coverage as a deliberate allocation problem rather than a by-product of corpus frequency alone.


\begin{table*}[t]
\centering
\small
\setlength{\tabcolsep}{5pt}

\begin{minipage}[t]{0.48\textwidth}
\centering
{\small Family counts\par}
\vspace{0.3em}
\begin{tabular}{lr}
\toprule
Top-level family / bucket & Count \\
\midrule
Indo-European (\textit{IndoE}) & 24 \\
Austronesian (\textit{AustN}) & 5 \\
Niger--Congo (\textit{NigerC}) & 6 \\
Dravidian (\textit{Drav}) & 4 \\
\midrule
Afro-Asiatic & 3 \\
Uralic & 2 \\
Turkic & 2 \\
Isolate & 1 \\
Creole & 1 \\
Japonic & 1 \\
Koreanic & 1 \\
Sino-Tibetan & 1 \\
Tai--Kadai & 1 \\
Austroasiatic & 1 \\
\midrule
Others & 14 \\
\midrule
Total & 53 \\
\bottomrule
\end{tabular}

\vspace{1em}

{\small Resource counts\par}
\vspace{0.3em}
\begin{tabular}{lr}
\toprule
Resource class & Count \\
\midrule
High & 17 \\
Mid & 13 \\
Low & 23 \\
\midrule
Total & 53 \\
\bottomrule
\end{tabular}
\end{minipage}
\hfill
\begin{minipage}[t]{0.42\textwidth}
\centering
{\small Script counts\par}
\vspace{0.3em}
\begin{tabular}{lr}
\toprule
Script / bucket & Count \\
\midrule
Latn (\textit{Latn}) & 28 \\
Arab (\textit{Arab}) & 5 \\
Cyrl (\textit{Cyrl}) & 4 \\
\midrule
Deva & 2 \\
Beng & 1 \\
Grek & 1 \\
Gujr & 1 \\
Java & 1 \\
Jpan & 1 \\
Knda & 1 \\
Kore & 1 \\
Mlym & 1 \\
Mymr & 1 \\
Guru & 1 \\
Sinh & 1 \\
Taml & 1 \\
Telu & 1 \\
Thai & 1 \\
\midrule
Others & 16 \\
\midrule
Total & 53 \\
\bottomrule
\end{tabular}
\end{minipage}

\vspace{0.8em}

\begin{minipage}[t]{0.72\textwidth}
\centering
\footnotesize
\begin{tabular}{ll}
\toprule
Main-text abbreviation & Expanded form \\
\midrule
\textit{IndoE} & Indo-European \\
\textit{AustN} & Austronesian \\
\textit{NigerC} & Niger--Congo \\
\textit{Drav} & Dravidian \\
\textit{Latn} & Latin script \\
\textit{Cyrl} & Cyrillic script \\
\textit{Arab} & Arabic script \\
\textit{Others} & all remaining families or scripts not shown individually \\
\bottomrule
\end{tabular}
\end{minipage}

\caption{Composition of the 53-language evaluation set. Left: top-level family counts and resource-class counts. Right: script counts. Bottom: abbreviations used in the grouped family and script summaries in the main text. In the main-text grouped analysis, \textit{Others} aggregates all families outside \textit{IndoE}, \textit{AustN}, \textit{NigerC}, and \textit{Drav}, and all scripts outside \textit{Latn}, \textit{Cyrl}, and \textit{Arab}. These summaries clarify the bracketed group sizes reported in Table~\ref{tab:STRR-groups}.}
\label{tab:catalog-composition-appendix}
\end{table*}

\FloatBarrier

\begingroup
  \def\LangRowStretch{1.5}%
  \renewcommand{\arraystretch}{\LangRowStretch}%
  \setlength{\tabcolsep}{3.2pt}%
  \centering

  \newcolumntype{P}[1]{>{\RaggedRight\arraybackslash}p{#1}}
  \newcolumntype{B}[1]{>{\bfseries\RaggedRight\arraybackslash}p{#1}} 
  \newcolumntype{C}[1]{>{\centering\arraybackslash}m{#1}} 
  
  \captionsetup{width=\linewidth, justification=raggedright}
  \setlength{\LTcapwidth}{\linewidth}
  
  \rowcolors{2}{rowgray}{white}
  \begin{longtable}{%
    B{1.6cm}  
    C{0.9cm}  
    C{0.87cm}  
    P{6.0cm}  
    C{1.6cm}  
    C{1.4cm}  
  }
  \caption{Final language catalog used in our experiments, comprising 53 languages. For each language, we report its ISO 639--3 code, ISO 639--1 code (when available), detailed genealogical family path, dominant script (ISO 15924), and resource class. ISO 639--3 and ISO 639--1 codes follow the corresponding ISO standards, and script tags follow ISO 15924. Resource classes are derived following~\citep{joshi-etal-2020-state} and are aligned with the 
  prior multilingual LLM studies~\citep{singh-etal-2024-aya,ustun-etal-2024-aya}.}
  \label{tab:full-languages} \\

  \rowcolor{headergray}\toprule
  \textbf{Language} & \textbf{ISO 639-3} & \textbf{ISO 639-1} & \textbf{Family (detailed path)} & \textbf{Script} & \textbf{Resources}  \\
  \midrule
  \endfirsthead

  \rowcolor{headergray}\toprule
  \textbf{Language} & \textbf{ISO 639-3} & \textbf{ISO 639-1} & \textbf{Family (detailed path)} & \textbf{Script} & \textbf{Resources} \\
  \midrule
  \endhead

  \midrule
  \multicolumn{6}{r}{\emph{Continued on next page}}\\
  \endfoot

  \bottomrule
  \endlastfoot

  Arabic & \code{arb} & \code{ar} & Afro-Asiatic $>$ Semitic $>$ Central Semitic & Arab & High \\
  Basque & \code{eus} & \code{eu} & Isolate & Latn & High \\
  Bengali & \code{ben} & \code{bn} & Indo-European $>$ Indo-Iranian $>$ Indo-Aryan & Beng & Mid \\
  Burmese & \code{mya} & \code{my} & Sino-Tibetan $>$ Lolo-Burmese $>$ Burmese & Mymr & Low \\
  Cebuano & \code{ceb} & \code{ceb} & Austronesian $>$ Malayo-Polynesian $>$ Philippine & Latn & Low \\
  Chichewa & \code{nya} & \code{ny} & Niger–Congo $>$ Atlantic–Congo $>$ Benue–Congo $>$ Bantu & Latn & Low \\
  Danish & \code{dan} & \code{da} & Indo-European $>$ Germanic $>$ North Germanic & Latn & Mid \\
  Dutch & \code{nld} & \code{nl} & Indo-European $>$ Germanic $>$ West Germanic & Latn & High \\
  Filipino & \code{fil} & \code{tl} & Austronesian $>$ Malayo-Polynesian $>$ Philippine & Latn & Mid \\
  Finnish & \code{fin} & \code{fi} & Uralic $>$ Finnic & Latn & Mid \\
  French & \code{fra} & \code{fr} & Indo-European $>$ Italic $>$ Romance & Latn & High \\
  German & \code{deu} & \code{de} & Indo-European $>$ Germanic $>$ West Germanic & Latn & High \\
  Greek & \code{ell} & \code{el} & Indo-European $>$ Hellenic & Grek & Mid \\
  Gujarati & \code{guj} & \code{gu} & Indo-European $>$ Indo-Iranian $>$ Indo-Aryan & Gujr & Low \\
  Haitian Creole & \code{hat} & \code{ht} & Creole $>$ French-based & Latn & Low \\
  Hausa & \code{hau} & \code{ha} & Afro-Asiatic $>$ Chadic $>$ West Chadic & Arab & Low \\
  Hindi & \code{hin} & \code{hi} & Indo-European $>$ Indo-Iranian $>$ Indo-Aryan & Deva & High \\
  Hungarian & \code{hun} & \code{hu} & Uralic $>$ Ugric & Latn & High \\
  Igbo & \code{ibo} & \code{ig} & Niger–Congo $>$ Atlantic–Congo $>$ Volta–Niger & Latn & Low \\
  Indonesian & \code{ind} & \code{id} & Austronesian $>$ Malayo-Polynesian $>$ Western Malayo-Polynesian & Latn & Mid \\
  Irish & \code{gle} & \code{ga} & Indo-European $>$ Celtic $>$ Goidelic & Latn & Low \\
  Italian & \code{ita} & \code{it} & Indo-European $>$ Italic $>$ Romance & Latn & High \\
  Japanese & \code{jpn} & \code{ja} & Japonic & Jpan & High \\
  Javanese & \code{jav} & \code{jv} & Austronesian $>$ Malayo-Polynesian $>$ Javanese & Java & Low \\
  Kannada & \code{kan} & \code{kn} & Dravidian $>$ South Dravidian & Knda & Low \\
  Korean & \code{kor} & \code{ko} & Koreanic & Kore & Mid \\
  Kyrgyz & \code{kir} & \code{ky} & Turkic $>$ Common Turkic $>$ Kipchak & Cyrl & Low \\
  Lithuanian & \code{lit} & \code{lt} & Indo-European $>$ Balto-Slavic $>$ Baltic & Latn & Mid \\
  Malayalam & \code{mal} & \code{ml} & Dravidian $>$ South Dravidian & Mlym & Low \\
  Marathi & \code{mar} & \code{mr} & Indo-European $>$ Indo-Iranian $>$ Indo-Aryan & Deva & Low \\
  Persian & \code{fas} & \code{fa} & Indo-European $>$ Indo-Iranian $>$ Iranian & Arab & High \\
  Polish & \code{pol} & \code{pl} & Indo-European $>$ Balto-Slavic $>$ Slavic $>$ West Slavic & Latn & High \\
  Portuguese & \code{por} & \code{pt} & Indo-European $>$ Italic $>$ Romance & Latn & High \\
  Punjabi & \code{pan} & \code{pa} & Indo-European $>$ Indo-Iranian $>$ Indo-Aryan & Guru & Low \\
  Russian & \code{rus} & \code{ru} & Indo-European $>$ Balto-Slavic $>$ Slavic $>$ East Slavic & Cyrl & High \\
  Serbian & \code{srp} & \code{sr} & Indo-European $>$ Balto-Slavic $>$ Slavic $>$ South Slavic & Cyrl & Mid \\
  Shona & \code{sna} & \code{sn} & Niger–Congo $>$ Atlantic–Congo $>$ Benue–Congo $>$ Bantu & Latn & Low \\
  Sindhi & \code{snd} & \code{sd} & Indo-European $>$ Indo-Iranian $>$ Indo-Aryan & Arab & Low \\
  Sinhala & \code{sin} & \code{si} & Indo-European $>$ Indo-Iranian $>$ Indo-Aryan & Sinh & Low \\
  Somali & \code{som} & \code{so} & Afro-Asiatic $>$ Cushitic $>$ Lowland East Cushitic & Latn & Low \\
  Spanish & \code{spa} & \code{es} & Indo-European $>$ Italic $>$ Romance & Latn & High \\
  Sundanese & \code{sun} & \code{su} & Austronesian $>$ Malayo-Polynesian $>$ Sundanese & Latn & Low \\
  Swedish & \code{swe} & \code{sv} & Indo-European $>$ Germanic $>$ North Germanic & Latn & High \\
  Tamil & \code{tam} & \code{ta} & Dravidian $>$ South Dravidian & Taml & Mid \\
  Telugu & \code{tel} & \code{te} & Dravidian $>$ South Central Dravidian & Telu & Low \\
  Thai & \code{tha} & \code{th} & Tai–Kadai $>$ Kam–Tai $>$ Tai & Thai & Mid \\
  Turkish & \code{tur} & \code{tr} & Turkic $>$ Oghuz & Latn & High \\
  Ukrainian & \code{ukr} & \code{uk} & Indo-European $>$ Balto-Slavic $>$ Slavic $>$ East Slavic & Cyrl & Mid \\
  Urdu & \code{urd} & \code{ur} & Indo-European $>$ Indo-Iranian $>$ Indo-Aryan & Arab & Mid \\
  Vietnamese & \code{vie} & \code{vi} & Austroasiatic $>$ Vietic & Latn & High \\
  Xhosa & \code{xho} & \code{xh} & Niger–Congo $>$ Atlantic–Congo $>$ Benue–Congo $>$ Bantu & Latn & Low \\
  Yoruba & \code{yor} & \code{yo} & Niger–Congo $>$ Atlantic–Congo $>$ Volta–Niger & Latn & Low \\
  Zulu & \code{zul} & \code{zu} & Niger–Congo $>$ Atlantic–Congo $>$ Benue–Congo $>$ Bantu & Latn & Low \\
  \end{longtable}
\endgroup



\end{document}